\pdfoutput=1 
\PassOptionsToPackage{dvipsnames,table}{xcolor}
\PassOptionsToPackage{hyphens}{url}
\documentclass[11pt,letterpaper]{template/style}

\newif\ifdraftnotes \draftnotestrue   
\newif\ifshowtoc    \showtoctrue      

\usepackage[numbers,sort&compress]{natbib}   
\setcitestyle{square}
\usepackage{array}
\usepackage{adjustbox}
\usepackage{subcaption}
\usepackage[noabbrev,nameinlink]{cleveref}   

\usepackage{xspace}
\newcommand{\sysname}{Preseasoned-SLAM\xspace}
\newcommand{\Sysname}{Preseasoned-SLAM\xspace}

\newcommand{\cmark}{\ding{51}}
\newcommand{\xmark}{\ding{55}}

\newcommand{\rev}[1]{#1}
\newcommand{\tbd}[1]{\textcolor{red}{[#1]}}
\ifdraftnotes
  \usepackage{kotex}    
\fi

\ifdefined\widebar\else
  \DeclareFontFamily{U}{mathx}{\hyphenchar\font45}
  \DeclareFontShape{U}{mathx}{m}{n}{<-> mathx10}{}
  \DeclareSymbolFont{mathx}{U}{mathx}{m}{n}
  \DeclareMathAccent{\widebar}{0}{mathx}{"73}
\fi

\definecolor{BgPrimary600}{HTML}{205A56}
\definecolor{BgPrimary500}{HTML}{174B72}
\definecolor{BgPrimary100}{HTML}{FCFAF6}
\definecolor{BrandInk}{HTML}{174B72}
\definecolor{PaperInk}{HTML}{2F373B}
\definecolor{AuthorMuted}{HTML}{666C70}
\hypersetup{allcolors=BgPrimary500}
\newcommand{\firstpagetitlefont}{\centering\color{BrandInk}\normalfont\fontsize{20}{22}\selectfont}

\newlength{\firstpagecontentwidth}
\tcbset{titlebox/.style={colback=BgPrimary100,colframe=BgPrimary100,
  boxrule=0pt,boxsep=0pt,arc=2mm,outer arc=2mm,
  left=5mm,right=5mm,top=6mm,bottom=6mm,before skip=0pt,after skip=0pt}}

\makeatletter

\fancypagestyle{firststyle}{%
  \fancyhf{}%
  \fancyfoot[L]{\footerfont\itshape\affmark{*}Equal contribution\quad\affmark{\textdagger}Project lead and corresponding author}%
}

\renewcommand{\maketitle}{%
  \par\vspace*{-10mm}%
  \begin{tcolorbox}[titlebox]
    \setlength{\parskip}{0pt}%
    \global\firstpagecontentwidth=\linewidth\relax
    {\firstpagetitlefont\@title\par}%
    \vspace{11pt}%
    {\centering\@author\par}%
    \vspace{7pt}%
    {\centering\fontsize{10}{12}\selectfont\bfseries\hypersetup{urlcolor=BrandInk}\href{\projecturl}{\projecturl}\par}%
    \vspace{12pt}%
    \abscontent
  \end{tcolorbox}%
  \thispagestyle{firststyle}%
}

\newcommand{\affmark}[1]{\textsuperscript{\normalfont\textcolor{AuthorMuted}{#1}}}

\crefname{figure}{Fig.}{Figs.}
\Crefname{figure}{Figure}{Figures}
\crefname{table}{Tab.}{Tabs.}
\Crefname{table}{Table}{Tables}
\crefname{section}{Sec.}{Secs.}
\Crefname{section}{Section}{Sections}
\crefname{appendix}{Sec.}{Secs.}
\Crefname{appendix}{Section}{Sections}
\crefname{equation}{Eq.}{Eqs.}
\Crefname{equation}{Equation}{Equations}

\patchcmd{\l@section}{\addvspace{1.0em \@plus\p@}}{\addvspace{0.5em \@plus\p@}}{}{\PackageWarning{0_preamble}{l@section not patched}}

\renewcommand{\topfraction}{0.9}

\renewcommand{\textfraction}{0.08}
\renewcommand{\floatpagefraction}{0.8}
\newcommand{\appendixstart}{%
  \clearpage
  \appendix
  {\titlefont Appendix\par}%
  \vspace{2mm}%
  \ifshowtoc\else
    \let\sp@addcontentsline\addcontentsline
    \renewcommand{\addcontentsline}[3]{%
      \def\sp@ext{##1}\def\sp@toc{toc}%
      \ifx\sp@ext\sp@toc\sp@addcontentsline{atoc}{##2}{##3}\else\sp@addcontentsline{##1}{##2}{##3}\fi}%
    \setcounter{tocdepth}{2}%
    \@starttoc{atoc}%
    \clearpage
  \fi
}

\makeatother

\title{Seasoned Place: Benchmarking Spatial\\Understanding for Seasoned Robots}
\runningtitle{Seasoned Place: Benchmarking Spatial Understanding for Seasoned Robots}

\author{Jonguk~Cheon\affmark{1,*}, Jeonghwa~Heo\affmark{1,*}, Seokjin~Park\affmark{1}, Yeonsoo~Park\affmark{1}, Gyeongrak~Choe\affmark{1},\newline
H.~Jin~Kim\affmark{1}, Youngseok~Jang\affmark{2,\textdagger}\\
{\normalfont\fontsize{9.5}{13}\selectfont\affmark{1}Seoul National University\quad\affmark{2}Korea Advanced Institute of Science and Technology}
}

\newcommand{\projecturl}{https://seasoned-place.github.io}

\hypersetup{pdftitle={Seasoned Place: Benchmarking Spatial Understanding for Seasoned Robots}}

\begin{document}
\raggedbottom

\begin{abstract}
Robots that repeatedly operate in one place should become seasoned, learning how users' activities change object arrangements. Studying this ability requires long histories linking object states to the activities behind their changes. We introduce Seasoned Place, a real-world benchmark spanning two rooms, 180 chronologically ordered sessions, and 362 object instances. It provides RGB-D, LiDAR, and IMU observations, persistent instance identities, per-session 6DoF poses and complete meshes, and event annotations explaining object changes. Five tasks evaluate both the construction of place histories and their use for mapping, prediction, and event inference. Experiments show that time supports prediction within familiar routines, while events become important when timestamp--event correspondence is disrupted. Under this condition, adding events to an LLM baseline using history and time raises receptacle accuracy on changed objects from 39.5\% to 79.9\%. These findings establish the importance of evaluating temporal regularities and activity context separately when developing seasoned robots.

\end{abstract}

\maketitle

\par\vspace{12pt}
\noindent\begin{minipage}{\textwidth}
  \noindent\includegraphics[width=50mm]{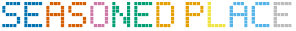}\par
  \vspace{5pt}
  \noindent\includegraphics[width=\linewidth,trim=28.5bp 3.8bp 3.8bp 3.8bp,clip]{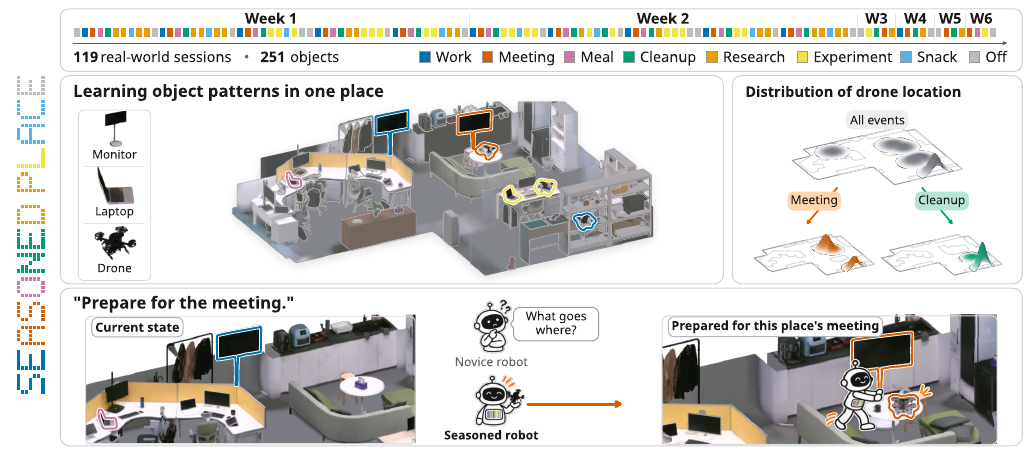}
  \captionsetup{font=small,skip=6pt,hypcap=false}
  \captionof{figure}{\textbf{From a place’s history to a seasoned robot.} Seasoned Place links repeated observations to object histories and events. Across 119 office sessions, it tracks 251 objects, revealing event-dependent placement patterns. The drone's location distributions illustrate how event conditions like meeting and cleanup refine expectations about where objects belong, enabling a seasoned robot to decide what and where to move when asked to ``prepare for the meeting.''}
  \label{fig:teaser}
\end{minipage}
\par

\clearpage
\ifshowtoc
  \setcounter{tocdepth}{2}
  {\setlength{\parskip}{0pt plus 1pt}\tableofcontents}
  \clearpage
\fi

\providecommand{\tbd}[1]{\textcolor{red}{[#1]}}

\section{Introduction}
\label{sec:intro}

People who live or work in a place for an extended period learn where objects belong and how their arrangements change with daily activities, enabling them to act more effectively in that place. Robots operating in the same place for months should likewise become increasingly seasoned through experience (Fig.~\ref{fig:teaser}). For example, when instructed to tidy a room after a meeting, a novice robot may recognize individual objects without knowing which have been moved or where to put them back. By contrast, a seasoned robot that has repeatedly observed the room before and after meetings can infer which objects to return and where without asking the user. Robots should therefore observe how a place changes with \textit{events}—activities through which users interact with the place. They should learn recurring patterns in these changes and use them to guide their actions, rather than treating change only as a nuisance to overcome.

Learning these patterns requires a \textit{history} linking object states across \textit{sessions}, each capturing the place at one time point, to the intervening events. These patterns depend on the place and its users, requiring repeated observations of the same place. Session times may suggest routine activities but cannot establish which events occurred.  A benchmark for seasoned robots therefore needs (i) long, ordered histories of real observations, (ii) persistent identities and 6DoF poses for all objects present in each session, (iii) events responsible for object changes, and (iv) tasks and evaluation protocols that measure how history and events support spatial understanding.

To the best of our knowledge, no existing benchmark satisfies all four requirements. Scene-understanding benchmarks represent places as static~\cite{scannet,scannetpp} or associate objects across a few rescans~\cite{3rscan,multiscan}. Datasets with many revisits lack object-level ground truth~\cite{lamar}, track few objects~\cite{predictivegraphs}, or lack long chronological histories of object changes~\cite{adt}. Event-linked changes are available within individual recordings~\cite{hdepic}, in simulation~\cite{dynamicthor,proactive}, or for about twenty objects~\cite{egg}. Methods that reason over object histories~\cite{hiper,ltmem,proactive} thus still lack real training and evaluation data combining long histories, object-level ground truth, and event records.

\begin{figure}[t]
    \centering
    \includegraphics[width=1\linewidth]{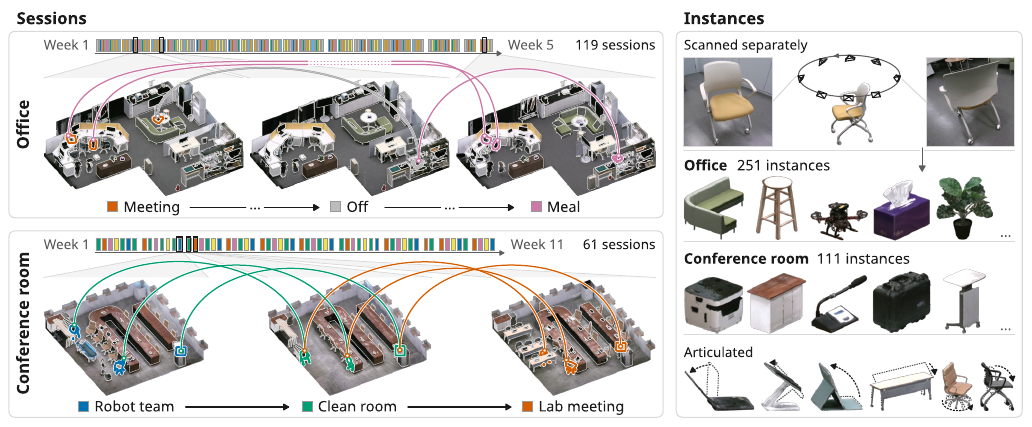}
    \caption{\textbf{Seasoned Place Benchmark.} The office (top) and conference room (bottom). Left: sessions ordered by time and colored by the preceding event. Boxed sessions are shown as 3D snapshots, with moved objects outlined in the event color and arcs connecting the same instance across sessions. Right: example instance meshes and object coordinate frames, reconstructed from separate scans (camera frusta), with articulation taken into account.}
    \label{fig:dataset-at-a-glance}
\end{figure}

We introduce Seasoned Place, a benchmark providing these histories and annotations for two real rooms, with events re-enacted on scripted schedules over 6 weeks in a lab office and 11 weeks in a shared conference room (Fig.~\ref{fig:dataset-at-a-glance}). An RGB-D, LiDAR, and IMU sensor rig recorded 180 sessions and 600K RGB-D frames across 15 event types. Each session provides measurements, a trajectory, and a semantic map containing every present instance's persistent identity, label, 6DoF pose, complete mesh, and supporting surface or container. Each addition, removal, movement, or state change between sessions is linked to its responsible events. The dataset tracks 362 instances and about 5,500 changes.

We define conventional tasks (CT), using only the evaluated session or session pair, and seasoned tasks (ST), additionally using accumulated history (Fig.~\ref{fig:tasks}). CT1 (semantic SLAM and mapping) maps individual sessions, while CT2 (cross-session change) associates objects and estimates changes, together evaluating the map construction and linking needed to build a history. Given this history and subsequent events, ST1 (seasoned SLAM and mapping) maps the current observations, while ST2 (seasoned prediction) predicts unobserved object states from a partial semantic map. ST3 (seasoned retrodiction) instead infers intervening events from the current map and history. These tasks assess spatial understanding needed for effective robot operation under partial observations or unreported events.

We evaluate state-of-the-art methods on the conventional tasks and provide \sysname, a reference system for semantic SLAM and cross-session matching. For seasoned tasks, we construct baselines using history and vary their access to time and events. In ST2, adding time improves the LLM baseline's receptacle accuracy on changed objects from 79.4\% to 89.0\% under routine schedules, with no further gain from events. When timestamp--event correspondence is disrupted, however, adding events raises accuracy from 39.5\% to 79.9\%. These results distinguish the benefits of temporal regularities and event information, while remaining errors in locating moved objects and recovering events highlight opportunities for improvement.

Our contributions are:
\begin{itemize}
    \item Seasoned Place, a real dataset of two rooms, 180 ordered sessions, and 362 object instances, with persistent identities, per-session 6DoF poses and complete meshes, and event-linked changes.
    \item Conventional and seasoned tasks evaluating the construction and use of place histories, with shared evaluation protocols and code.
    \item A reference system, \sysname, and controlled baseline evaluations showing that time supports routine prediction, while events improve prediction when timing becomes unreliable.
\end{itemize}

\providecommand{\cmark}{\ding{51}}
\providecommand{\xmark}{\ding{55}}

\begin{table}[t]
    \centering
    \caption{\textbf{Comparison of real indoor scene datasets.} Only Seasoned Place combines a large number of tracked objects, temporally ordered and timed sessions, recorded cause events for object changes, and per-session object poses and meshes. Places: number of places with two or more sessions (total number of places). Sessions: average number of sessions (min--max). Tracked obj.: object instances with consistent IDs across sessions. Changes: object instance changes between sessions. Ordered: whether the temporal order of sessions is available. Time: whether session timing information is provided. Event: whether the cause of each object change is recorded. Traj.: availability of camera trajectories. Map: type of scene representation. Object state: available object-level annotations. Observations: sensor modalities}
    \label{tab:dataset-comparison}

    \scriptsize
    \setlength{\tabcolsep}{1.4pt}
    \renewcommand{\arraystretch}{1.08}

    \begin{adjustbox}{max width=\linewidth}
    \begin{tabular}{@{}cccccccccccc@{}}
        \toprule
        & \multicolumn{2}{c}{Coverage}
        & \multicolumn{2}{c}{Object history}
        & \multicolumn{3}{c}{Session history}
        & \multicolumn{3}{c}{Ground truth}
        & Sensor \\
        \cmidrule(lr){2-3} \cmidrule(lr){4-5} \cmidrule(lr){6-8}
        \cmidrule(lr){9-11} \cmidrule(l){12-12}
        Dataset & Place & Sessions$^{\ast}$ & Tracked obj.$^{\ast}$
        & Changes$^{\ast}$ & Ordered & Time & Event & Traj. & Map
        & Object state & Observations \\
        \midrule

        ScanNet~\cite{scannet} & 486 (707) & 2.1 (1--7) & \xmark & \xmark
        & \xmark & \xmark & \xmark & \cmark & sem & 3D mask & RGB-D \\

        ScanNet++~\cite{scannetpp} & 0 (460) & 1 & \xmark & \xmark
        & \xmark & \xmark & \xmark & \cmark & sem & 3D mask
        & RGB-D, DSLR, laser scan \\

        \midrule
        3RScan~\cite{3rscan} & 478 (478) & 3.1 (2--12) & 32 (2--147)$^{\dagger}$
        & 9.1 (0--93)$^{\dagger}$
        & \xmark & \xmark & \xmark & \cmark & sem & 3D mask; pose$^{\dagger}$
        & RGB-D \\

        HD-EPIC~\cite{hdepic} & 9 (9) & 17.3 (9--27) & \xmark & \xmark
        & \cmark & \cmark & $\triangle$ & \cmark & pcl
        & 2D box; 3D center$^{\dagger}$ & RGB, gray, IMU \\

        \midrule
        EGG~\cite{egg} & 2 (2) & 4.5 (2--7) & 13 (8--18) & \xmark
        & \cmark & \cmark & $\triangle$ & \xmark & pcl & 2D mask & RGB-D \\

        LT-VQA~\cite{ltmem} & 3 (3) & 10 & 10 & 21 (19--23)
        & \cmark & $\triangle$ & \xmark & \xmark & pcl
        & change label, distance & RGB \\

        PredictiveGraphs~\cite{predictivegraphs} & 1 (1) & 84 & 21 & 1,063
        & \cmark & \cmark & \xmark & \xmark & pcl & pose, box & RGB-D \\

        \midrule
        \textbf{Seasoned Place (ours)} & \textbf{2 (2)} & \textbf{90 (61\textendash 119)}
        & \textbf{181 (111\textendash 251)} & \textbf{2,739 (2,508\textendash 2,969)}
        & \cmark & \cmark & \cmark & \cmark & \textbf{sem}
        & \textbf{pose, mesh} & \textbf{RGB-D, LiDAR, IMU} \\

        \bottomrule
    \end{tabular}
    \end{adjustbox}

    \vspace{3pt}
    \raggedright
    $^{\ast}$: per place. --: not reported or not applicable. $^{\dagger}$: recorded only for objects that changed or were moved
\end{table}

\section{Related Work}
\label{sec:related-work}

\noindent\textbf{Scene datasets and benchmarks.}
Large 3D scene datasets provide detailed reconstructions and semantic instance annotations for indoor environments~\cite{scannet,scannetpp}. Their primary focus is spatial reconstruction and recognition rather than learning how a particular place changes through repeated activities. Repeated-scan datasets capture changes in object arrangements and articulation states~\cite{3rscan,multiscan}. In particular, 3RScan provides instance correspondences and 6DoF transformations for changed objects across scans, but contains only 2--12 scans per environment. Long-term localization datasets such as LaMAR provide many revisits and accurate camera trajectories, rather than object change annotations~\cite{lamar}. Egocentric datasets offer complementary information: HD-EPIC provides detailed action annotations and 3D locations of moved objects~\cite{hdepic}, while Aria Digital Twin provides precise object poses and trajectories during activity recordings~\cite{adt}. 

DynamicTHOR and HOMER+ provide object histories driven by activity schedules in simulation~\cite{dynamicthor,proactive,slatepro}. Among real-world datasets, PredictiveGraphs records 84 scans over three weeks in a laboratory with 21 movable objects, supporting prediction from temporal routines~\cite{predictivegraphs}. EGG links events to object identities and position histories using RGB-D recordings of interactions with 21 objects~\cite{egg}. Seasoned Place combines long, ordered, and timestamped histories of many tracked objects with per-session 6DoF poses and complete meshes for all present instances, and recorded cause events for each change (Tab.~\ref{tab:dataset-comparison}).

\noindent\textbf{Spatial understanding with history.}
Existing methods use past observations for memory retrieval, map maintenance, and prediction. ReMEmbR retrieves timestamped and spatially grounded video captions for question answering and navigation~\cite{remembr}. LT-Mem preserves object identities, state transitions, and accumulated statistics across sessions for temporal reasoning~\cite{ltmem}, while EGG connects human activities to participating objects and their position histories~\cite{egg}. Predictive approaches model different aspects of environmental change. FreMEn represents periodic variations in environment states~\cite{fremen}, HiPer learns object persistence beliefs~\cite{hiper}, and PredictiveGraphs forecasts object locations by integrating persistence estimation with scene graphs~\cite{predictivegraphs}. DeltaVSG instead learns object change likelihoods from paired scans, using unordered and symmetric pairs for data augmentation~\cite{3dvsg}.

Constructing and maintaining a place's history builds on several lines of work. Object-level SLAM and 3D scene graphs construct object maps within individual sessions~\cite{slampp,symmetryslam,hydra,conceptgraphs}. Cross-session methods associate objects and align observations across visits~\cite{3rscan,sgaligner,livingscenes,react,bye,rescene4d}, while change-aware mapping detects changes and updates maps as the environment evolves~\cite{panopticmultitsdfs,pocd,povslam,khronos,dynamem,clsplats}. Seasoned Place connects these capabilities through object-level ground truth across sessions: CT1 evaluates within-session SLAM and mapping, and CT2 evaluates cross-session association and change detection. ST1--3 then assess how accumulated history supports mapping, prediction, and event inference (Sec.~\ref{subsec:tasks}).

\section{Seasoned Place}

\providecommand{\rev}[1]{#1}

\subsection{Dataset}
\label{subsec:dataset}

Seasoned Place records two real rooms under scripted event schedules (Fig.~\ref{fig:dataset-at-a-glance}), providing sensor measurements, semantic maps, and event records linking object changes across sessions.

\subsubsection{Places, Sessions, and Events}
\label{subsubsec:places}

A \emph{place} is a single room. We record an office ($55\,\mathrm{m}^2$) used by one lab, with frequent daily activities and many small objects, and a shared conference room ($68\,\mathrm{m}^2$) used by the lab and its three teams, with weekly meetings and larger furniture changes. An \emph{event} is a user activity, such as a meal or meeting. A \emph{session} records the resulting object arrangement at one time point and is named after the preceding event. One or more events may occur between consecutive sessions.

\begin{figure}[t]
    \centering
    \includegraphics[width=\linewidth]{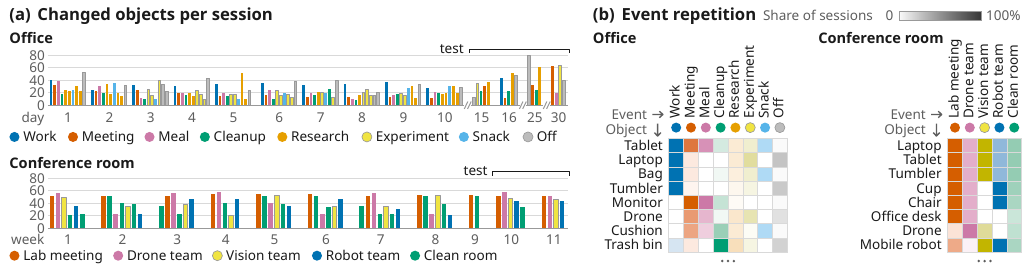}
    \caption{\textbf{Changes in Seasoned Place.} Colors denote events. (a) Changed instances per session relative to the previous session; brackets mark the test phase. (b) Proportion of sessions of each event type in which an object changes beyond a small shift, shown for the 12 most frequently changing objects per place.}
    \label{fig:dataset-changes}
\end{figure}

Events were re-enacted according to scripted schedules. The office contains 119 sessions, including an initial session: all ten daily events were captured in weeks 1--2, followed by captures on four selected days in weeks 3--6. The conference room contains 61 sessions over 11 weeks. Repeated events produce recurring object changes (Fig.~\ref{fig:dataset-changes}). The \emph{history phase} (office weeks 1--2; conference room weeks 1--9) provides observations for learning these patterns. The later \emph{test phase} contains 18 office sessions and 9 conference room sessions, including revisits after gaps and rearrangements in the office, to evaluate whether learned patterns remain applicable.

\subsubsection{Sensors and Captures}
\label{subsubsec:sensors}

A hand-carried rig holds an Intel RealSense D455 RGB-D camera ($1280 \times 720$, $30\,\mathrm{Hz}$) and an Ouster OS1-64 LiDAR ($64 \times 1024$, $10\,\mathrm{Hz}$), each with an IMU, sharing a common clock. Each session has three captures that differ in how thoroughly they cover the room. We release two of them, SEMI and SPARSE, as the measurements $\mathcal{M}_i$ (359 captures, 600K RGB-D frames, and $5.6\,\mathrm{h}$ of recordings) with calibration data~\cite{kalibr}. The third and most thorough, DENSE, is used only to construct the ground truth and is not released.

\subsubsection{Ground Truth}
\label{subsubsec:ground-truth}

Each session $i$ provides a sensor trajectory $\mathcal{T}_i$ and a semantic map $\mathcal{S}_i$ containing instance IDs, labels, 6DoF poses, and meshes. A scene delta $\Delta\mathcal{S}_{pc}$ records changes between consecutive sessions $p$ and $c$. Without motion capture, we validate annotations against sensor measurements withheld from fitting where possible.

\noindent\textbf{Trajectories}
are constructed using GLIM~\cite{glim} with loop closures~\cite{megaloc,superpoint,lightglue,scancontext,kissmatcher}, scan-to-map registration~\cite{smallgicp}, and factor-graph fusion~\cite{gtsam} of LiDAR-inertial, ORB-SLAM3~\cite{orbslam3}, and RGB-D constraints. This yields $30\,\mathrm{Hz}$ camera poses in a common world frame per place. Held-out LiDAR points have a median RMS distance of $11$--$12\,\mathrm{mm}$ to the map, compared with $10.8\,\mathrm{mm}$ for a static calibration board.

\noindent\textbf{Instances}
include objects and the room background, each with a persistent ID, label, and mesh. Most objects were scanned separately and reconstructed using SAM~3~\cite{sam3} segmentation, RGB-D fusion, and ShapeR~\cite{shaper} completion; others use fitted cuboids or templates. Articulated objects have session-specific states. The median point-to-mesh distance is $2.7\,\mathrm{mm}$, within the depth noise, and silhouette IoU against masks in unused views is $0.91$ (median). ShapeR-completed surfaces are generated rather than observed.

\noindent\textbf{Instance poses}
are fitted to DENSE observations using ICP and FoundationPose~\cite{foundationpose} hypotheses, followed by manual refinement for changed instances. Unobservable objects (e.g., a drill) are positioned by annotation rules. Depth renderings in SEMI and SPARSE views~\cite{tless} yield a median residual of $12\,\mathrm{mm}$ for changed instances, comparable to unchanged instances and close to static background objects ($10$--$11\,\mathrm{mm}$).

\noindent\textbf{Scene deltas}
are derived from support graphs and manual change logs. Each changed instance records its change type, supporting surface or container and pose before and after the change, and the responsible event or events.

\subsection{Benchmark Tasks}
\label{subsec:tasks}

\begin{figure}[t]
    \centering
    \includegraphics[width=\linewidth]{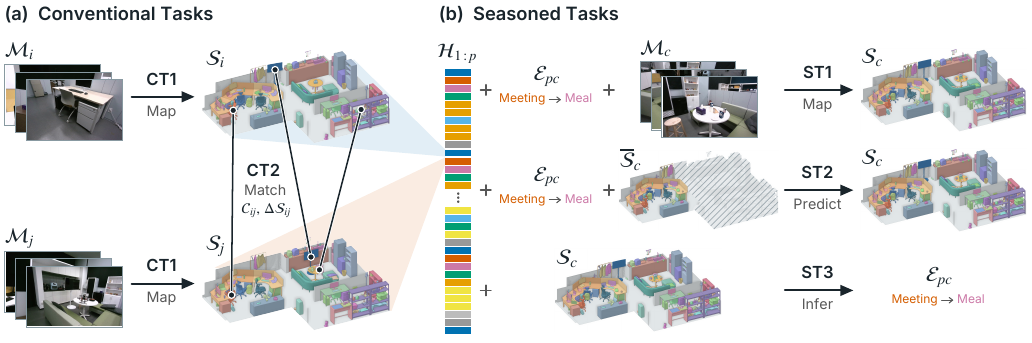}
    \caption{\textbf{Benchmark tasks.} (a) Conventional tasks use only the evaluated session or session pair. CT1 constructs a semantic map from sensor measurements, and CT2 recovers object correspondences and scene changes between two maps. (b) Seasoned tasks additionally use the history $\mathcal{H}_{1:p}$, a sequence of session maps colored by event. ST1 maps the current session, ST2 completes a partial map, and ST3 infers the intervening events. Trajectories are omitted.}
    \label{fig:tasks}
\end{figure}

Our tasks cover the stages of building and using a place's history. A robot first constructs session maps and associates objects across visits. These maps and the intervening events form a history, which can then support mapping, prediction of unobserved objects, and inference of unreported events. We define two conventional tasks (CT) using only the evaluated session or session pair, and three seasoned tasks (ST) additionally using accumulated history (Fig.~\ref{fig:tasks}).

\subsubsection{Notation}

For a place, $i$ and $j$ index sessions, and $p$ and $c$ denote a previous and the current session. Session $i$ starts at $t_i$ and provides sensor measurements $\mathcal{M}_i$ (any subset of RGB-D, LiDAR, and IMU) and a trajectory $\mathcal{T}_i$. Its semantic map $\mathcal{S}_i=(t_i,\mathcal{O}_i)$ contains instances $\mathcal{O}_i$, each with an ID, label, 6DoF pose, and shape (an object-centric point cloud or mesh). The ordered event sequence $\mathcal{E}_{pc}$ records events between sessions $p$ and $c$. A history links session maps through these sequences:
\begin{equation}
    \mathcal{H}_{1:p} =
    \big[\,\mathcal{S}_1
    \xrightarrow{\mathcal{E}_{12}} \mathcal{S}_2
    \xrightarrow{\mathcal{E}_{23}} \cdots
    \xrightarrow{\mathcal{E}_{p-1,p}} \mathcal{S}_p\,\big].
    \label{eq:history}
\end{equation}

The correspondence $\mathcal{C}_{ij}$ contains ID pairs identifying the same object across sessions. The scene delta $\Delta\mathcal{S}_{ij}$ records additions, removals, movements with pose changes, and state changes with updated shapes. After resolving identities and aligning coordinate frames,
$\mathcal{S}_j=\mathcal{S}_i\oplus\Delta\mathcal{S}_{ij}$,
where $\oplus$ applies the instance changes and updates the timestamp. A bar denotes partial coverage of a place: $\bar{\mathcal{M}}_i$ and $\bar{\mathcal{S}}_i$.

CT inputs use session-local IDs and world frames. For ST, maps within the history and the current map share persistent IDs and a common world frame; only previously unseen instances receive new IDs. Mapping and change detection may use partial inputs and cover the observed regions. ST2 instead requires completing a partial input map into a full map.

\subsubsection{Conventional Tasks}

\noindent\textbf{CT1 (semantic SLAM and mapping).}
Given one session's measurements, the goal is to construct its semantic map with either a jointly estimated trajectory (SLAM),
$\mathcal{M}_i\rightarrow\mathcal{T}_i,\mathcal{S}_i$,
or a given trajectory (mapping),
$\mathcal{M}_i+\mathcal{T}_i\rightarrow\mathcal{S}_i$.
SLAM is evaluated online, under real-time replay with fixed compute, and offline, without a time limit. Mapping is evaluated offline with ground-truth trajectories. We evaluate trajectories using absolute and relative pose errors (APE, RPE) in translation and rotation, and tracking failures. Maps are evaluated by class-agnostic instance F1, using one-to-one matching at IoU thresholds of 0.25 and 0.50.

\noindent\textbf{CT2 (cross-session change).}
Given two sessions as measurements or semantic maps, the goal is to recover object correspondences and scene changes:
$(\mathcal{M}_i\text{ or }\mathcal{S}_i),\,
(\mathcal{M}_j\text{ or }\mathcal{S}_j)
\rightarrow\mathcal{C}_{ij},\,\Delta\mathcal{S}_{ij}$.
Session-local IDs and world frames require both association and alignment. We report matching precision, recall, and F1, and change classification accuracy for added, removed, and moved objects and overall. Motion accuracy is the fraction of objects present in both sessions that are correctly matched and whose estimated pose changes are within $10\,\mathrm{cm}$ and $10^\circ$, or $20\,\mathrm{cm}$ and $20^\circ$, of ground truth. Per-session ground-truth poses support evaluation between consecutive sessions or revisits weeks apart.

\subsubsection{Seasoned Tasks}

Seasoned tasks use the accumulated history $\mathcal{H}_{1:p}$. Events $\mathcal{E}_{pc}$ since session $p$ are provided in ST1 and ST2 and inferred in ST3.

\noindent\textbf{ST1 (seasoned SLAM and mapping).}
History provides prior object states and location patterns, while events indicate likely changes. ST1 adds both to CT1 to construct the current semantic map in the history's IDs and world frame, with either a jointly estimated trajectory (SLAM),
$\mathcal{H}_{1:p}+\mathcal{E}_{pc}+\mathcal{M}_c
\rightarrow\mathcal{T}_c,\mathcal{S}_c$,
or a given trajectory (mapping),
$\mathcal{H}_{1:p}+\mathcal{E}_{pc}+\mathcal{M}_c+\mathcal{T}_c
\rightarrow\mathcal{S}_c$.
The history contains maps constructed by the method. Shared IDs and coordinates allow $\mathcal{C}_{pc}$ and $\Delta\mathcal{S}_{pc}$ to be derived from $\mathcal{S}_p$ and $\mathcal{S}_c$, so ST1 uses the metrics of both CT1 and CT2.

\noindent\textbf{ST2 (seasoned prediction).}
Given the history, intervening events, and a partial current map, ST2 predicts whether and where unobserved objects are present, completing the full map:
$\mathcal{H}_{1:p}+\mathcal{E}_{pc}+\bar{\mathcal{S}}_c
\rightarrow\mathcal{S}_c$.
We report receptacle accuracy for moved, removed, and added objects and overall, together with change-detection precision, recall, and F1.

\noindent\textbf{ST3 (seasoned retrodiction).}
Given the history and current map, ST3 infers the intervening events in temporal order:
$\mathcal{H}_{1:p}+\mathcal{S}_c\rightarrow\mathcal{E}_{pc}$.
Patterns linking past events to object changes support inference when activities are unreported. We report top-1 accuracy, event-type precision, recall, and F1, event-set exact-match accuracy, and the mean number of inferred event types.

\subsubsection{Evaluation Protocol}

\noindent\textbf{CT and ST sets.}
The CT set contains 50 sessions and 50 pairs in the office, and 25 of each in the conference room, spanning both history and test phases. Pairs cover consecutive sessions, repeated or different events days or weeks apart, large rearrangements, and later revisits.
The ST set contains consecutively captured session pairs $(p,c)$, possibly separated by multiple events, each with history up to $p$. Training data (office days 1--9; conference room weeks 1--7) are excluded from scoring. The remaining history phase provides 18 in-distribution (ID) pairs with their original timestamps. The test phase provides 24 out-of-distribution (OOD) pairs, whose timestamps $(t_p,t_c)$ are reassigned from pairs with different events, disrupting timestamp--event correspondence.

\noindent\textbf{Inputs and scoring.}
Methods receive all SPARSE RGB-D frames ($30\,\mathrm{Hz}$) and the ground-truth initial pose. When provided, trajectories come from ORB-SLAM3~\cite{orbslam3} or ground truth. For ST2, $\bar{\mathcal{S}}_c$ covers one region; in the office, this excludes the region of the latest event.
For mapping and change detection, we score observable instances and surfaces after aligning each map through the SE(3) alignment of its trajectory to ground truth. In CT2 and ST1, movement is defined by a pose change of at least $10\,\mathrm{cm}$ or $10^\circ$; correct movement predictions also require correct association. Additions and removals are evaluated only where the corresponding location is observed in the other session. Visually indistinguishable instances are interchangeable.

\section{\Sysname: Reference System for Conventional Tasks}
\label{sec:system}

\begin{figure}[t]
    \centering
    \includegraphics[width=0.62\linewidth]{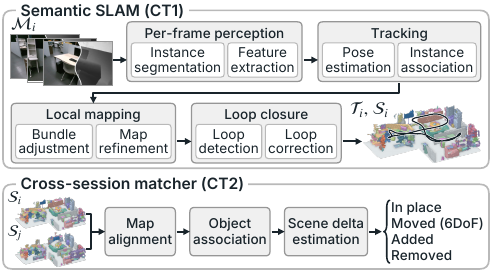}
    \caption{\textbf{\Sysname.} Overview of semantic SLAM (top) and the cross-session matcher (bottom).}
    \label{fig:system}
\end{figure}

Our RGB-D reference system, \sysname, consists of two parts: semantic SLAM (CT1) and a cross-session matcher (CT2) (Fig.~\ref{fig:system}).

\noindent\textbf{Semantic SLAM (CT1).}
Each map instance stores a 6DoF pose, label, point cloud, appearance descriptors, and 3D landmarks. \emph{Per-frame perception} segments instances with YOLOE~\cite{yoloe} and extracts DeDoDe~\cite{dedode} keypoints, depth-based geometry, and DINOv3~\cite{dinov3} and SigLIP~2~\cite{siglip2} appearance features.
\emph{Tracking} estimates camera poses from frame-to-frame keypoint matches. It then associates masks one-to-one with map instances using 3D boxes, appearance, and point overlap, creates unmatched instances, and refines poses against instance landmarks.
\emph{Local mapping} bundle-adjusts covisible keyframes and landmarks, updates instance poses, and merges duplicates.
\emph{Loop closure} corrects drift on revisits by pose-graph optimization. Camera poses and instances form $\mathcal{T}_i$ and $\mathcal{S}_i$.

\noindent\textbf{Cross-session matcher (CT2).}
\emph{Map alignment} registers $\mathcal{S}_i$ and $\mathcal{S}_j$ by point-to-plane ICP~\cite{icp} with a Tukey loss. \emph{Object association} matches overlapping instances one-to-one using appearance and overlap, followed by appearance-based matching of the remainder, rejecting relocations contradicted by depth observations. These matches form $\mathcal{C}_{ij}$.
\emph{Scene delta estimation} scores motion hypotheses from appearance correspondences and ICP by overlap, appearance agreement, and free-space violation. Motion is accepted only when the best moving hypothesis clearly exceeds the no-motion hypothesis in overlap. \enlargethispage{\baselineskip}Accepted motions above a threshold define moved instances; unmatched instances in $i$ are removed and those in $j$ added, forming $\Delta\mathcal{S}_{ij}$.

\section{Experiments}
\label{sec:experiments}

Following Sec.~\ref{subsec:tasks}, we evaluate existing methods and \sysname on conventional tasks (Sec.~\ref{subsec:exp-ct}), and task-specific baselines on seasoned tasks (Sec.~\ref{subsec:exp-st}).

\subsection{Conventional Tasks}
\label{subsec:exp-ct}

\begin{table}[b]
    \centering
    \footnotesize
    \setlength{\tabcolsep}{2.5pt}
    \caption{\textbf{CT1 results.} Top: class-agnostic instance F1 at IoU 0.25 (@.25) and 0.50 (@.50). SLAM online and offline: ORB-SLAM3 trajectories for all methods but ours, computed alongside each method online. Mapping: ground-truth trajectories. Khronos and REACT process few frames under real-time replay, leaving their maps nearly empty. Bottom: APE and RPE (t: cm, r: $^\circ$) and failed sessions (Fail) of the trajectories used in the SLAM settings; APE and RPE exclude failed sessions. Bold: best per column and setting.}
    \label{tab:ct1}
    \begin{adjustbox}{max width=\linewidth}
    \begin{tabular}{l cccc cccc cccc}
        \toprule
        \emph{Mapping} & \multicolumn{4}{c}{SLAM online} & \multicolumn{4}{c}{SLAM offline} & \multicolumn{4}{c}{Mapping} \\
        \cmidrule(lr){2-5} \cmidrule(lr){6-9} \cmidrule(lr){10-13}
        & \multicolumn{2}{c}{Office} & \multicolumn{2}{c}{Conf. room} & \multicolumn{2}{c}{Office} & \multicolumn{2}{c}{Conf. room} & \multicolumn{2}{c}{Office} & \multicolumn{2}{c}{Conf. room} \\
        \cmidrule(lr){2-3} \cmidrule(lr){4-5} \cmidrule(lr){6-7} \cmidrule(lr){8-9} \cmidrule(lr){10-11} \cmidrule(lr){12-13}
        Method & @.25 & @.50 & @.25 & @.50 & @.25 & @.50 & @.25 & @.50 & @.25 & @.50 & @.25 & @.50 \\
        \midrule
        Khronos~\cite{khronos}             & 0.001 & 0.001 & 0.000 & 0.000 & 0.240 & 0.066 & 0.224 & 0.037 & 0.316 & 0.122 & 0.252 & 0.054 \\
        REACT~\cite{react}                 & 0.022 & 0.008 & 0.000 & 0.000 & 0.107 & 0.026 & 0.242 & 0.030 & 0.114 & 0.041 & 0.345 & 0.118 \\
        OVO~\cite{ovo}                     & 0.395 & 0.209 & 0.386 & 0.174 & 0.426 & 0.254 & 0.363 & 0.213 & 0.444 & 0.290 & 0.393 & 0.285 \\
        ConceptGraphs~\cite{conceptgraphs} & 0.374 & 0.173 & 0.316 & 0.101 & 0.572 & 0.344 & 0.500 & 0.234 & 0.590 & 0.389 & 0.522 & 0.299 \\
        Glasses~\cite{glasses}             & 0.414 & 0.221 & 0.295 & 0.105 & 0.574 & 0.329 & 0.464 & 0.210 & 0.643 & 0.474 & 0.582 & 0.454 \\
        \midrule
        Ours & \textbf{0.630} & \textbf{0.400} & \textbf{0.594} & \textbf{0.370} & \textbf{0.638} & \textbf{0.406} & \textbf{0.613} & \textbf{0.400} & \textbf{0.695} & \textbf{0.514} & \textbf{0.660} & \textbf{0.531} \\
        \bottomrule
    \end{tabular}
    \end{adjustbox}

    \vspace{4pt}

    \begin{adjustbox}{max width=\linewidth}
    \begin{tabular}{l ccccc ccccc}
        \toprule
        \emph{Trajectory} & \multicolumn{5}{c}{Office} & \multicolumn{5}{c}{Conf. room} \\
        \cmidrule(lr){2-6} \cmidrule(lr){7-11}
        & \multicolumn{2}{c}{APE} & \multicolumn{2}{c}{RPE} & & \multicolumn{2}{c}{APE} & \multicolumn{2}{c}{RPE} & \\
        \cmidrule(lr){2-3} \cmidrule(lr){4-5} \cmidrule(lr){7-8} \cmidrule(lr){9-10}
        Tracker & t & r & t & r & Fail & t & r & t & r & Fail \\
        \midrule
        \multicolumn{11}{l}{\emph{Online}} \\
        ORB-SLAM3~\cite{orbslam3} & \textbf{3.69} & \textbf{0.57} & \textbf{3.77} & \textbf{0.56} & 1/50 & 8.58 & \textbf{0.95} & 6.48 & 0.85 & 4/25 \\
        Ours                      & 3.77 & 1.01 & 4.19 & 0.88 & \textbf{0/50} & \textbf{5.97} & 0.97 & \textbf{5.13} & \textbf{0.75} & \textbf{0/25} \\
        \midrule
        \multicolumn{11}{l}{\emph{Offline}} \\
        ORB-SLAM3~\cite{orbslam3} & \textbf{3.63} & \textbf{0.57} & \textbf{3.71} & \textbf{0.52} & \textbf{0/50} & 9.16 & 0.87 & 6.11 & \textbf{0.61} & 2/25 \\
        Ours                      & 3.99 & 0.89 & 4.08 & 0.81 & \textbf{0/50} & \textbf{5.00} & \textbf{0.76} & \textbf{4.07} & 0.64 & \textbf{0/25} \\
        \bottomrule
    \end{tabular}
    \end{adjustbox}
\end{table}

\noindent\textbf{Baselines.}
For CT1, we compare \sysname with ConceptGraphs~\cite{conceptgraphs}, Glasses~\cite{glasses}, OVO~\cite{ovo}, Khronos~\cite{khronos}, and REACT~\cite{react}. Baselines use the frame intervals of their public configurations. In both SLAM settings, baselines take an ORB-SLAM3~\cite{orbslam3} trajectory, computed alongside them under real-time replay online and on all frames offline, while ours jointly estimates the trajectory and semantic map.

For CT2, maps come from the SLAM offline setting: Khronos, REACT, and Glasses use their own maps; Living Scenes~\cite{livingscenes} uses our session maps; and SceneDiff~\cite{scenediff} uses RGB-D sequence pairs. We score each method's available outputs; implementation details are in the supplementary material.

\noindent\textbf{Results.}
\Sysname achieves the highest class-agnostic instance F1 in both places and all three settings (Tab.~\ref{tab:ct1}). Compared with SLAM offline, ground-truth trajectories improve instance F1 for every method. Compared with ORB-SLAM3, our translational APE is higher in the office ($3.77$ vs.\ $3.69\,\mathrm{cm}$ online, $3.99$ vs.\ $3.63\,\mathrm{cm}$ offline) but lower in the conference room ($5.97$ vs.\ $8.58\,\mathrm{cm}$ and $5.00$ vs.\ $9.16\,\mathrm{cm}$), where ORB-SLAM3 fails in 4 and 2 of 25 sessions, respectively.

In CT2 (Tab.~\ref{tab:ct2}), our cross-session matcher achieves the highest matching F1 (0.668 and 0.533) and overall change classification accuracy (51.0\% and 54.0\%) in the office and conference room, respectively. Motion accuracy (@10) reaches only 43.5\% and 33.6\%, so accurate object motion estimation remains challenging.

\begin{table}[t]
    \centering
    \footnotesize
    \setlength{\tabcolsep}{3pt}
    \caption{\textbf{CT2 results.} Matching P/R/F1; accuracy (\%) on added, removed, moved and all changed objects; share (\%) of objects in both sessions whose pose change is within 10\,cm and 10$^\circ$ (@10) or 20\,cm and 20$^\circ$ (@20). N/A: no pose output. All maps are built in the SLAM offline setting. Bold: best per column.}
    \label{tab:ct2}
    \begin{adjustbox}{max width=\textwidth}
    \begin{tabular}{l ccccccccc ccccccccc}
        \toprule
        & \multicolumn{9}{c}{Office} & \multicolumn{9}{c}{Conference room} \\
        \cmidrule(lr){2-10} \cmidrule(lr){11-19}
        & \multicolumn{3}{c}{Matching} & \multicolumn{4}{c}{Accuracy (\%)} & \multicolumn{2}{c}{Motion (\%)}
        & \multicolumn{3}{c}{Matching} & \multicolumn{4}{c}{Accuracy (\%)} & \multicolumn{2}{c}{Motion (\%)} \\
        \cmidrule(lr){2-4} \cmidrule(lr){5-8} \cmidrule(lr){9-10} \cmidrule(lr){11-13} \cmidrule(lr){14-17} \cmidrule(lr){18-19}
        Method (map) & P & R & F1 & Add & Rem. & Move & All & @10 & @20
                     & P & R & F1 & Add & Rem. & Move & All & @10 & @20 \\
        \midrule
        SceneDiff~\cite{scenediff} (RGB-D pair)  & 0.170 & 0.001 & 0.003 & 3.8 & 2.1 & 0.4 & 1.0 & N/A & N/A & 0.186 & 0.007 & 0.013 & 5.0 & 14.8 & 1.2 & 4.8 & N/A & N/A \\
        Khronos (own)                            & 0.660 & 0.194 & 0.300 & 10.4 & 15.0 & 0.0 & 3.1 & 18.0 & 18.7 & 0.558 & 0.053 & 0.097 & 12.8 & 16.6 & 0.0 & 5.5 & 4.6 & 4.8 \\
        REACT (own)                              & 0.744 & 0.039 & 0.074 & 0.0 & 0.0 & 7.9 & 6.0 & 1.1 & 2.1 & 0.452 & 0.063 & 0.111 & 0.0 & 1.3 & 10.7 & 7.1 & 0.3 & 1.1 \\
        Glasses (own)                            & 0.473 & 0.300 & 0.367 & 20.8 & 12.5 & 18.9 & 18.3 & 19.9 & 24.2 & 0.215 & 0.118 & 0.152 & 31.2 & 21.1 & 15.5 & 18.9 & 3.5 & 6.2 \\
        Living Scenes~\cite{livingscenes} (ours) & 0.120 & 0.114 & 0.117 & 12.5 & 6.1 & 11.6 & 11.0 & 3.2 & 5.0 & 0.175 & 0.150 & 0.161 & 27.0 & 37.2 & 22.3 & 26.1 & 2.4 & 5.1 \\
        Ours (ours) & \textbf{0.887} & \textbf{0.536} & \textbf{0.668} & \textbf{60.4} & \textbf{57.1} & \textbf{48.6} & \textbf{51.0} & \textbf{43.5} & \textbf{47.5} & \textbf{0.750} & \textbf{0.414} & \textbf{0.533} & \textbf{75.9} & \textbf{83.4} & \textbf{39.2} & \textbf{54.0} & \textbf{33.6} & \textbf{38.4} \\
        \bottomrule
    \end{tabular}
    \end{adjustbox}
\end{table}

\subsection{Seasoned Tasks}
\label{subsec:exp-st}

\begin{table}[b]
    \centering
    \footnotesize
    \setlength{\tabcolsep}{2.5pt}
    \caption{\textbf{ST1 results}, both places pooled. Instance F1 at IoU 0.25 and 0.50, matching P/R/F1, and accuracy (\%) on added, removed, moved and all changed objects. ID: 18 pairs at true visit times. OOD: 24 later pairs with another pair's visit times. All current maps are built in the mapping setting. Bold: best per block.}
    \label{tab:st1}
    \begin{adjustbox}{max width=\linewidth}
    \begin{tabular}{l ccccccccc}
        \toprule
        & \multicolumn{2}{c}{Inst. F1} & \multicolumn{3}{c}{Matching} & \multicolumn{4}{c}{Accuracy (\%)} \\
        \cmidrule(lr){2-3} \cmidrule(lr){4-6} \cmidrule(lr){7-10}
        Method & @.25 & @.50 & P & R & F1 & Add & Rem. & Move & All \\
        \midrule
        \multicolumn{10}{l}{\emph{ID}} \\
        Base                 & 0.748 & 0.617 & 0.842 & 0.840 & 0.841 & 84.3 & 3.2 & 28.1 & 33.5 \\
        Base + time          & \textbf{0.770} & 0.634 & 0.930 & \textbf{0.855} & \textbf{0.891} & \textbf{89.9} & 80.0 & \textbf{49.0} & \textbf{62.3} \\
        Base + time + events & 0.769 & \textbf{0.637} & \textbf{0.932} & 0.847 & 0.887 & 87.6 & \textbf{84.2} & 48.6 & \textbf{62.3} \\
        \midrule
        \multicolumn{10}{l}{\emph{OOD}} \\
        Base                 & 0.701 & 0.574 & 0.819 & 0.799 & 0.809 & 78.0 & 7.4 & 22.7 & 29.4 \\
        Base + time          & 0.716 & 0.588 & 0.890 & 0.810 & 0.848 & \textbf{78.8} & 53.7 & 37.0 & 46.8 \\
        Base + time + events & \textbf{0.725} & \textbf{0.595} & \textbf{0.917} & \textbf{0.812} & \textbf{0.862} & 77.3 & \textbf{73.5} & \textbf{51.4} & \textbf{59.5} \\
        \bottomrule
    \end{tabular}
    \end{adjustbox}
\end{table}

\noindent\textbf{Baselines.}
We construct task-specific baselines with three input configurations: Base, +time, and +time+events. Base uses the last map $\mathcal{S}_p$ in ST1 and map histories without timestamps or event labels in ST2 and ST3. ST1 +time additionally uses earlier maps. In ST3, +events provides historical event labels; the target events $\mathcal{E}_{pc}$ remain unknown.

\emph{ST1} predicts locations of objects in $\mathcal{S}_p$ and associates them with the current map from \sysname. Base retains their last locations. Extended variants distribute location probabilities over each object's historical locations using movement frequencies of same-label objects in matching time slots and events. Candidates are matched one-to-one, in descending probability, to current instances of the same label within $0.5\,\mathrm{m}$. Unmatched objects are retained if likely unchanged and removed otherwise.

\emph{ST2} uses STOT~\cite{proactive} and an LLM~\cite{gpt}, both receiving the partial current map and map history. Time and events are supplied as context features to STOT and text to the LLM.

\emph{ST3} uses the same LLM with map history and changes since $p$, compared against random, majority, time-slot majority, and first-order Markov baselines.

\noindent\textbf{Results.}
Tabs.~\ref{tab:st1}--\ref{tab:st3} compare ID pairs with original timestamps and later OOD pairs with reassigned timestamps (Sec.~\ref{subsec:tasks}). ST1 is evaluated in the mapping setting with ground-truth trajectories. We highlight three findings.

\begin{table}[t]
    \begin{minipage}[t]{0.52\linewidth}
        \renewenvironment{table}[1][]{}{}\begin{table}[t]
    \centering
    \footnotesize
    \setlength{\tabcolsep}{3pt}
    \renewcommand{\arraystretch}{1.03}
    \caption{\textbf{ST2 results}, both places pooled. Receptacle accuracy (\%) on moved, removed, added and all changed objects (218 in ID, 329 in OOD), and precision, recall and F1 (\%) of change detection. ID and OOD as in Tab.~\ref{tab:st1}. Bold: best per block.}
    \label{tab:st2}
    \begin{adjustbox}{max width=\linewidth}
    \begin{tabular}{l ccccccc}
        \toprule
        & \multicolumn{4}{c}{Receptacle accuracy (\%)} & \multicolumn{3}{c}{Change detection (\%)} \\
        \cmidrule(lr){2-5} \cmidrule(lr){6-8}
        Method & Move & Rem. & Add & All & P & R & F1 \\
        \midrule
        \multicolumn{8}{l}{\emph{ID}} \\
        STOT~\cite{proactive} & 33.9 & 78.9 & 30.6 & 53.8 & \textbf{97.1} & 61.0 & 74.9 \\
        STOT + time           & \textbf{55.8} & \textbf{92.7} & 50.5 & 71.4 & 95.4 & 75.8 & 84.5 \\
        STOT + time + events  & 53.3 & 90.8 & \textbf{62.4} & \textbf{73.2} & 96.4 & \textbf{81.0} & \textbf{88.0} \\
        \midrule
        LLM~\cite{gpt}        & 58.2 & \textbf{96.0} & 71.0 & 79.4 & \textbf{99.5} & 83.0 & 90.5 \\
        LLM + time            & \textbf{76.4} & \textbf{96.0} & 88.7 & \textbf{89.0} & 93.5 & \textbf{93.1} & 93.3 \\
        LLM + time + events   & 74.5 & \textbf{96.0} & \textbf{90.3} & \textbf{89.0} & 98.5 & 91.7 & \textbf{95.0} \\
        \midrule[\heavyrulewidth]
        \multicolumn{8}{l}{\emph{OOD}} \\
        STOT                  & 23.8 & 76.2 & 16.0 & 45.5 & 83.2 & 49.2 & 61.8 \\
        STOT + time           & 25.4 & 66.4 & 27.9 & 45.0 & 83.3 & 55.4 & 66.5 \\
        STOT + time + events  & \textbf{44.6} & \textbf{80.4} & \textbf{33.7} & \textbf{57.8} & \textbf{84.9} & \textbf{64.4} & \textbf{73.3} \\
        \midrule
        LLM                   & 32.5 & 66.9 & 30.6 & 47.7 & \textbf{95.4} & 50.8 & 66.3 \\
        LLM + time            & 27.5 & 51.0 & 31.6 & 39.5 & 90.4 & 42.9 & 58.1 \\
        LLM + time + events   & \textbf{71.2} & \textbf{88.1} & \textbf{74.5} & \textbf{79.9} & 94.5 & \textbf{83.9} & \textbf{88.9} \\
        \bottomrule
    \end{tabular}
    \end{adjustbox}
\end{table}

    \end{minipage}\hfill
    \begin{minipage}[t]{0.45\linewidth}
        \renewenvironment{table}[1][]{}{}\begin{table}[t]
    \centering
    \footnotesize
    \setlength{\tabcolsep}{3pt}
    \caption{\textbf{ST3 results}, both places pooled. Top-1 accuracy, set precision, recall, F1 and exact match (\%) of the inferred events, and the mean number of answered event types (Types). ID and OOD as in Tab.~\ref{tab:st1}. Bold: best within ID and OOD.}
    \label{tab:st3}
    \begin{adjustbox}{max width=\linewidth}
    \begin{tabular}{l cccccc}
        \toprule
        Method & Top-1 & P & R & F1 & Exact & Types \\
        \midrule
        \multicolumn{7}{l}{\emph{ID}} \\
        Random              & 21.0 & 21.0 & 13.6 & 16.0 & 6.2 & 1.00 \\
        Majority            & 50.0 & 50.0 & 27.8 & 35.2 & 5.6 & 1.00 \\
        Time-slot majority  & \textbf{94.4} & \textbf{94.4} & \textbf{91.7} & \textbf{92.6} & \textbf{88.9} & 1.39 \\
        Markov              & 83.3 & 77.8 & 66.7 & 70.4 & 50.0 & 1.22 \\
        \cmidrule(lr){1-7}
        LLM~\cite{gpt}      & 72.2 & 73.1 & 66.7 & 63.9 & 22.2 & 1.50 \\
        LLM + time          & 61.1 & 67.6 & 61.1 & 59.3 & 22.2 & 1.56 \\
        LLM + time + events & 88.9 & 88.9 & 88.9 & 88.9 & \textbf{88.9} & 1.44 \\
        \midrule[\heavyrulewidth]
        \multicolumn{7}{l}{\emph{OOD}} \\
        Random              & 28.2 & 28.2 & 13.2 & 17.6 & 1.4 & 1.00 \\
        Majority            & 66.7 & 66.7 & 31.6 & 41.8 & 4.2 & 1.00 \\
        Time-slot majority  & 12.5 & 31.2 & 24.3 & 26.4 & 0.0 & 1.38 \\
        Markov              & 79.2 & 64.6 & 37.8 & 45.3 & 4.2 & 1.29 \\
        \cmidrule(lr){1-7}
        LLM                 & 70.8 & 71.5 & 65.3 & 66.1 & 25.0 & 2.21 \\
        LLM + time          & 54.2 & 71.9 & 65.3 & 65.5 & 25.0 & 2.38 \\
        LLM + time + events & \textbf{95.8} & \textbf{91.3} & \textbf{86.1} & \textbf{87.4} & \textbf{62.5} & 2.04 \\
        \bottomrule
    \end{tabular}
    \end{adjustbox}
\end{table}
    \end{minipage}
\end{table}

(1)~\emph{Time supports prediction within familiar routines.}
On ID pairs, history and time raise ST1 overall change classification accuracy from 33.5\% to 62.3\%. Time raises ST2 LLM receptacle accuracy from 79.4\% to 89.0\%, with no further accuracy gain from events. ST3 time-slot majority reaches an event-set F1 of 92.6.

(2)~\emph{Events help when timestamps become unreliable.}
On OOD pairs, time reduces ST2 LLM receptacle accuracy from 47.7\% to 39.5\%. Adding events raises it to 79.9\%, improves STOT from 45.0\% to 57.8\%, and raises ST1 overall change classification accuracy from 46.8\% to 59.5\%. In ST3, time-slot majority achieves only 26.4 F1, while historical event labels improve the LLM from 65.5 to 87.4 F1.

(3)~\emph{Object changes and events remain difficult to recover.}
Even with events, OOD moved-object classification accuracy is 51.4\% in ST1. ST2 places 44.6\% (STOT) and 71.2\% (LLM) of moved objects at the correct receptacles, while ST3 recovers the exact event set for 62.5\% of pairs.

\section{Conclusion}
\label{sec:conclusion}

We presented Seasoned Place, a benchmark connecting long histories of real observations, persistent object annotations, and the activities behind object changes. Its conventional and seasoned tasks evaluate both constructing these histories and using them for mapping, prediction, and event inference. Our results show that temporal regularities support prediction within familiar routines, while event information improves prediction when timestamp--event correspondence breaks down. Locating moved objects and recovering intervening events remain challenging. Seasoned Place makes these capabilities measurable, supporting the development of robots whose understanding grows through experience in a place. Becoming seasoned means learning a place through its changes.

\FloatBarrier
\section*{LLM Usage Statement}
We used ChatGPT (OpenAI) and Claude Code (Anthropic) as assistants. Specifically, ChatGPT helped with figure preparation, and Claude Code with drafting, revising and editing text and with implementing, running and debugging code. The authors made all research decisions and verified all AI-assisted content. An LLM also serves as a baseline in Sec.~\ref{subsec:exp-st}.

{\raggedright
\bibliographystyle{template/abbrvnat}
\bibliography{style/bib}
}

\appendixstart

\section{Extended Related Work}
\label{sec:supp-related}

Sec.~\ref{sec:related-work} covers only the closest prior work, and Secs.~\ref{sec:supp-rw-datasets} and~\ref{sec:supp-rw-history} follow its two parts in more detail. For each group of prior work, we state what it provides and which requirements of a benchmark for seasoned robots (Sec.~\ref{sec:intro}) it leaves open: (i) long, ordered histories of real observations, (ii) persistent identities and 6DoF poses for all objects present in each session, (iii) the events responsible for object changes, and (iv) tasks that measure how history and events support spatial understanding. Fig.~\ref{fig:supp-dataset-comparison} shows the closest prior works side by side.

\subsection{Scene Datasets and Benchmarks}
\label{sec:supp-rw-datasets}

\newsavebox{\datasetComparisonCaption}
\newdimen\datasetComparisonHeight
\newcommand{\datasetComparisonPlate}[2]{%
  \setbox\datasetComparisonCaption=\vbox{%
    \hsize=\linewidth
    \captionsetup{position=bottom,skip=4pt}%
    #2\par}%
  \datasetComparisonHeight=\dimexpr\textheight-\ht\datasetComparisonCaption-\dp\datasetComparisonCaption-1pt\relax
  \vbox to \textheight{%
    \vfil
    \hbox to \linewidth{\hfil
      #1%
      \hfil}%
    \nointerlineskip
    \box\datasetComparisonCaption
    \vfil}%
}

\begin{figure}[p]
  \datasetComparisonPlate{\includegraphics[width=\linewidth,height=\datasetComparisonHeight,keepaspectratio]{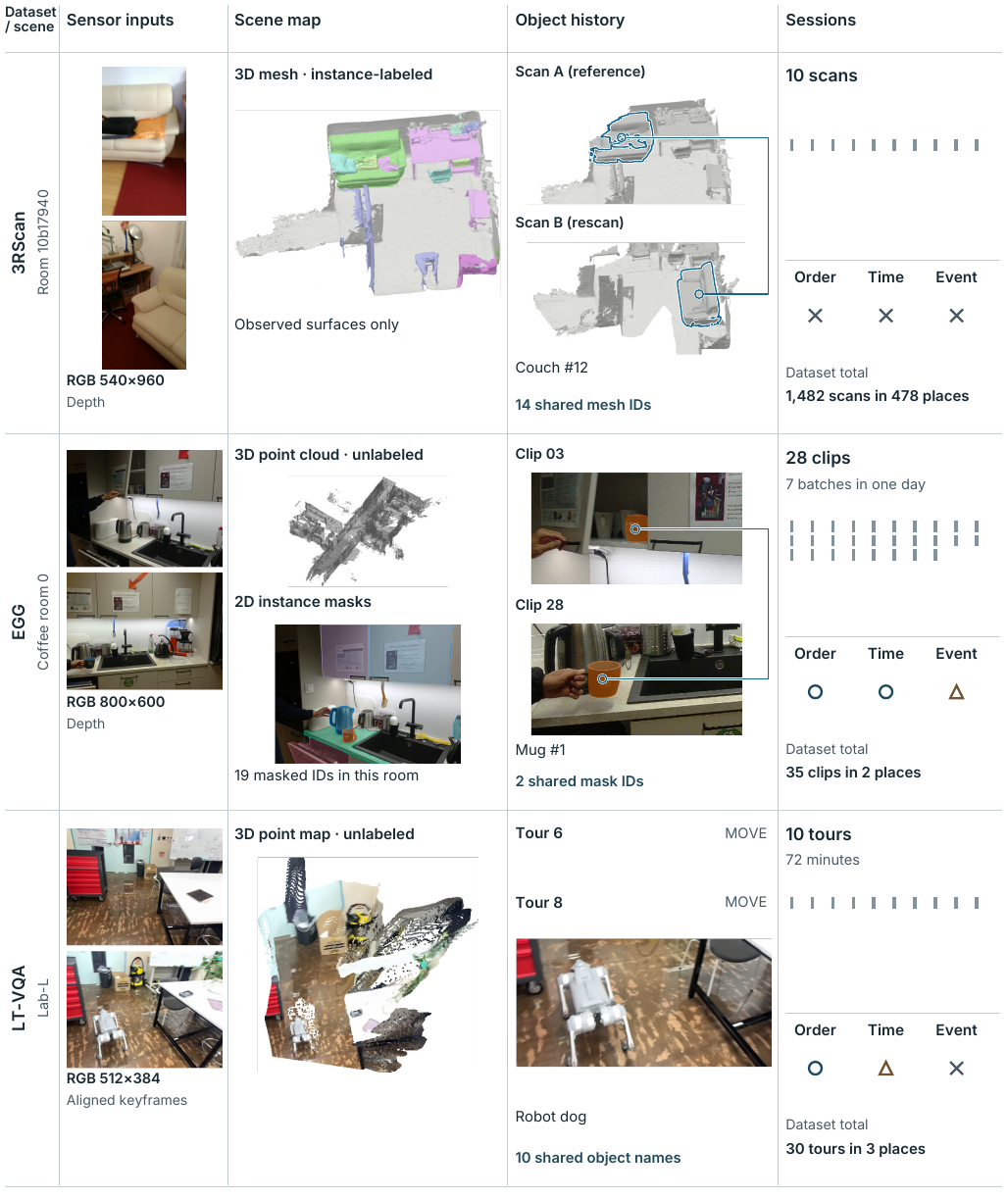}}{%
    \caption{\textbf{The closest prior datasets and Seasoned Place, drawn from their releases with the same conventions.} Each row shows one place: RGB views, the scene map in its released form, one object followed across two sessions, and how the sessions are ordered and whether the cause of each change is recorded. Blue lines link the same object. 3RScan keeps mesh IDs across a reference scan and unordered rescans, EGG keeps 2D mask IDs across clips recorded on one day, and LT-VQA labels changes of named objects across ten ordered tours without 3D positions. PredictiveGraphs and Seasoned Place follow on the next page.}%
    \label{fig:supp-dataset-comparison}%
  }
\end{figure}

\begin{figure}[p]
\ContinuedFloat
  \datasetComparisonPlate{\includegraphics[width=\linewidth,height=\datasetComparisonHeight,keepaspectratio]{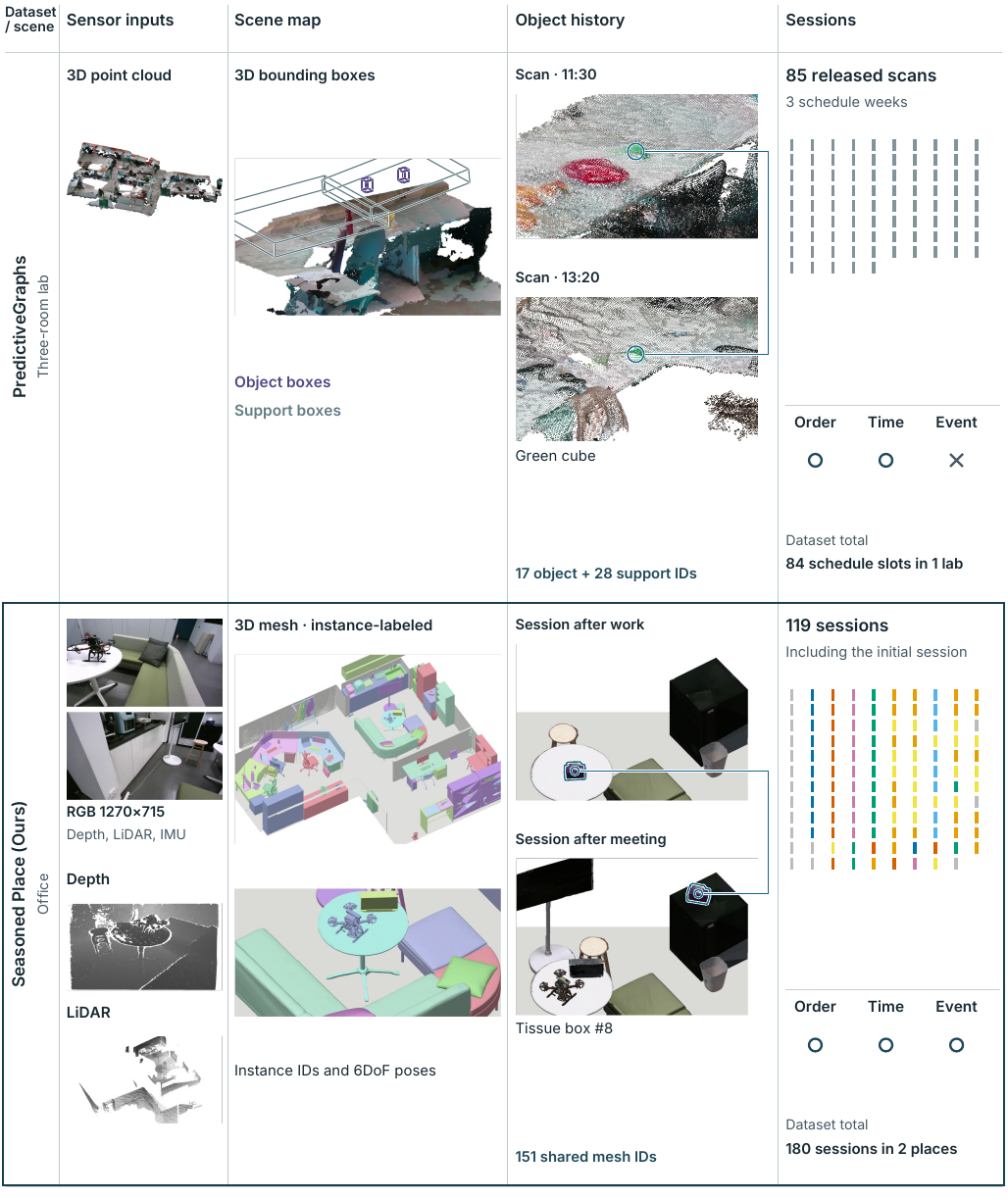}}{%
    \caption{\textbf{(continued)} PredictiveGraphs releases fused color point clouds with object and support boxes for 85 scans that follow a three-week schedule, without activity labels. Seasoned Place releases RGB-D, LiDAR, and IMU data, a mesh and a 6DoF pose for every object in each of the 119 office sessions, and the event behind each change (here, the meeting that moved tissue box \#8).}%
  }
\end{figure}

\noindent\textbf{Static 3D scene datasets.} ScanNet~\cite{scannet} provides 1,513 RGB-D scans of 707 indoor spaces with 36,213 object instances annotated on the reconstructed meshes. Matterport3D~\cite{matterport3d} covers 90 buildings with 50,811 instances, HM3D~\cite{hm3d} scales to 1,000 building-scale reconstructions (216 with instance annotations~\cite{hm3dsem}), Replica~\cite{replica} offers 18 high-fidelity reconstructions, and ScanNet++~\cite{scannetpp} combines laser scans, DSLR images, and iPhone RGB-D streams of 460 scenes with more than 1,000 semantic classes. These datasets established dense instance-level ground truth on a reconstructed scene, the form that Seasoned Place adopts for every session. Each capture describes a place at a single time. ScanNet scans 486 of its spaces more than once (2.1 per space over all 707, at most 7), and Replica contains one apartment in six furniture arrangements, but neither links instances across captures nor annotates what changed. They therefore contain no history (i).

\noindent\textbf{Re-scanned scenes.} 3RScan~\cite{3rscan} scans 478 environments 2--12 times (1,482 scans) and annotates instance correspondences and the rigid transformations of objects that changed. RIO10~\cite{rio10}, a follow-up to 3RScan, uses ten of these environments, with 5--12 sequences each, to benchmark camera re-localization under change. MultiScan~\cite{multiscan} contains 273 scans of 117 scenes with oriented boxes for 10,957 objects and annotated part articulations. Rescan~\cite{rescan} (45 scans of 13 scenes) and ObChange~\cite{obchange} (26 visits to 5 rooms) label objects on point clouds with identities kept across scans. Apart from RIO10, these datasets made object-level change measurable, and CT2 adopts this problem setting. A place is visited at most 12 times (3.1 times on average in 3RScan and 2.3 in MultiScan), and neither 3RScan nor MultiScan documents scan dates (3RScan marks only the initial scan). All instances have oriented boxes (3RScan, MultiScan), and changed objects have 6DoF transformations (3RScan). Rescan and ObChange give neither (ii). The data thus support comparing a few scans of a place, but not learning how the place changes over many sessions or why (i, iii).

\noindent\textbf{Long-term localization and SLAM.} LaMAR~\cite{lamar} records three sites with 137--199 sessions each over 461--626 days using AR devices and laser scanners. Nothing Stands Still~\cite{nss} re-scans six areas under construction 2--6 times over several months to evaluate point cloud registration, and OpenLORIS-Scene~\cite{openloris} provides 22 robot sequences in five scenes with RGB-D, LiDAR, and IMU data for lifelong SLAM. These datasets show that real histories of a place can be collected, over more than a year in LaMAR. Their ground truth is the sensor trajectory or the alignment between captures. No objects are annotated, and scene change is a disturbance that methods must be robust to rather than a signal to model (ii, iii).

\noindent\textbf{Early long-term robot datasets.} There are benchmarks well before the aforementioned works, where robots patrolled one place repeatedly. The Willow Garage data~\cite{willow} contain 67 runs through an office over six weeks, and the labeled subset of the KTH long-term dataset~\cite{kth} contains 88 observations of one place over 36 days. They enabled early studies of object discovery and change detection. However, their object ground truth is limited. Willow Garage objects are not identified across runs, KTH objects keep their names across observations but have no 6DoF poses, and neither dataset records events (ii, iii). At the time of writing, neither dataset is publicly downloadable.

\noindent\textbf{Egocentric activity datasets.} HD-EPIC~\cite{hdepic} records 41 hours of video in nine kitchens (156 videos, 9--27 per kitchen) with narrations, action labels, and 19.9K tracks of moved objects with 2D boxes, masks, and 3D locations. Object identities are annotated only within each video, so no annotation links a change across recordings (ii). Aria Digital Twin~\cite{adt} provides 6DoF poses for all 403 object instances of two spaces and digital-twin meshes for nearly all, over the 236 sequences of its release (398 and 200 in the paper), the object ground truth closest in form to ours. Its sequences record scripted activities, for which neither an order nor dates are reported, and its depth is rendered from the digital twin. Its 304 static apartment objects keep identical poses in all 184 apartment sequences, which form no ordered history of the place (i). HD-EPIC and ADT observe the moment an object is moved, which session-based captures do not. Instead, Seasoned Place provides the complete object state of a place in every session and the events between sessions, over weeks.

\noindent\textbf{Datasets accompanying history-based and map-updating methods.} Three real datasets are closest to ours, each introduced with the method it evaluates. PredictiveGraphs~\cite{predictivegraphs} scans a three-room laboratory 84 times following a three-week schedule of two-hour slots, while 21 objects move among 28 receptacles in a repeating weekly pattern. It shares our premise that routines structure object changes. Its objects are marked with oriented boxes (most of one default size), a change is associated with a time slot rather than a cause, and the release contains point clouds and boxes without camera trajectories. EGG~\cite{egg} records 35 videos of human activities in a coffee room and an office with a mobile robot and links each event to the objects involved, 21 in total. It is the closest precedent for event-linked object histories in real data. Its videos were recorded within one day, its object annotations are first- and last-frame 2D masks, and it evaluates question answering (80 questions) rather than the prediction of object states. LT-VQA~\cite{ltmem} provides ten sessions each of two labs and a parking lot from a monocular camera, with change labels for ten objects per lab and without released 3D object positions. Two further datasets accompany map-updating methods. DynaBench~\cite{dynamem} (nine real environments, three rounds of changes) and the Khronos sequences~\cite{khronos} (6 and 8 long-term changes in two simulated scenes) evaluate a memory or map updated within a short deployment. Real data have thus offered few objects, short time spans, or 2D annotations, and none satisfies (i)--(iii) together.

\noindent\textbf{Simulated histories.} Simulation provides long histories at scale. DynamicTHOR~\cite{dynamicthor} generates 17,711 snapshots of 100 scenes (66--304 per scene) over five simulated days from persona schedules written by a language model, with 6DoF poses for all objects. HOMER~\cite{proactive} simulates five households for more than 50 days at 10-minute resolution from schedules of 22 activities, and HOMER+~\cite{slatepro} adds per-step activity labels (three households, 24 activities, 59 movable objects, 75 days per household). HOMER and HOMER+ are symbolic object--location graphs without sensor data or object poses (ii). These three are the simulated counterparts of Seasoned Place, and DynamicTHOR and HOMER+ already pair activities with object changes. The main difference is that real sensor observations are absent in simulations. In Seasoned Place, changes result from people carrying out each activity in a real room and are observed with real sensors (i). Other benchmarks, mostly simulated, give RGB or RGB-D views of a scene before and after a change (ChangeSim~\cite{changesim}, RoomR~\cite{roomr}) or over 3--20 traversals or days (LOOP-Bench~\cite{ecrom}, STARBench~\cite{star}, LA-EQA~\cite{mindpalace}). None links its changes to recorded events (i, iii).

\subsection{Spatial Understanding with History}
\label{sec:supp-rw-history}

\noindent\textbf{Activity-conditioned prediction.} The work closest to our seasoned tasks predicts object movements from household routines. STOT~\cite{proactive} predicts future object arrangements from the current arrangement and the time of day, and anticipates which objects a user will need ``without requiring recognition of the underlying user activity''. SLaTe-PRO~\cite{slatepro} also uses the earlier arrangements and partially observed activity labels, both of which improve its predictions of object relocations, and it can query the user. GLOBE~\cite{globe} first predicts the current activity and then the object that will be used next. These works indicate that knowing the activity improves prediction, in agreement with our ST2 results on out-of-distribution pairs (Sec.~\ref{sec:experiments}). All three report quantitative results only on HOMER and its variants (HOMER+, HOMER-Noise), i.e., on simulated symbolic states, and use real robots only for qualitative demonstrations (i). Seasoned Place adds real observations with recorded events, so that activity-conditioned prediction can be trained and scored on measured object states (ST2, where STOT is one of our baselines) and the activities themselves can be inferred from observed changes (ST3).

\noindent\textbf{Persistence and periodicity models.} Such models estimate when a map element is present. FreMEn~\cite{fremen} represents binary states (e.g., cell occupancy or landmark visibility) by their dominant frequencies. The persistence filter~\cite{persistencefilter} recursively estimates whether a map feature (e.g., a point or an object) is still present, and Perpetua~\cite{perpetua} mixes persistence and emergence filters so that elements can reappear. PredictiveGraphs~\cite{predictivegraphs} attaches such filters to the object--receptacle edges of a scene graph with time-dependent priors from FreMEn or a language model. HiPer~\cite{hiper} learns object-specific persistence beliefs with priors retrieved from similar objects, and PreSIST~\cite{presist} predicts persistence from a single image with a vision-language model. These models are functions of time, and the cause of a change is not an input (iii). They were evaluated in simulation~\cite{persistencefilter,perpetua,predictivegraphs,hiper} and on occupancy grids of an office observed every five seconds for 112 days~\cite{fremen}, parking spaces~\cite{perpetua}, a laboratory with 21 objects~\cite{predictivegraphs}, object tracks in videos~\cite{presist}, and re-scan datasets, where HiPer notes that ``the limited number of revisits provided insufficient evidence to realize the benefits of object-specific learning''. Seasoned Place offers 111--251 tracked objects over 61--119 timed sessions per place to fit and validate such models, and event records to test what time alone cannot explain. On our out-of-distribution pairs, where timestamps no longer correspond to events, adding time lowers the ST2 receptacle accuracy of the LLM baseline from 47.7\% to 39.5\%, and adding events raises it to 79.9\%.

\noindent\textbf{Change likelihoods from observation statistics.} DeltaVSG~\cite{3dvsg} learns from 3RScan's unordered scan pairs to figure out which scene-graph nodes are likely to change. Its authors note that examples of change are scarce, since each pair needs two labeled scans and most objects stay unchanged. Scene Graph Memory~\cite{sgm} predicts object locations from edge statistics such as the time since the last observation and the movement frequency, and ECROM~\cite{ecrom} estimates how often an object occurs on each supporting surface from repeated mapping runs. Both are evaluated in simulation, and ECROM adds ten real mapping runs with five query objects. Glasses~\cite{glasses}, one of our CT baselines, maintains a stationarity probability per object for semantic exploration. DeltaVSG uses scan pairs only for training, and the other three summarize a history into per-object statistics without order or cause. Both designs suit the short or unordered histories available to these methods (i, iii).

\noindent\textbf{Memory retrieval.} ReMEmbR~\cite{remembr} stores captions of video segments with their time and position and retrieves them with a language model, evaluated on drives of at most 20 minutes. LT-Mem~\cite{ltmem} keeps the current state, timestamped change events, and volatility statistics of each object across ten sessions. EGG~\cite{egg} retrieves from a graph of activity events and objects, with object re-identification taken from ground truth. STAR~\cite{star} and IVAM-Nav~\cite{ivamnav} search for objects that may have been relocated, and Mind Palace~\cite{mindpalace} answers questions about past and present scenes, all using memories of earlier episodes and evaluated mostly in simulation (Mind Palace adds 11 real trajectories over six months). These systems are scored mainly by the success of an answer or a search, which does not reveal whether the stored memory itself is correct. LT-Mem also scores the change events it records, for ten objects per lab. With per-session ground truth for every object, Seasoned Place can score the memory (maps and changes, in CT1, CT2, and ST1) separately from its use (ST2 and ST3) (iv).

\noindent\textbf{Data scarcity reported by prior work.} These works state the need for such data themselves. HiPer writes that ``the available real-world datasets lack both reliable timestamps and sufficiently long observation histories for studying long-term persistence learning''~\cite{hiper}. LT-Mem writes that no existing multi-session dataset jointly provides aligned geometry, persistent object identities, annotated state transitions, and temporal question--answer pairs~\cite{ltmem}, and EGG that ``there is no suitable dataset to evaluate EGG's capability''~\cite{egg}. STOT observes that ``existing datasets that contain object location data span only a few hours of data [\dots], and longitudinal datasets lack object location data''~\cite{proactive}. Khronos, DynaMem, Scene Graph Memory, STAR, Mind Palace, IVAM-Nav, and PreSIST each introduce a new dataset or simulator for the same reason~\cite{khronos,dynamem,sgm,star,mindpalace,ivamnav,presist}. Seasoned Place is intended as shared real data for this line of work.
\clearpage
\section{Seasoned Place Dataset}
\label{sec:supp-dataset}

\renewcommand{\dbltopfraction}{0.95}
\renewcommand{\topfraction}{0.95}
\renewcommand{\textfraction}{0.05}
\renewcommand{\dblfloatpagefraction}{0.8}
\renewcommand{\floatpagefraction}{0.8}

\subsection{Places, Sessions, and Events}
\label{sec:supp-places}

\begin{figure}[b] 
    \centering
    \includegraphics[width=\linewidth]{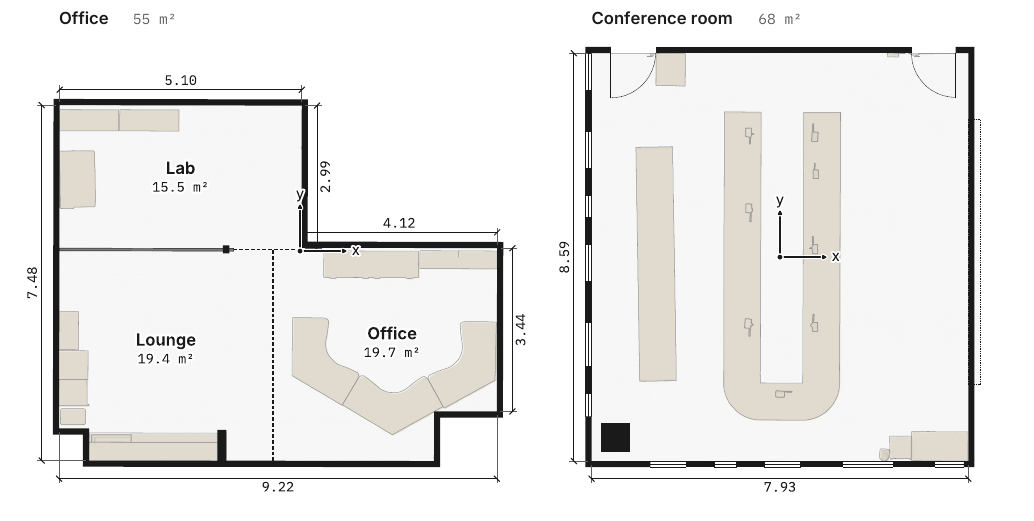}
    \caption{\textbf{Floor plans.} The office (left) and the conference room (right), rendered top-down from the empty-room meshes, with dimensions and the axes of the world frame of each place.}
    \label{fig:supp-places}
\end{figure}

\begin{figure}[tp]
    \centering
    \begin{minipage}{\linewidth}
    \centering
    \scriptsize
    \captionof{table}{\textbf{Event types.} Sessions are given as history / test. Representative changes list objects that the history sessions of each type change beyond a small shift. The office additionally contains an initial session, Clean (seed), recorded before Day~1.}
    \label{tab:supp-events}
    \setlength{\tabcolsep}{4pt}
    \begin{tabularx}{\linewidth}{@{}l l c >{\raggedright\arraybackslash}X@{}}
        \toprule
        Event & Description & Sessions & Representative changes \\
        \midrule
        \multicolumn{4}{@{}l}{\textit{Office}} \\
        Before Work & Room before the members arrive on a test day & 0 / 2 & -- \\
        Work & Members arrive with personal items & 10 / 1 & laptops, tablets, bags, clothes, tumblers, keyboards, snacks, \ldots \\
        Meeting & Presentation at the lounge table & 10 / 4 & large monitor, tissue box, cups, tablets, cushions, drones, \ldots \\
        Meal & Sit-down meal in the lounge & 10 / 1 & meal waste, plates, cutlery, takeout cups, cans, spoons, \ldots \\
        Cleanup & Lounge tidied after a meal or snack & 11 / 3 & trash bin contents, meal waste, dish rack, cushions, plates, \ldots \\
        Research & Individual work at one's own desk & 20 / 3 & books, laptops, snacks, trash bin contents, cushions, drones, \ldots \\
        Experiment & Drone and tool work in the lab area & 19 / 2 & drones, laptops, drill, controllers, toolbox, drill kit, books, \ldots \\
        Snack & Short break at the lounge table & 8 / 0 & snacks, cans, bottles, paper cups, cushions, cartons, plates, \ldots \\
        Wrapup & Tools return to their places & 2 / 0 & drones, laptops, drill, drill kit, toolbox, controller, books, \ldots \\
        Off & Members leave with personal items & 10 / 2 & laptops, tablets, bags, clothes, tumblers, trash bin contents, \ldots \\
        \midrule
        \multicolumn{4}{@{}l}{\textit{Conference room}} \\
        Full lab meeting & Seminar of the whole lab & 9 / 2 & office desks, office chairs, laptops, cups, tablets, tumblers, \ldots \\
        Drone team meeting & Team meeting with drones & 8 / 2 & drones, whiteboard, whiteboard marker, whiteboard eraser, \ldots \\
        Vision team meeting & Team meeting with camera equipment & 8 / 2 & camera box, black suitcase, mobile robot, hand microphone, \ldots \\
        Mobile robot team meeting & Team meeting with robots & 8 / 2 & hospital bed, mobile robot, mobile manipulator, cups, \ldots \\
        Clean room & Tidied room before, after, or between meetings & 19 / 1 & laptops, tablets, tumblers, mobile robot, hand microphone, \ldots \\
        \bottomrule
    \end{tabularx}
    \end{minipage}

    \vspace{1.2em}
    \includegraphics[width=\linewidth,height=0.33\textheight,keepaspectratio]{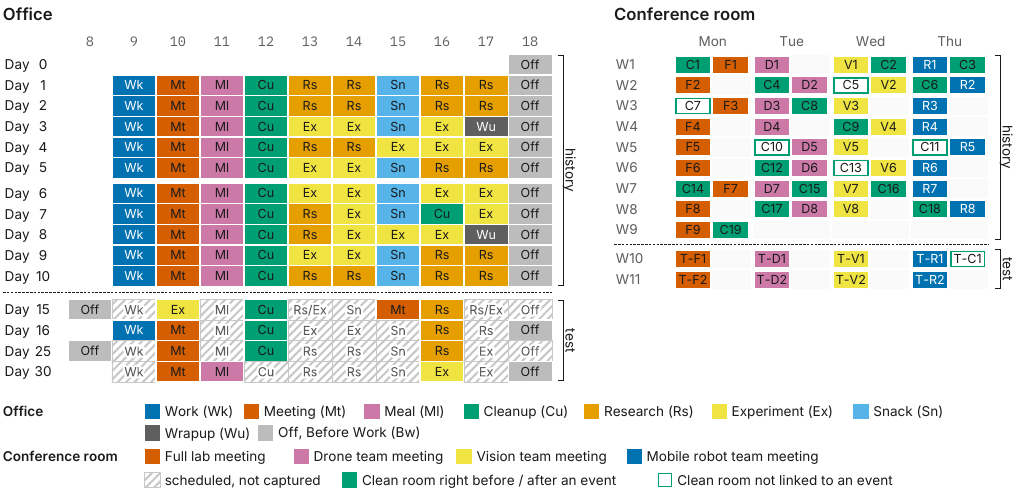}
    \caption{\textbf{Schedules.} The office (left) and the conference room (right). Captured sessions are shown in their event colors; hatched cells indicate scheduled events that were not captured. Brackets mark the history and test phases.}
    \label{fig:supp-schedule}
\end{figure}

\begin{figure}[tp]
    \centering
    \includegraphics[width=\linewidth,height=0.88\textheight,keepaspectratio]{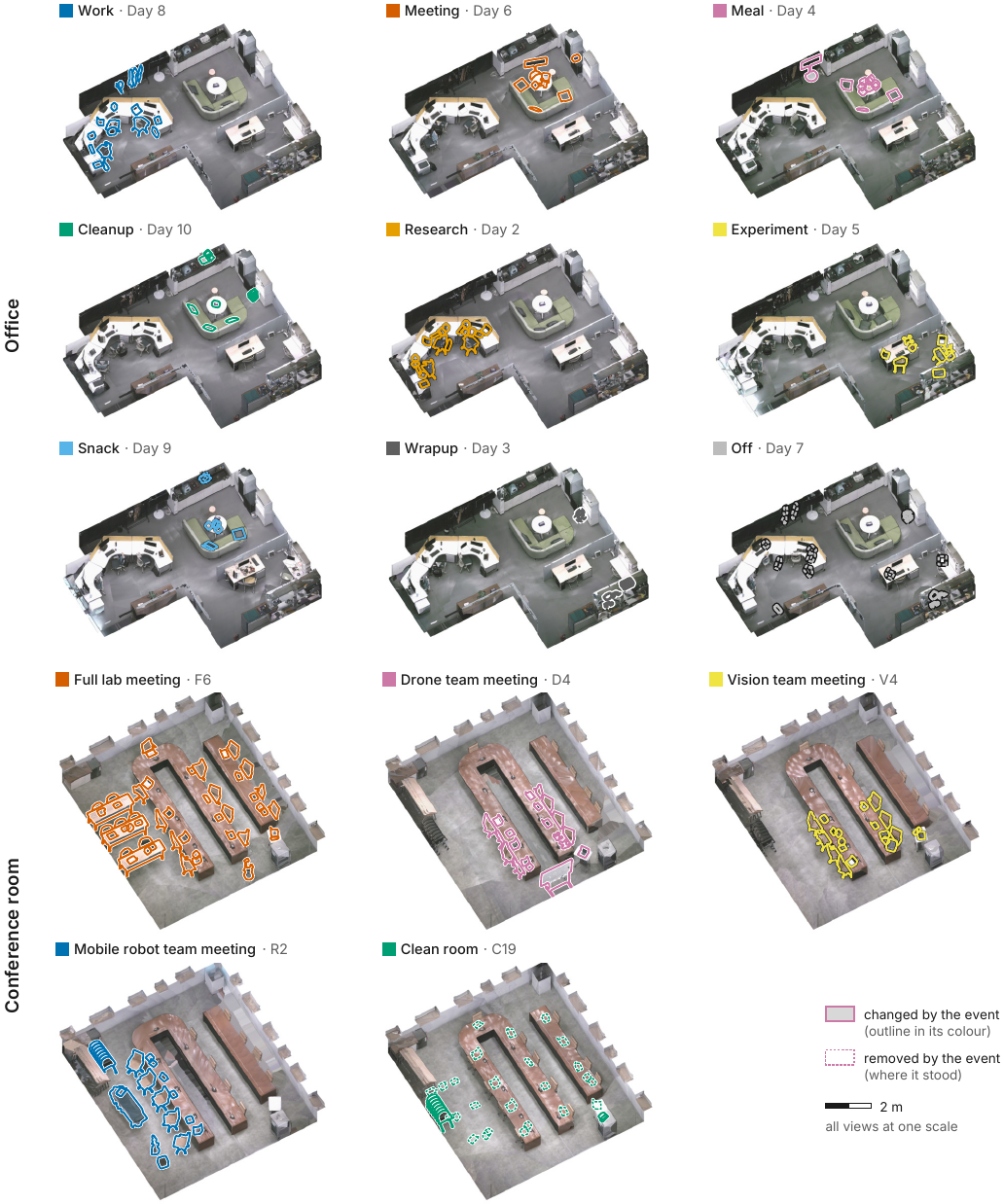}
    \caption{\textbf{Representative sessions.} Sessions illustrating the event types in the office (top) and the conference room (bottom), rendered from their semantic maps. Instances typically affected by each event are outlined in the corresponding event color. The Off panel also represents Before Work, showing the room after the members leave or before they arrive.}
    \label{fig:supp-events}
\end{figure}

This section complements Sec.~\ref{subsubsec:places} with the layout of the two places, the event types and their schedules, and the composition of the history and test phases.

\noindent\textbf{Places.} The office ($55\,\mathrm{m}^2$, ceiling height $2.79\,\mathrm{m}$) is an L-shaped room with a lounge, a lab area, and office desks, used daily by one lab. Three members (Tony, Bruce, and Peter) own personal items, such as laptops, bags, and tumblers, that enter and leave the room with them. The conference room ($68\,\mathrm{m}^2$, ceiling height $2.69\,\mathrm{m}$) is a rectangular room shared by the lab and its three teams (drone, vision, and mobile robot). Fig.~\ref{fig:supp-places} shows both floor plans. Each place has a common world frame defined on its empty-room mesh, with $+z$ pointing up. The office frame has its origin at the floor corner of the two walls that form the inner corner of the L, and the conference room frame has its origin at the center of the floor, with $+y$ pointing toward the wall with the doors.

\noindent\textbf{Events.} Events were re-enacted based on provided descriptions: participants interacted with objects in the space, moving, adding, or removing them as appropriate. A session was captured after each event. Tab.~\ref{tab:supp-events} lists the event types, ten in the office and five in the conference room, together with representative objects that each type changes. The office scripts also specify the meal menu and the weather of each day, which determine, for example, the food packaging after a Meal and the umbrellas brought in on rainy days. The initial office session, Clean (seed), records the room before Day~1 and is not counted as an event type. Because the conference room is shared, it is also used and tidied by others between sessions. Unless a session is explicitly annotated as being captured right before or right after another event, its recorded arrangement reflects this intervening use and tidying.

\noindent\textbf{Schedules.} Fig.~\ref{fig:supp-schedule} shows the schedules of both places. In the office, Days 1--10 (Weeks 1--2) capture ten events per day in hourly slots from 09:00 to 18:00. Work, Meeting, Meal, and Cleanup always open the day and Off always closes it, whereas the five afternoon slots vary across days among Research, Experiment, Snack, Cleanup, and Wrapup. Days 15, 16, 25, and 30 (Weeks 3--6) follow the same daily structure but capture only four or five of their events. Changes made by uncaptured events are included in the delta of the next captured session, and Days 15 and 25 begin with a Before Work session that records the room before the members arrive. In the conference room, each of Weeks 1--8 contains a Full lab meeting on Monday evening and the Drone, Vision, and Mobile robot team meetings on Tuesday, Wednesday, and Thursday, each captured right after the meeting; Week~9 contains a Full lab meeting only. Clean room sessions are captured either right before or right after a meeting, with no other use of the room in between, or at times not linked to any event. Weeks 10--11 contain one meeting of each type per week and one Clean room session.

\noindent\textbf{History and test phases.} The history phase comprises the initial session and Days 1--10 in the office (101 sessions) and Weeks 1--9 in the conference room (52 sessions); the test phase comprises the remaining 18 and 9 sessions. Test sessions keep the event types of the history phase but differ in two respects. First, their timing departs from the history phase: they are separated by gaps of days to weeks, change the order of events (e.g., Experiment precedes Meeting on Day~15, and the Full lab meeting is held in the morning in Weeks 10--11), and include intervals that span several events. Second, they include rearrangements that depart from the typical object arrangements of the history phase. In the office, the sofa blocks, the large monitor, the umbrella stand, and the trash bin, among others, are placed at positions not observed in the history phase. In the conference room, the hospital bed, the robots, and personal items are placed at new positions. The evaluation sets built on the two phases are defined in Sec.~\ref{sec:supp-benchmark}.

\noindent\textbf{Representative sessions.} Fig.~\ref{fig:supp-events} shows one representative session per event type, rendered from its semantic map with the instances that the event typically changes highlighted. Representative sessions were taken from the history phase where available and chosen so that the objects typically changed by the event reach their usual destinations while many objects change.

\begin{table}[t]
    \centering
    \scriptsize
    \caption{\textbf{Statistics of the two places.} Frame counts and recording durations are computed over the released SEMI and SPARSE captures. Articulated or shape-changing instances may differ in geometry between sessions. Change counts sum instance entries across all scene deltas. Office state changes (container contents) are counted separately; conference room state changes (folding and unfolding) are also counted as moves or shifts. The conference room's instance count includes 36 fixed fixtures.}
    \label{tab:supp-stats}
    \setlength{\tabcolsep}{3pt}
    \begin{tabular}[t]{@{}lrr@{}}
        \toprule
        \textit{Sessions and recordings} & Office & Conf. \\
        \midrule
        Sessions (hist. / test) & 119 (101 / 18) & 61 (52 / 9) \\
        Event types & 10 & 5 \\
        RGB-D frames & 456K & 149K \\
        LiDAR scans & 152K & 49K \\
        Duration (per capture) & 4.2\,h (64\,s) & 1.4\,h (41\,s) \\
        \bottomrule
    \end{tabular}\hfill
    \begin{tabular}[t]{@{}lrr@{}}
        \toprule
        \textit{Instances} & Office & Conf. \\
        \midrule
        Instances & 251 & 111 \\
        Labels & 100 & 40 \\
        Receptacles & 38 & 12 \\
        Articulated or shape-changing & 84 & 42 \\
        Identical groups (instances) & 28 (88) & 8 (45) \\
        \bottomrule
    \end{tabular}\hfill
    \begin{tabular}[t]{@{}lrr@{}}
        \toprule
        \textit{Changes} & Office & Conf. \\
        \midrule
        Total (per session) & 2,969 (25.2) & 2,508 (41.8) \\
        Added / removed & 281 / 291 & 497 / 521 \\
        Moved / shifted & 582 / 1,735 & 416 / 1,074 \\
        State changes & 80 & 220 \\
        By use of others & -- & 1,027 \\
        \bottomrule
    \end{tabular}
\end{table}

\noindent\textbf{Statistics.} Tab.~\ref{tab:supp-stats} summarizes the two places. The office contains about twice as many sessions, whereas the conference room has more changes per session (42 vs.\ 25 on average), as folding desks and chairs change state and the use of the room by others adds to the scripted changes.

\subsection{Sensor Rig and Capture}
\label{sec:supp-capture}

\begin{figure}[t]
    \centering
    \includegraphics[width=\linewidth]{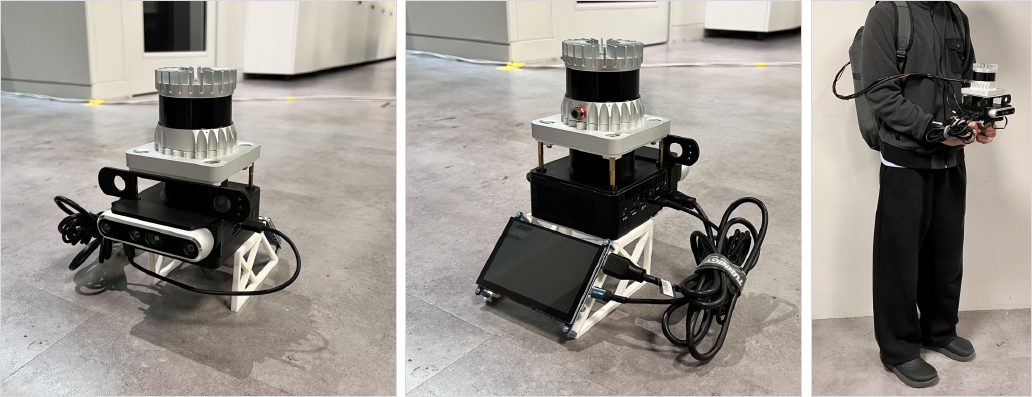}
    \caption{\textbf{Sensor rig.} Front and rear views of the rig (left) and the operator carrying it during capture (right).}    \label{fig:supp-rig}
\end{figure}

\begin{table}[t]
    \centering
    \footnotesize
    \caption{\textbf{Sensors and calibration.} (a) Both D455 imagers use global shutters. D455 settings are fixed per place; separate instance scans use a depth gain of 64. (b) $\sigma$: per-axis standard deviation of the translation over five trials. The LiDAR--RGB rotation combines the Kalibr IMU$_\text{Ouster}$--RGB rotation with the factory IMU$_\text{Ouster}$--LiDAR rotation and is verified by gyroscope--trajectory alignment and hand-eye calibration.}
    \label{tab:supp-sensors}\label{tab:supp-calib}
    \begin{minipage}[t]{0.44\linewidth}
    \centering
    (a) Sensors and settings\\[3pt]
    \setlength{\tabcolsep}{4pt}
    \begin{tabular}{@{}p{0.36\linewidth}p{0.28\linewidth}p{0.28\linewidth}@{}}
        \toprule
         & D455 & OS1-64 \\
        \midrule
        Modality & RGB-D & LiDAR, 64 beams \\
        Resolution & $1280 \times 720$ & $64 \times 1024$ \\
        Frame rate & 30\,Hz & 10\,Hz \\
        IMU (gyro.\ / accel.) & 400 / 200\,Hz & 100\,Hz \\
        Time source & global time & PTP \\
        Firmware & 5.12.7.150 & v2.0.0 \\
        \bottomrule
    \end{tabular}\\[8pt]
    \begin{tabular}{@{}p{0.36\linewidth}p{0.28\linewidth}p{0.28\linewidth}@{}}
        \toprule
        D455 settings & Office & Conf.\ room \\
        \midrule
        RGB exposure / gain & 3.5\,ms / 110 & 5.8\,ms / 110 \\
        Depth exposure / gain & 8\,ms / 16 & 8\,ms / 64 \\
        White balance & 4600\,K & 4600\,K \\
        Emitter power & 360\,mW & 360\,mW \\
        \bottomrule
    \end{tabular}
    \end{minipage}\hfill
    \begin{minipage}[t]{0.54\linewidth}
    \centering
    (b) Calibration\\[3pt]
    \begin{adjustbox}{max width=\linewidth}
    \begin{tabular}{@{}lll@{}}
        \toprule
        Calibration & Method & Result \\
        \midrule
        \multicolumn{3}{@{}l}{\textit{Intrinsics}} \\
        IMU$_\text{D455}$, IMU$_\text{Ouster}$ noise & Allan variance (4\,h) & noise model \\
        RGB camera & Kalibr, checkerboard & 0.14\,px RMS \\
        \midrule
        \multicolumn{3}{@{}l}{\textit{Extrinsics}} \\
        IMU$_\text{D455}$--RGB & Kalibr, AprilGrid & $\sigma \le 2.6$\,mm \\
        IMU$_\text{Ouster}$--RGB & Kalibr, AprilGrid & $\sigma \le 1.3$\,mm \\
        LiDAR--RGB & board planes, wall range offset & $0.2^\circ$, 6\,mm ($1\sigma$) \\
        \bottomrule
    \end{tabular}
    \end{adjustbox}
    \end{minipage}
\end{table}

This section details the sensor rig, its calibration, and the capture protocol summarized in Sec.~\ref{subsubsec:sensors}.

\begin{figure}[t]
    \centering
    \includegraphics[width=\linewidth]{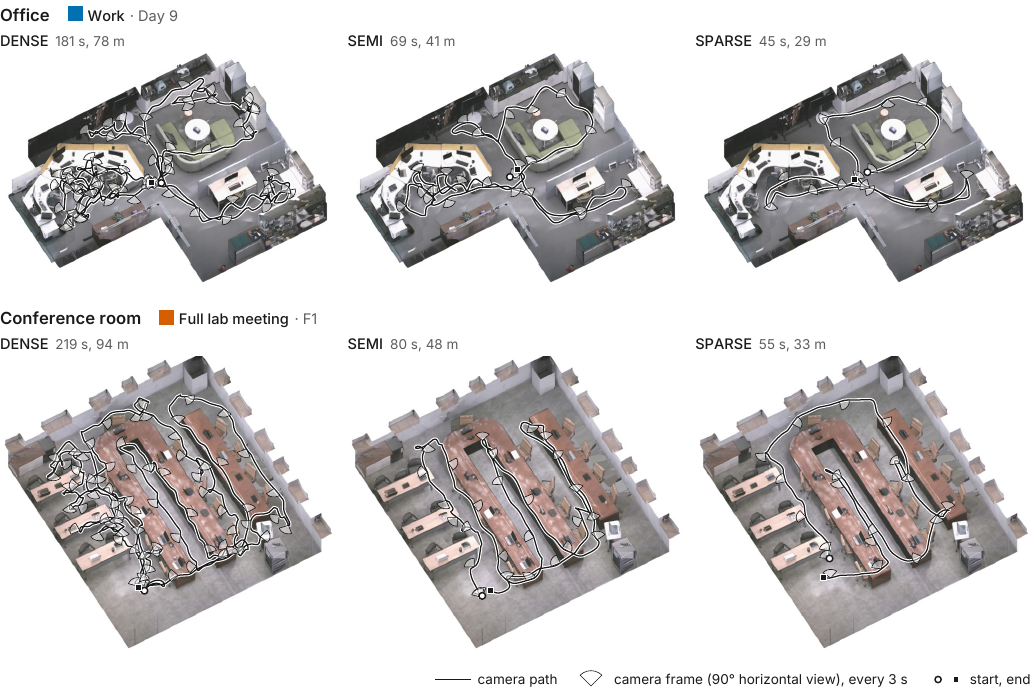}
    \caption{\textbf{Captures.} One session in the office (top) and the conference room (bottom). From left to right: DENSE, SEMI, and SPARSE camera trajectories, with camera frames at regular intervals.}
    \label{fig:supp-captures}
\end{figure}

\noindent\textbf{Sensor rig.} The rig (Fig.~\ref{fig:supp-rig}) is built around a 3D-printed frame that is rigidly attached to an ASUS NUC 13 Pro (Intel Core i3-1315U) with hex standoffs, so that the frame does not deform during capture. The Ouster OS1-64 LiDAR is mounted on top of the frame, the Intel RealSense D455 RGB-D camera at its front, and a handle below. A single 6S 22.2\,V, 16{,}000\,mAh battery powers both the NUC and the LiDAR. The D455 is connected to the NUC over USB~3.2, and the OS1-64 over a direct Gigabit Ethernet link that also carries Precision Time Protocol (PTP) messages, with the NUC acting as the grandmaster clock. The capture software runs on ROS~2: color images are encoded as all-intra H.264 video so that every frame decodes independently, and depth, IMU, and raw LiDAR packets are recorded in MCAP files.

\noindent\textbf{Sensors and settings.} Tab.~\ref{tab:supp-sensors}(a) lists the specifications and settings. Both D455 imagers use global shutters, and the driver registers depth to the color camera. Color and depth are captured at $1280 \times 720$ and 30\,Hz. The released color images are undistorted onto the pinhole grid of the registered depth and cropped, together with the depth, to the largest rectangle of valid pixels ($1270 \times 715$), which removes the invalid border introduced by undistortion; color and depth are thus pixel-aligned. Exposure, gain, and white balance were set once per place according to its lighting, so that objects remain distinguishable and free of motion blur, and were kept fixed for all captures in that place.

\noindent\textbf{Calibration.} The rig was calibrated once after all sensors had been rigidly fixed, and the same calibration is used for both places (Tab.~\ref{tab:supp-calib}(b)). IMU noise parameters were estimated by Allan variance analysis of a 4\,h static recording on a vibration-free surface. The color intrinsics (pinhole with radial-tangential distortion) were estimated with Kalibr~\cite{kalibr} from checkerboard images ($9 \times 8$ corners, 70\,mm squares), and the extrinsics between the color camera and each IMU, the D455 IMU (IMU$_\text{D455}$) and the Ouster IMU (IMU$_\text{Ouster}$), by Kalibr camera--IMU calibration on an AprilGrid ($6 \times 6$ tags of 40.4\,mm), averaged over five trials. The LiDAR--camera rotation combines the Kalibr rotation between the color camera and IMU$_\text{Ouster}$ with the factory rotation between IMU$_\text{Ouster}$ and the LiDAR, and was verified by aligning gyroscope rates with the rotation of the estimated trajectories and by hand-eye calibration. The LiDAR--camera translation was obtained by registering LiDAR points to checkerboard planes and corrected by the LiDAR range offset measured between two facing walls. The translation between IMU$_\text{Ouster}$ and the LiDAR was measured from the lever-arm effect in the difference between the specific forces of the two IMUs.

\noindent\textbf{Capture protocol.} A single operator carried the rig by hand while walking behind the camera, so that no person appears in the RGB-D images. The operator does appear in the LiDAR scans, so the sector within $\pm 45^\circ$ of the rear direction, which the operator occupies, is removed from all scans before any processing. Before capturing, the rig was powered on for at least 30\,min to allow the LiDAR to reach a stable operating temperature and maintain consistent IMU measurements. Each session has three captures, as described in Sec.~\ref{subsubsec:sensors}.

DENSE covers the whole room densely with overlapping views and is used only to construct the ground truth; it is not released. SEMI follows a route that brings every changed object into view at least once. SPARSE consists of a single tour of the space. Both SEMI and SPARSE are released. 

Capture trajectories vary from session to session. The median durations of SEMI and SPARSE are 64 and 53\,s in the office and 42 and 37\,s in the conference room, respectively (Fig.~\ref{fig:supp-captures}). At the start and end of every capture, the operator shook the rig about its roll axis, exciting both IMUs with a common rotation for time synchronization. After each recording, an automatic quality check verified frame counts, capture rates, frame losses, and recorded topics, and captures that failed the check were repeated. Objects scanned separately to build instance meshes (Sec.~\ref{sec:supp-gt}) were placed on a large desk or on the floor and captured in several loops at different heights.

\noindent\textbf{Time synchronization.} All streams are mapped onto the host clock. The LiDAR timestamps its packets with the PTP-synchronized clock, and the D455 maps its hardware clock onto the host clock. For each stream, an affine mapping from device to host time is fitted to the lower envelope of the timestamp pairs, because transmission delays can only delay the host timestamps. The remaining offset between the two IMUs is estimated by cross-correlating their angular-rate magnitudes during the shakes and validated on stable intervals that were not used for the estimate. Each capture is then trimmed to the interval in which all sensors are active, and RGB and depth frames are paired by mutually nearest timestamps. All captures pass the synchronization check, with median estimated errors of 0.18\,ms in the office and 0.36\,ms in the conference room.

\clearpage
\subsection{Ground Truth}
\label{sec:supp-gt}

This section describes how the ground truth summarized in Sec.~\ref{subsubsec:ground-truth} is constructed and how accurate it is. Each session provides a camera trajectory, a LiDAR map, a semantic map with the ID, label, 6DoF pose, and mesh of every instance, and a scene delta. Without motion capture, we report residuals against sensor measurements next to the residual of the same measurement on static references, using data withheld from fitting where possible (Tab.~\ref{tab:supp-gt}).

\begin{table}[h]
    \centering
    \footnotesize
    \caption{\textbf{Ground-truth accuracy.} Medians in mm, except for IoU. The reference column reports corresponding measurements on static targets or the D455 depth-noise range. Translating changed instances by 1 or 2\,cm increases their median depth residuals to 12.8--13.2 or 15.8--16.2\,mm, respectively.}
    \label{tab:supp-gt}
    \begin{tabularx}{\linewidth}{@{}l >{\raggedright\arraybackslash}X cc >{\raggedright\arraybackslash}p{0.27\linewidth}@{}}
        \toprule
        GT & Measure & Office & Conf.\ room & Reference \\
        \midrule
        Trajectory & Held-out LiDAR points to the map, RMS (SEMI / SPARSE) & 11.4 / 11.6 & 11.8 / 12.1 & 10.8 (static calibration board) \\
        Map & Maps of all captures to the reference map & 4.8 & 4.9 & -- \\
        Mesh & Scan points to the mesh & 2.7 & 2.6 & 1.1--3.4 (D455 depth noise at 0.5--2\,m) \\
        Mesh & Silhouette IoU with SAM~3 masks in unused scan frames & 0.91 & 0.87 & -- \\
        Pose & Held-out depth residual of changed / unchanged instances & 11.8 / 11.8 & 12.2 / 14.2 & 9.8 / 10.8 (static background objects) \\
        \bottomrule
    \end{tabularx}
\end{table}

\begin{figure}[b]
    \centering
    \includegraphics[width=0.9\linewidth]{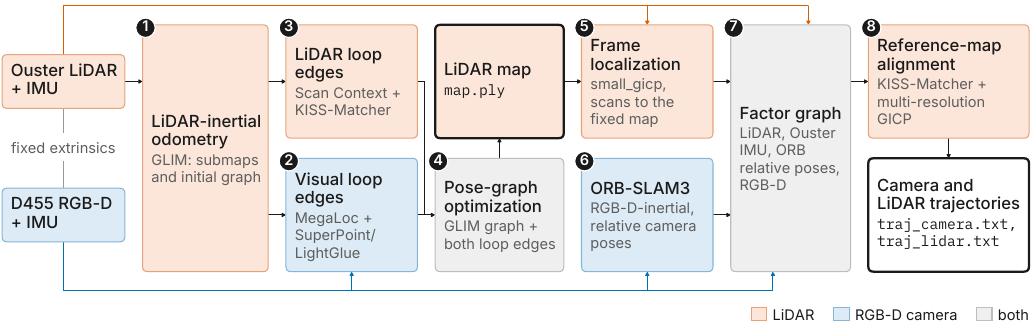}
    \caption{\textbf{Trajectory and map pipeline.} Each capture is processed in eight stages with fixed extrinsics; box colors indicate the sensor data used at each stage. Pose-graph optimization produces a fixed LiDAR map. A factor graph combines localization in this map with camera and IMU constraints to estimate the camera and LiDAR trajectories. The final stage applies a single rigid transform to the map and both trajectories to express them in the place's reference frame. Boxes with thick borders mark released outputs.}
    \label{fig:supp-trajpipeline}
\end{figure}

\begin{figure}[t]
    \centering
    \includegraphics[width=\linewidth]{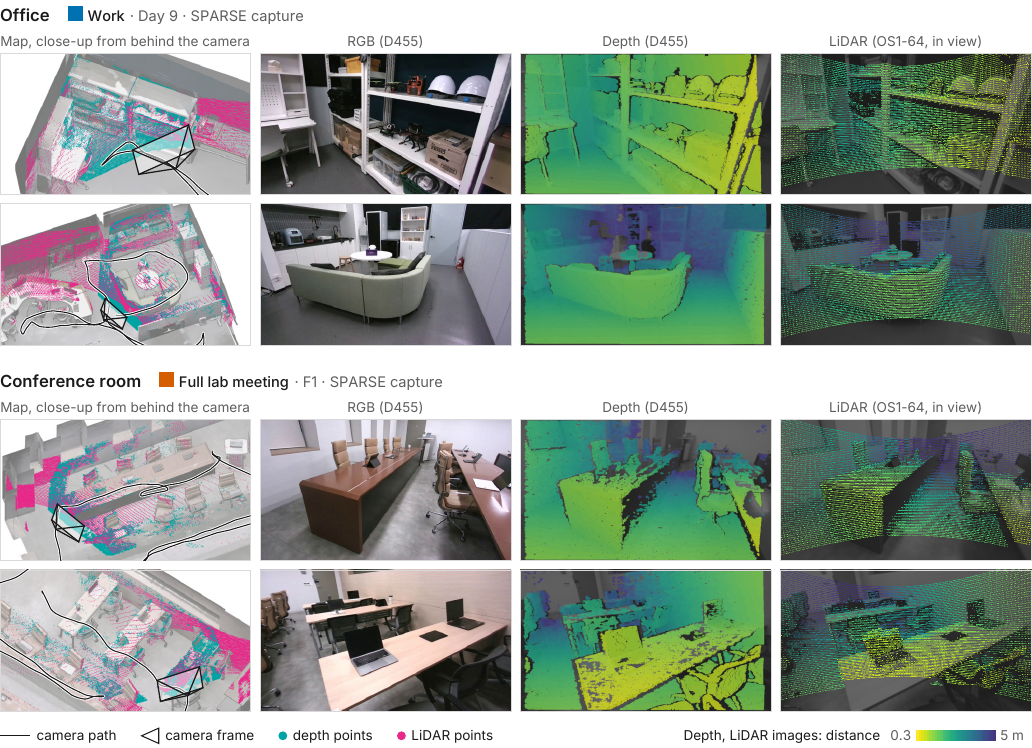}
    \caption{\textbf{Trajectory and map consistency.} Two frames from a SPARSE capture in each place: the office (top) and the conference room (bottom). Each row shows the semantic map viewed from behind the camera, followed by the RGB image and the D455 depth and LiDAR projections. The map view includes the camera trajectory, the camera frame, and the depth and LiDAR points of that frame positioned using the estimated poses. Both projections use the RGB image plane, with points colored by their distance from the camera.}
    \label{fig:supp-consistency}
\end{figure}

\noindent\textbf{Trajectories and maps.} Trajectories are estimated per capture by the eight-stage pipeline in Fig.~\ref{fig:supp-trajpipeline}, with the extrinsics fixed throughout. The LiDAR-inertial graph of GLIM~\cite{glim} is augmented with visual~\cite{megaloc,superpoint,lightglue} and LiDAR~\cite{scancontext,kissmatcher} loop edges, and pose-graph optimization yields a fixed LiDAR map. Every scan is then localized in this map~\cite{smallgicp}, and a factor graph~\cite{gtsam} fuses these poses with the Ouster IMU, relative camera poses from RGB-D-inertial ORB-SLAM3~\cite{orbslam3}, and RGB-D constraints into camera and LiDAR trajectories. Finally, the map is registered to a reference map of the place~\cite{kissmatcher,smallgicp}, and one rigid transform moves the map and both trajectories into this common world frame. LiDAR points held out from registration lie at a median RMS distance of 11.4--12.1\,mm from the map, against 10.8\,mm for a static calibration board, and the maps of all captures agree with the reference map within 5\,mm. Fig.~\ref{fig:supp-consistency} places RGB-D and LiDAR measurements of SPARSE captures with the estimated trajectories.

\begin{figure}[tp]
    \centering
    \includegraphics[width=\linewidth,height=0.85\textheight,keepaspectratio]{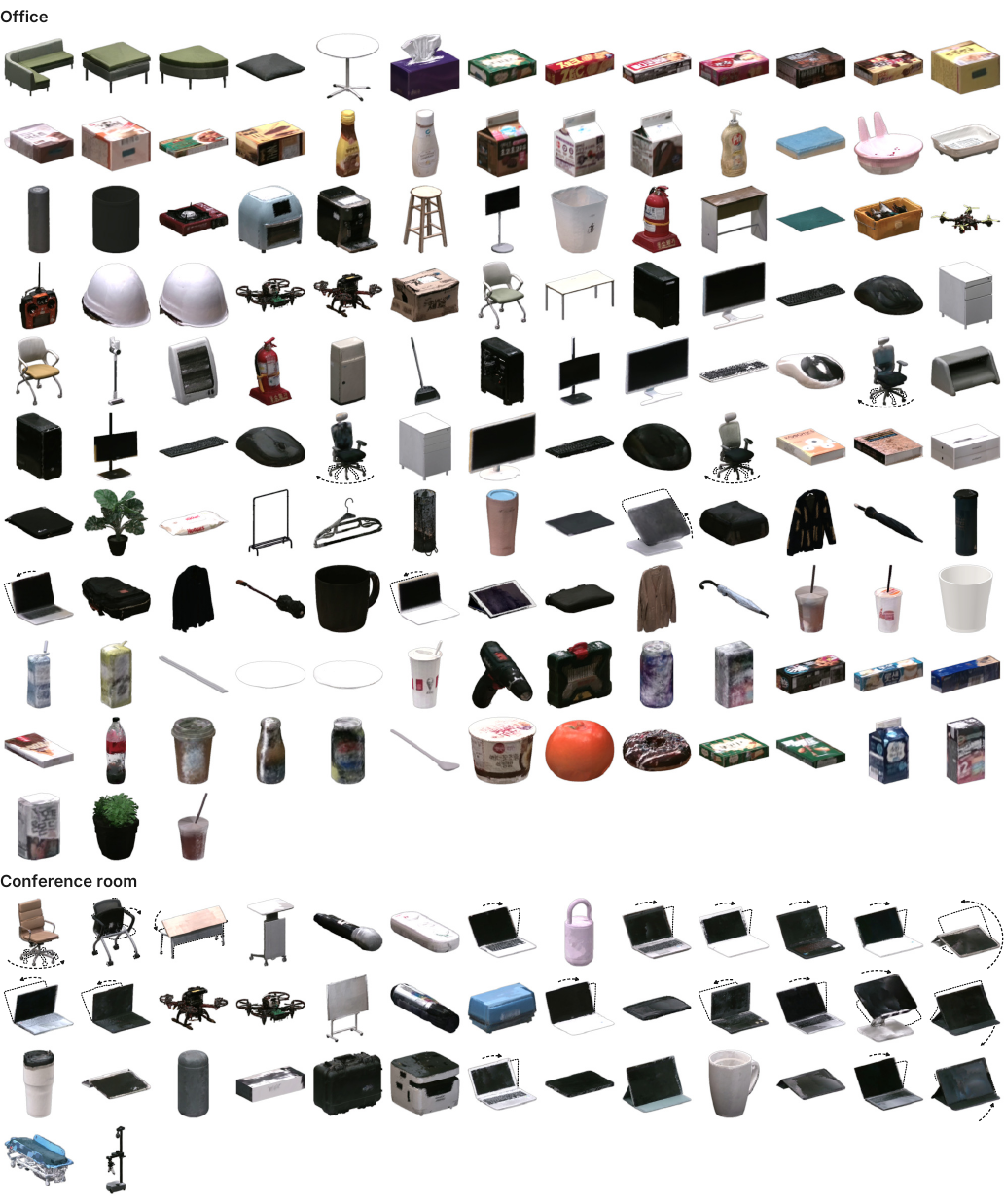}
    \caption{\textbf{Instance meshes.} Meshes of 133 office objects and 41 conference room objects, with one representative shown for each group of identical instances. Fixed furniture and fixtures, including the members' desks, shelves, and kitchen counter in the office and the tables and ceiling fixtures in the conference room, are modeled in each place's empty-room mesh (Sec.~\ref{sec:supp-gt}). Meshes of all instances are released with the dataset, including session-specific meshes of shape-changing objects such as meal waste and piles of books (Sec.~\ref{sec:supp-format}). Dashed lines and arrows indicate the motion of articulated parts.}
    \label{fig:supp-instances}
\end{figure}

\begin{figure}[tp]
    \centering
    \includegraphics[width=\linewidth]{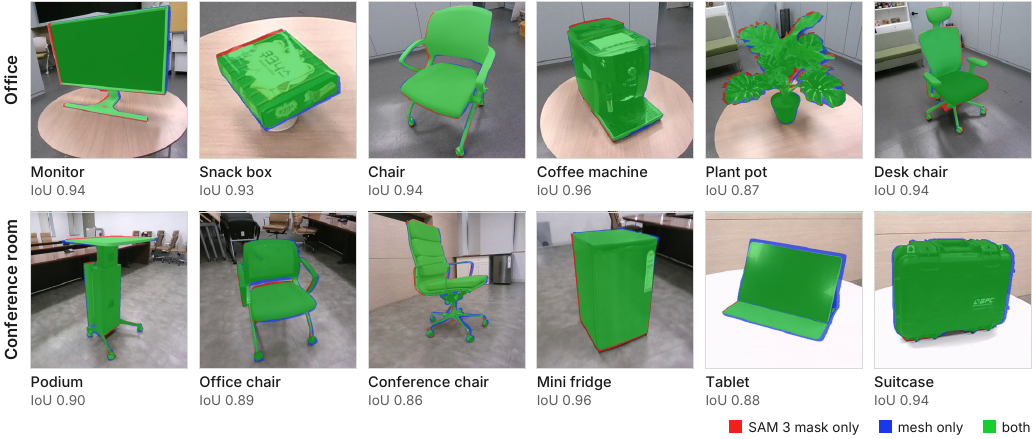}
    \caption{\textbf{Silhouette agreement of instance meshes.} Held-out frames from object scans in the office (top) and the conference room (bottom). Red indicates pixels covered only by the SAM~3 mask, blue those covered only by the rendered mesh, and green pixels covered by both. Each panel reports the silhouette IoU.}
    \label{fig:supp-iou}
\end{figure}

\noindent\textbf{Instance meshes.} Most objects were scanned separately (Sec.~\ref{sec:supp-capture}) in several loops around the object at different heights. SAM~3~\cite{sam3} masks segment the object in the scan frames, RGB-D fusion reconstructs its surface, and ShapeR~\cite{shaper} builds a complete mesh from these observations. For dark or reflective objects, whose D455 depth is unreliable, the depth given to ShapeR is estimated with the pose-conditioned variant of Depth Anything~3~\cite{da3}, which keeps depth consistent across the many views of a scan; among meshes
 from several ShapeR seeds, we keep the one whose shape and proportions match the object when overlaid on the images. Objects without a scan (70 in the office) are reconstructed from the session captures or represented by fitted cuboids and templates. Articulated objects are split into parts connected by revolute joints whose values are set per session (Fig.~\ref{fig:supp-instances}). Each mesh is stored in an object frame with its origin at the bottom center, $+z$ up, and $+x$ toward its front. The median distance from scan points to the mesh is 2.7\,mm in the office and 2.6\,mm in the conference room, within the D455 depth noise. Rendered into scan frames not used for reconstruction, the meshes achieve a median silhouette IoU of 0.91 in the office and 0.87 in the conference room against the SAM~3 masks (Fig.~\ref{fig:supp-iou}). The remaining mismatch may also reflect noise in the SAM~3 reference masks.

\begin{figure}[tp]
    \centering
    \includegraphics[width=\linewidth]{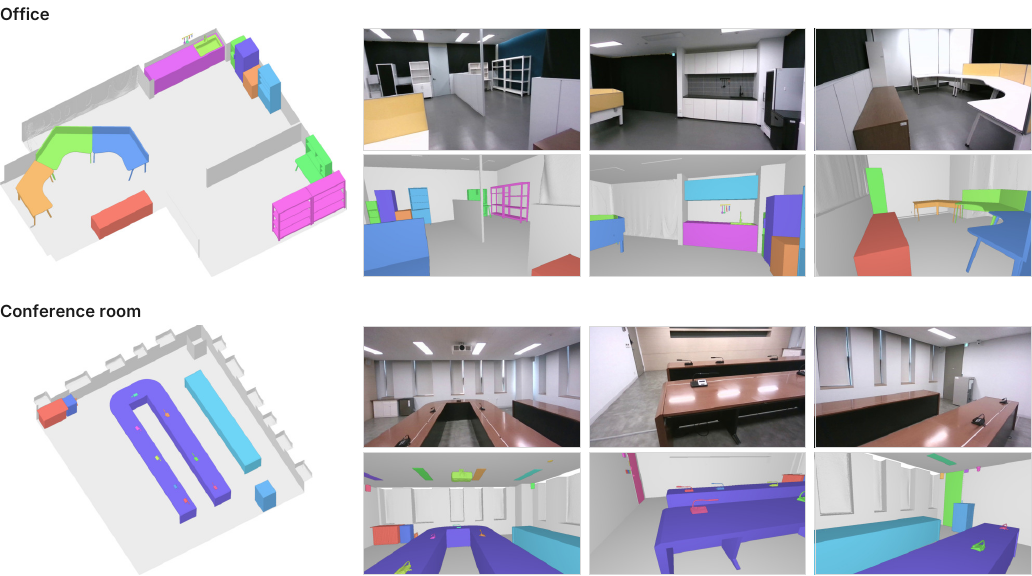}
    \caption{\textbf{Empty-room meshes.} Images from the empty-room capture of the office (upper two rows) and the conference room (lower two rows), each above the empty-room mesh rendered from the same camera.}
    \label{fig:supp-emptyroom}
\end{figure}

\noindent\textbf{Background.} The background of every semantic map, consisting of the room structure and the fixed furniture, is one empty-room mesh per place. In the office, the floor, ceiling, walls, partition, and column are fitted as planes to the LiDAR map of the empty room, and the fixed furniture as boxes and sets of planes. In the conference room, the room is a cuboid with window reveals, and the tables and fixtures are modeled individually. Both meshes were checked against RGB images from many sessions, and Fig.~\ref{fig:supp-emptyroom} compares them with images from a capture of each empty room.

\begin{figure}[tp]
    \centering
    \includegraphics[width=\linewidth,height=0.86\textheight,keepaspectratio]{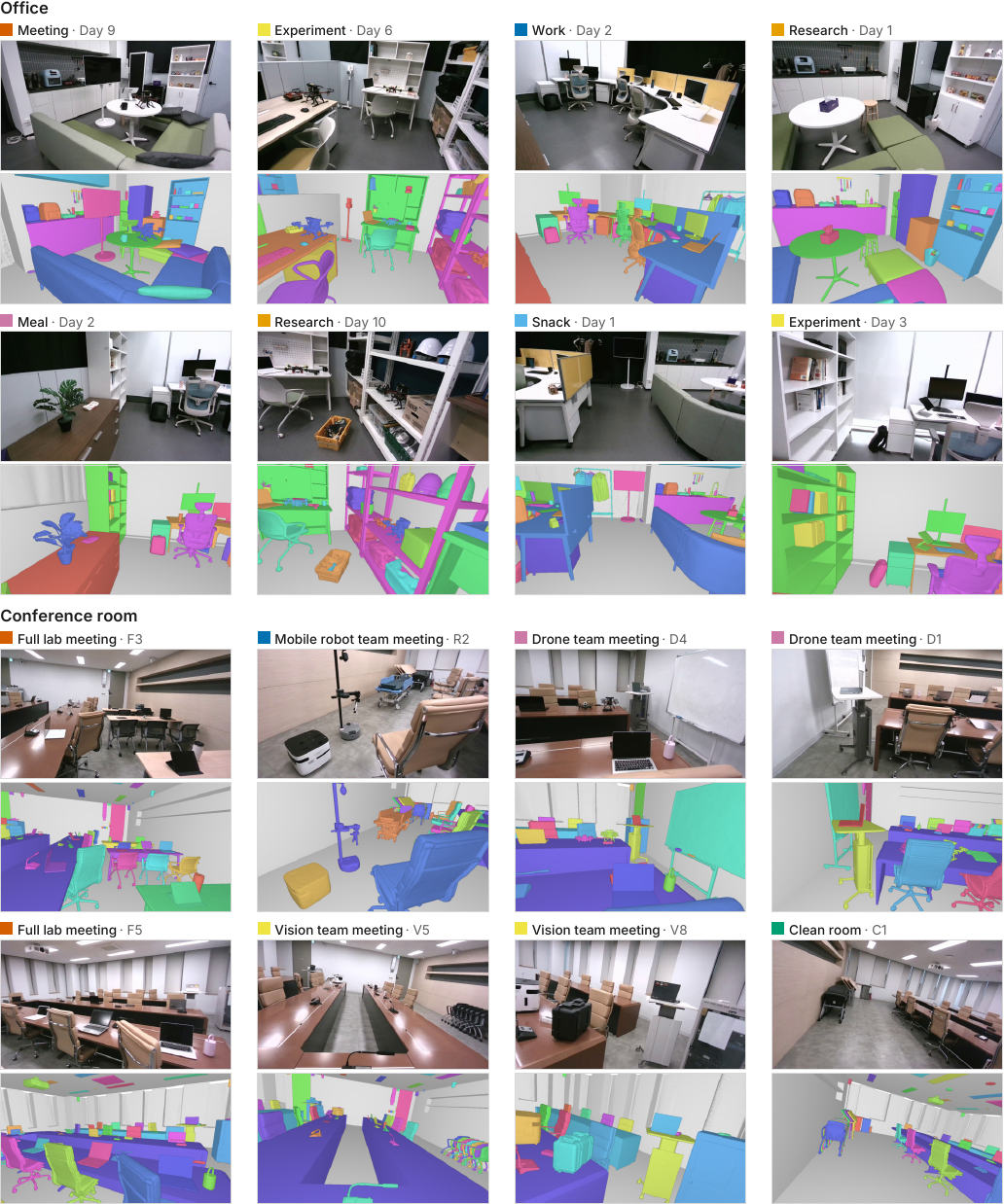}
    \caption{\textbf{Semantic maps rendered into held-out views.} Eight sessions of the office (top) and eight of the conference room (bottom), each labeled with its event and its day or session code. Each pair shows an RGB image from the SPARSE capture of the session (top) and the semantic map rendered from the same camera with one color per instance (bottom).}
    \label{fig:supp-renderings}
\end{figure}

\noindent\textbf{Instance poses.} Instance labels are first transferred to a session mesh fused from all three captures of the session, which serves only for annotation and is not released. Unchanged instances keep their pose from the previous session, which annotators verify against the images. Changed instances are aligned to the DENSE observations by ICP or FoundationPose~\cite{foundationpose} and then refined by annotators who inspect the meshes overlaid on the images. Because the instance meshes preserve the true object height, including support parts hidden in the scene, each object is aligned only in the degrees of freedom its motion allows, for example a planar position and yaw for objects that do not tip over; exceptions are aligned manually during verification. Objects that cannot be observed, such as items inside containers, are placed by annotation rules. Automatic checks on silhouette overlap, surface distance, and free space screen every changed pose, and 41\% (office) and 49\% (conference room) pass all of them; annotators nevertheless inspected every pose visually and refined those flagged by the checks, which typically fail under occlusion, missing depth on dark or reflective surfaces, or deformable shapes. Depth rendered from the semantic maps into SEMI and SPARSE views~\cite{tless}, after correcting the depth-dependent bias of the D455, differs from the measured depth by a median of 11.8\,mm (office) and 12.2\,mm (conference room) for changed instances and 11.8 and 14.2\,mm for unchanged instances, close to static background objects measured in the same way (9.8 and 10.8\,mm). Shifting the changed instances by 1 or 2\,cm raises this residual to 12.8--13.2 or 15.8--16.2\,mm, respectively, supporting the consistency of the fitted poses with the held-out depth measurements. In the conference room, the higher residual of unchanged instances rests on only 214 measurements, whose poses are carried over from earlier sessions rather than refitted. Fig.~\ref{fig:supp-renderings} compares images with renderings of the semantic maps.

\noindent\textbf{Semantic maps and scene deltas.} Each semantic map places the instance meshes at their poses on the empty-room mesh; every face stores the ID and label of its instance, and a list gives the mesh, pose, object frame, and support of every instance. Scene deltas are derived from the support graphs of consecutive sessions and the change records below: each changed instance records its change type, its support and pose before and after the change, and the responsible event or events.

\noindent\textbf{Instance identities and change records.} Every instance keeps one ID across all sessions of its place. The instance list in the released metadata of each place records the group, owner, default support, and receptacle role of every instance, and whether it is articulated or changes shape. Within each place, visually identical instances, such as the 13 chairs of the conference room, form a group whose members keep separate IDs but are interchangeable in evaluation (Sec.~\ref{sec:supp-benchmark}); the office has 28 such groups and the conference room 8. The tracking history in the same metadata records how every instance changed before each session: added to or moved onto a support, placed beside an object, returned to its default support, removed, shifted within its support, or changed state (folding or the contents of a container). These records were written during capture whenever an object was moved and were checked against the fitted poses afterwards, and every discrepancy was resolved.

\clearpage

\subsection{Data Format and Release}
\label{sec:supp-format}

This section describes how the released data are organized and stored.

\noindent\textbf{Organization.} Each place is released as one folder (Fig.~\ref{fig:supp-tree}). Its top level holds the instance meshes and the empty-room mesh (Sec.~\ref{sec:supp-gt}), the metadata of the place with the event schedule, the instance list, and the tracking history (Secs.~\ref{sec:supp-places} and~\ref{sec:supp-gt}), and a manifest that lists every session with its phase, date, event, and captures. Each session has one folder, named after its day and event in the office and after its week and event code in the conference room, where the test sessions are grouped in the folders of Weeks 10 and 11. A session folder holds the sensor data and trajectories of its SEMI and SPARSE captures, its semantic map, and its scene graph and scene delta. Test sessions are released with the same ground truth as history sessions. The seed session of the office has only a SPARSE capture, and on the office test days, most SPARSE folders are named with the order in which the three areas of the office were visited (e.g., \texttt{SPARSE\_P132}). As noted in Sec.~\ref{sec:supp-capture}, DENSE captures are not released: they were recorded only to construct the ground truth and revisit parts of the room many times, so their density varies across the room and between sessions. Their trajectories are shown in Fig.~\ref{fig:supp-captures} only to illustrate how the ground truth was obtained.

\noindent\textbf{Sensor data.} Each capture provides its calibration, RGB and depth images, LiDAR scans, IMU measurements, and index files (Tab.~\ref{tab:supp-formats}). RGB and depth images are pixel-aligned on the undistorted pinhole grid of the color camera (Sec.~\ref{sec:supp-capture}), whose optical frame is the reference of all extrinsics. LiDAR scans are stored as staggered $64 \times 1024$ grids with the time of each column, and the beam model in the calibration converts them to points; returns within $\pm 45^\circ$ of the rear direction are set to zero (Sec.~\ref{sec:supp-capture}). All streams of a capture share one clock in nanoseconds from the start of the capture, and the index files give the timestamp of every frame and the depth frame paired with each RGB frame.

\noindent\textbf{Ground truth.} Trajectories give the pose of the color optical frame at every RGB frame and of the LiDAR frame at the start of every scan, both in the room frame, and each capture also has its LiDAR map. The semantic map consists of the semantic mesh, in which every face stores its instance ID, label, and source, and of the instance poses; the scene graph stores the supports, and the scene delta the changes since the previous captured session (Sec.~\ref{sec:supp-gt}). Each instance has two poses: $T$ places its mesh file in the room, and $T_\text{object}$ gives its object frame. Instance meshes are stored in their object frames, so the two coincide, whereas the background is stored in the room frame. All geometry is in meters in one room frame per place, with $+z$ up. In the office, the floor and two walls at one corner of the empty-room mesh define the origin and axes; in the conference room, the origin is the floor center of the room cuboid, with $+y$ toward the doors.

\noindent\textbf{Release.} The dataset will be publicly released. It amounts to about 0.6\,TB for the office and 0.2\,TB for the conference room.

\begin{table}[b]
    \centering
    \footnotesize
    \caption{\textbf{Released data formats.} Sensor data, trajectories, and LiDAR maps are given per capture, and the other ground truth per session. Sensor rates are listed in Tab.~\ref{tab:supp-sensors}(a).}
    \label{tab:supp-formats}
    \begin{tabularx}{\linewidth}{@{}l>{\raggedright\arraybackslash}X@{}}
        \toprule
        Data & Format and convention \\
        \midrule
        \multicolumn{2}{@{}l}{\textit{Sensor data}} \\
        RGB & PNG, $1270 \times 715$, 8-bit, undistorted pinhole \\
        Depth & PNG on the RGB pixel grid, uint16 in mm; 0: no measurement \\
        LiDAR & NPZ, staggered $64 \times 1024$ grids of range (mm), signal, reflectivity, and near-IR, with the time of each column; 0: no return or removed \\
        IMU & CSV, D455 accelerometer and gyroscope, Ouster IMU; m/s$^2$, rad/s \\
        Calibration & YAML, camera intrinsics, LiDAR beam model, extrinsics to the color optical frame, IMU noise \\
        Index & CSV, timestamp of every frame, depth frame paired with each RGB frame \\
        \midrule
        \multicolumn{2}{@{}l}{\textit{Ground truth}} \\
        Trajectories & Text, per frame: time (s), $x\,y\,z$, $q_x\,q_y\,q_z\,q_w$ of the camera or LiDAR in the room frame \\
        LiDAR map & PLY points in the room frame \\
        Semantic mesh & PLY, per face: instance ID, label, source, color \\
        Instance poses & JSON and CSV, per instance: mesh file, $T$, $T_\text{object}$, support \\
        Scene graph & Node-link JSON, instances and room parts as nodes, supports as edges \\
        Scene delta & JSON, changes since the previous captured session with their records \\
        \midrule
        \multicolumn{2}{@{}l}{\textit{Place}} \\
        Instance meshes & PLY in object frames; JSON list of meshes and states and the mesh of each session \\
        Metadata & XLSX, event schedule, instance list, tracking history \\
        Manifest & JSON, sessions with phase, date, event, and captures \\
        \bottomrule
    \end{tabularx}
\end{table}

\makeatletter
\@ifundefined{dirtree}{\providecommand*\DT@fromsty{}\input{dirtree.tex}}{}
\makeatother

\begin{figure}[t]
    \centering
    \footnotesize
    \renewcommand*\DTstyle{\ttfamily\footnotesize}
    \renewcommand*\DTstylecomment{\rmfamily\itshape\footnotesize}
    \DTsetlength{0.2em}{0.9em}{0.2em}{0.4pt}{1.6pt}
    \begin{minipage}{0.5\linewidth}
    \dirtree{%
    .1 \textless place\textgreater/.
    .2 README.md, manifest.json.
    .2 \textless place\textgreater\_metadata.xlsx.
    .2 INSTANCE/.
    .3 000\_EMPTY BACKGROUND/ \DTcomment{empty room}.
    .3 \textless id\textgreater\_\textless NAME\textgreater/ \DTcomment{meshes, meshes.json}.
    .2 DAY\_xx/EVENT\_yy\_\textless NAME\textgreater/ \DTcomment{one session}.
    .3 input/\textless capture\textgreater/.
    .4 calibration/calib\_all.yaml.
    .4 d455\_color/, d455\_depth/ \DTcomment{\textless idx\textgreater.png}.
    .4 ouster\_lidar/ \DTcomment{\textless idx\textgreater.npz}.
    .4 imu/, index/ \DTcomment{*.csv}.
    .3 pose/\textless capture\textgreater/.
    .4 traj\_camera.txt, traj\_lidar.txt.
    .4 map.ply.
    .3 semantic\_map/.
    .4 semantic\_mesh.ply.
    .4 instance\_poses.json, .csv.
    .3 scene\_graph/.
    .4 scene\_graph.json.
    .4 scene\_graph\_delta.json.
    }
    \end{minipage}
    \caption{\textbf{Folder structure of a released place.} Conference room sessions are named \texttt{WEEK\_xx/EVENT\_yy\_\textless code\textgreater}, and \texttt{\textless capture\textgreater} is SEMI or SPARSE. Formats are given in Tab.~\ref{tab:supp-formats}.}
    \label{fig:supp-tree}
\end{figure}

\clearpage

\section{Benchmark Tasks and Evaluation Protocol}
\label{sec:supp-benchmark}

This section specifies the protocol of the benchmark tasks (Sec.~\ref{subsec:tasks}): the inputs a method receives, the output it must produce, the sessions and pairs that are scored, and how they are scored (Tab.~\ref{tab:supp-tasks}). To evaluate a method, one produces the output in the format defined for the task (Secs.~\ref{sec:supp-ct} and~\ref{sec:supp-st}) and reports it with the input conditions of the result (Sec.~\ref{sec:supp-rules}); the evaluation code then scores it on the evaluation sets (Sec.~\ref{sec:supp-sets}) with the metrics of Sec.~\ref{sec:supp-scoring}. Every result on Seasoned Place in Sec.~\ref{sec:experiments} and Sec.~\ref{sec:supp_additional} follows this protocol. {The evaluation code will be publicly released with the dataset, together with the lists of the CT and ST sets, the provided trajectories, the object vocabulary of \sysname, and the input packages of the ST set.}

\begin{table}[!hb]
    \centering
    \footnotesize
    \caption{\textbf{Benchmark tasks.} Notation follows Sec.~\ref{subsec:tasks}. SLAM estimates the trajectory, and mapping is given it. Each result declares its input conditions (Sec.~\ref{sec:supp-rules}), such as whether time and events are given in the seasoned tasks. Secs.~\ref{sec:supp-ct} and~\ref{sec:supp-st} define the outputs, and Sec.~\ref{sec:supp-scoring} the metrics.}
    \label{tab:supp-tasks}
    \setlength{\tabcolsep}{4pt}
    \renewcommand{\arraystretch}{1.15}
    \begin{tabularx}{\linewidth}{@{}>{\raggedright\arraybackslash}p{1.8cm} >{\raggedright\arraybackslash}p{3.6cm} >{\raggedright\arraybackslash}p{2.6cm} >{\raggedright\arraybackslash}p{2.6cm} >{\raggedright\arraybackslash}p{1.7cm} >{\raggedright\arraybackslash}X@{}}
        \toprule
        Task & Formulation & Given & Output & Evaluation set & Metrics \\
        \midrule
        \textbf{CT1}\newline Semantic SLAM and mapping
            & \emph{SLAM:}\newline $\mathcal{M}_i\rightarrow\mathcal{T}_i,\mathcal{S}_i$\newline \emph{Mapping:}\newline $\mathcal{M}_i+\mathcal{T}_i\rightarrow\mathcal{S}_i$
            & Provided observations of one session; mapping: its trajectory
            & Object instances, each as 3D points; SLAM: camera poses
            & CT set: 75 sessions
            & Instance F1 @0.25, @0.50; APE, RPE (t, r), and failures of estimated trajectories \\
        \addlinespace[6pt]
        \textbf{CT2}\newline Cross-session change
            & $(\mathcal{M}_i\text{ or }\mathcal{S}_i),\,(\mathcal{M}_j\text{ or }\mathcal{S}_j)$\newline $\rightarrow\mathcal{C}_{ij},\,\Delta\mathcal{S}_{ij}$
            & Observations or semantic maps of $i$ and $j$
            & Object correspondences and the pose change of each
            & CT set: 75 pairs
            & Matching P, R, F1; accuracy on added, removed, moved, and all changed objects; motion accuracy @10, @20 \\
        \midrule
        \textbf{ST1}\newline Seasoned SLAM and mapping
            & \emph{SLAM:}\newline $\mathcal{H}_{1:p}+\mathcal{E}_{pc}+\mathcal{M}_c\rightarrow\mathcal{T}_c,\mathcal{S}_c$\newline \emph{Mapping:}\newline $\mathcal{H}_{1:p}+\mathcal{E}_{pc}+\mathcal{M}_c+\mathcal{T}_c\rightarrow\mathcal{S}_c$
            & History up to $p$, events since $p$, observations of $c$; mapping: its trajectory
            & Semantic map of $c$ in the IDs and world frame of the history; SLAM: camera poses
            & ST set: 42 pairs (18 ID, 24 OOD)
            & Instance F1 @0.25, @0.50; matching P, R, F1; accuracy on added, removed, moved, and all changed objects \\
        \addlinespace[6pt]
        \textbf{ST2}\newline Seasoned prediction
            & $\mathcal{H}_{1:p}+\mathcal{E}_{pc}+\bar{\mathcal{S}}_c\rightarrow\mathcal{S}_c$
            & History up to $p$, events since $p$, partial semantic map of $c$
            & Receptacle or absence of each unobserved object
            & ST set: 42 pairs (18 ID, 24 OOD)
            & Receptacle accuracy on moved, removed, added, and all changed objects; change detection P, R, F1 \\
        \addlinespace[6pt]
        \textbf{ST3}\newline Seasoned retrodiction
            & $\mathcal{H}_{1:p}+\mathcal{S}_c\rightarrow\mathcal{E}_{pc}$
            & History up to $p$, semantic map of $c$
            & Event types between $p$ and $c$, in temporal order
            & ST set: 42 pairs (18 ID, 24 OOD)
            & Top-1 accuracy; precision, recall, F1; exact match; number of types \\
        \bottomrule
    \end{tabularx}
\end{table}

\subsection{Common Rules and Input Conditions}
\label{sec:supp-rules}

The settings below describe the reference evaluation used in this paper. The released data also support other sensor combinations, frame rates, models, and map representations. Results using different settings report their input conditions and any changes to the evaluation protocol. Task-specific information boundaries remain unchanged.

\begin{table}[t]
    \centering
    \footnotesize
    \caption{\textbf{Input conditions.} Conditions relevant to interpreting the reported results. The last column summarizes the settings used in the main tables.}
    \label{tab:supp-conditions}
    \setlength{\tabcolsep}{4pt}
    \renewcommand{\arraystretch}{1.15}
    \begin{tabularx}{\linewidth}{@{}>{\raggedright\arraybackslash}p{2.3cm} >{\raggedright\arraybackslash}X >{\raggedright\arraybackslash}p{2.5cm} >{\raggedright\arraybackslash}X@{}}
        \toprule
        Condition & Values & Tasks & Settings in Tabs.~\ref{tab:ct1}--\ref{tab:st3} \\
        \midrule
        Frame sampling & {All frames (30\,Hz, reference input); other rates} & CT1, CT2, ST1 & All frames \\
        \addlinespace[4pt]
        Execution & Online (real-time replay with fixed compute); offline (no time limit) & CT1, CT2, ST1 & Tab.~\ref{tab:ct1}: online and offline (SLAM settings), offline (mapping setting); Tabs.~\ref{tab:ct2} and~\ref{tab:st1}: offline \\
        \addlinespace[4pt]
        Sensors & RGB-D; other combinations of the RGB, depth, IMU, and LiDAR streams of the capture & CT1, CT2, ST1 & RGB-D \\
        \addlinespace[4pt]
        Trajectory & Estimated by the method; ORB-SLAM3 estimate (provided, or computed alongside online); provided ground truth & CT1, ST1, and the maps used in CT2 & Tab.~\ref{tab:ct1}: SLAM settings (own or ORB-SLAM3) and mapping setting (ground truth); Tab.~\ref{tab:ct2}: own or ORB-SLAM3; Tab.~\ref{tab:st1}: ground truth \\
        \addlinespace[4pt]
        Maps & Built by the method from the measurements; the method's own CT1 maps; maps of another method & CT2; ST1 (session $c$) & Tab.~\ref{tab:ct2}: (RGB-D pair), (own), and (ours); Tab.~\ref{tab:st1}: maps of \sysname \\
        \addlinespace[4pt]
        Object vocabulary & {Vocabulary of \sysname (default); public vocabulary of the method; the labels of the place (Tab.~\ref{tab:supp-stats}); other} & CT1, CT2, ST1 & {Maps of \sysname: its vocabulary (Sec.~\ref{sec:supp-reference}); other methods: their public configurations} \\
        \addlinespace[4pt]
        History and input maps & Built by the method; ground truth & ST1, ST2, ST3 & Ground truth \\
        \addlinespace[4pt]
        Context & None; time; events; time and events & ST1, ST2, ST3 & Base, +time, and +time+events rows \\
        \addlinespace[4pt]
        Output scope & All objects; changed objects only & CT2 & Changed objects only: (RGB-D pair) in Tab.~\ref{tab:ct2} \\
        \addlinespace[4pt]
        {Output conversion} & {None; maps converted to 3D points} & {CT1, CT2, ST1} & {Object meshes of Khronos and REACT sampled into points (Sec.~\ref{sec:supp-impl-ct})} \\
        \bottomrule
    \end{tabularx}
\end{table}

\noindent\textbf{Inputs.} {The provided observations come only from the SPARSE capture of each session, also in the mapping setting, with sensor streams and frame selection specified by the declared input conditions.} RGB and depth images share one pixel grid ($1270\times715$), and timestamps and camera intrinsics are provided. {Unless otherwise stated, results using sensor observations are reported with the reference input, all RGB-D frames at 30\,Hz (Sec.~\ref{subsec:tasks}).} {Each RGB frame is given with its paired depth frame and the RGB timestamp, and each method selects the frames it processes.} {Other streams and rates may also be used and are declared, as for the results with IMU or LiDAR streams in Sec.~\ref{sec:supp_additional}.} No ground truth of an evaluated session is given beyond the inputs of the task. {Two trajectories are provided at all frames (30\,Hz): the ground truth, and an ORB-SLAM3~\cite{orbslam3} estimate computed in RGB-D mode once per capture, in which frames of a second, never-merged map have no pose.}

\noindent\textbf{Execution.} Online, each frame becomes available at its capture time, and whenever a method is ready, it takes the most recent of the frames it selects and skips the earlier ones; the map at the end of the stream is scored with the trajectory up to that time. Offline, all frames are given in order without a time limit. Online, the provided ORB-SLAM3 estimate is replaced by one computed alongside the method under the same rule. Since the frames processed online depend on the hardware, online results declare the CPU and GPU resources shared by the method and this ORB-SLAM3.

\noindent\textbf{Processing.} CT1 processes each session from scratch, and CT2 each pair without state from other pairs. ST methods process each pair from its input package, which holds the history up to session $p$ and the timestamps used for evaluation (Sec.~\ref{sec:supp-st}); released data of later sessions and the original timestamps of OOD pairs are not read.

\noindent\textbf{Training and tuning.} Pretrained models and external data may be used and are reported. Training or tuning on Seasoned Place uses only sessions outside the CT set in CT, and only the training segment (Sec.~\ref{sec:supp-sets}) and the history of each pair in ST. The ground truth and scores of evaluated sessions and pairs are never used for training or tuning. {The object vocabulary is declared by its source (Tab.~\ref{tab:supp-conditions}); that of \sysname is released with the dataset as the default.}

\noindent\textbf{Existing methods.} For the baseline experiments reported in this paper, methods use the frame intervals of their public configurations on the 30\,Hz input. Other frame-count parameters, and frame intervals at other input rates, are scaled by the ratio of the rate at which a method receives frames to that assumed by its public configuration, unless the rates are close; parameters in seconds retain their public values. Sec.~\ref{sec:supp-impl} lists every change from a public configuration.

\noindent\textbf{Identical instances and failed runs.} Instances of one group of visually identical instances (Sec.~\ref{sec:supp-gt}) are interchangeable: a match between members of the same group counts as correct (Sec.~\ref{sec:supp-scoring}). A failed run is scored, not dropped: as an empty output in CT1, CT2, and ST1, as the state in $p$ for every query in ST2, and as an empty answer in ST3.

\subsection{Evaluation Sets}
\label{sec:supp-sets}

\begin{figure}[t]
    \centering
    \includegraphics[width=\linewidth]{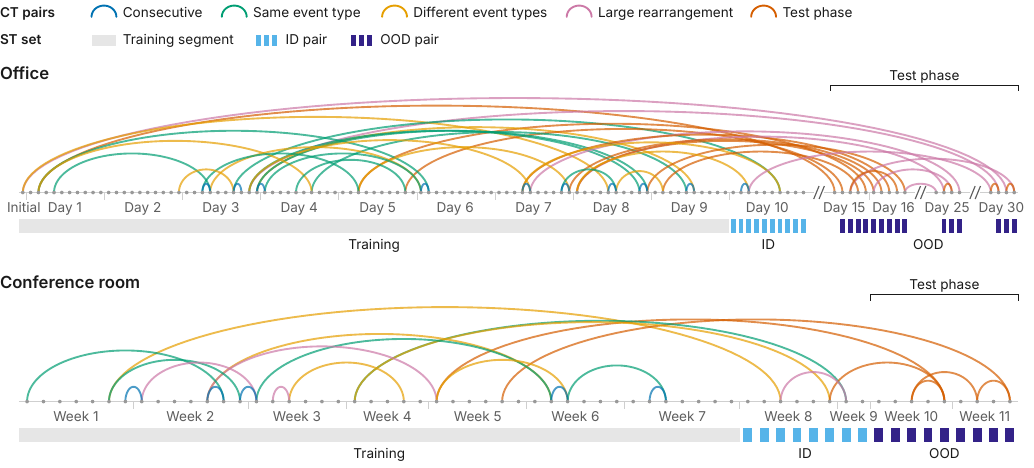}
    \caption{\textbf{Evaluation sets.} Sessions of the office (top) and the conference room (bottom) in capture order, with the long gaps between the office test days folded. Above the axis, arcs join the two sessions of each CT pair, colored by category. Below the axis, bands mark the training segment of the ST set, and ticks mark the session $c$ of each ID and OOD pair. Brackets mark the test phase.}
    \label{fig:supp-sets}
\end{figure}

Both evaluation sets are fixed lists built on the history and test phases of each place (Sec.~\ref{sec:supp-places}) and released with the evaluation code (Tab.~\ref{tab:supp-sets}, Fig.~\ref{fig:supp-sets}).

\begin{table}[b]
    \centering
    \footnotesize
    \caption{\textbf{Evaluation sets.} (a) CT set: CT1 sessions and CT2 pairs per category. (b) ST set: pairs $(p,c)$ by the session of $c$; the last column gives the number of sessions in the history $\mathcal{H}_{1:p}$.}
    \label{tab:supp-sets}
    \begin{minipage}[t]{0.36\linewidth}
    \centering
    (a) CT set\\[3pt]
    \setlength{\tabcolsep}{4pt}
    \begin{tabular}{@{}lrr@{}}
        \toprule
         & Office & Conf. \\
        \midrule
        \multicolumn{3}{@{}l}{\textit{CT1 sessions}} \\
        Total & 50 & 25 \\
        \midrule
        \multicolumn{3}{@{}l}{\textit{CT2 pairs}} \\
        Consecutive sessions & 10 & 5 \\
        Same event type & 10 & 5 \\
        Different event types & 10 & 5 \\
        Large rearrangements & 8 & 4 \\
        Test phase & 12 & 6 \\
        \cmidrule(l){2-3}
        Total & 50 & 25 \\
        \bottomrule
    \end{tabular}
    \end{minipage}\hfill
    \begin{minipage}[t]{0.61\linewidth}
    \centering
    (b) ST set\\[3pt]
    \setlength{\tabcolsep}{6pt}
    \begin{tabular}{@{}llllcc@{}}
        \toprule
        Place & Split & Sessions $c$ & Timestamps & Pairs & $|\mathcal{H}_{1:p}|$ \\
        \midrule
        Office & Training & Initial, Days 1--9 & history only & not scored & -- \\
        & ID & Day 10 & true & 10 & 91--100 \\
        & OOD & Days 15--30 & reassigned & 15 & 102--118 \\
        \midrule
        Conf. & Training & Weeks 1--7 & history only & not scored & -- \\
        & ID & Weeks 8--9 & true & 8 & 44--51 \\
        & OOD & Weeks 10--11 & reassigned & 9 & 52--60 \\
        \midrule
        Total & ID & & & 18 & \\
        & OOD & & & 24 & \\
        \bottomrule
    \end{tabular}
    \end{minipage}
\end{table}

\noindent\textbf{CT set.} The CT set contains 50 session pairs in the office and 25 in the conference room, in five categories: consecutive sessions, the same event type on different days (office) or weeks (conference room), different event types on different days or weeks, pairs with large rearrangements, and pairs that enter or lie within the test phase. CT1 is evaluated on the sessions of these pairs, 50 in the office and 25 in the conference room, and each session belongs to at most three pairs. The set spans both phases.

\noindent\textbf{ST set.} The ST set contains 42 pairs $(p,c)$ of consecutively captured sessions, which may be separated by several events. Each pair comes with the history $\mathcal{H}_{1:p}$ of all sessions up to $p$. The training segment (the initial session and Days 1--9 in the office; Weeks 1--7 in the conference room) serves only as history and is never scored. The in-distribution (ID) pairs cover the rest of the history phase at the true timestamps. The out-of-distribution (OOD) pairs cover the test phase: its pairs keep their semantic maps, events, and histories, but $t_p$ and $t_c$ are replaced by the timestamps of another pair with different events, shifted by whole days (office) or weeks (conference room) to just after the true $t_c$. The other pair thus sets the time of day, the weekday in the conference room, and the elapsed time, and the time slot of $c$ changes in 23 of the 24 pairs. Gaps whose events were not recorded, between the office test days, are not ST pairs and enter the history without events.

\subsection{Conventional Tasks}
\label{sec:supp-ct}

This section specifies the outputs of CT1 and CT2 and their interpretation; the scoring is given in Sec.~\ref{sec:supp-scoring}.

\noindent\textbf{CT1 output.} In the SLAM setting, the output is a camera trajectory in the world frame. Its poses are reported with their timestamps and scored at those times, whether the estimate is frame-based, keyframe-based, or continuous-time. Intervals for which the method provides no valid estimate are marked invalid, and poses belonging to unmerged maps retain their map identifiers. Semantic maps may use any internal representation and are converted to instance-labeled 3D points for scoring. The conversion procedure is reported with the result. Labels are optional and not used in scoring. Only the final map is scored; tentative objects and points that the method does not retain in its final map are excluded. Online, the trajectory and the map are those returned when the stream ends, after any final step of the method, such as a global bundle adjustment.

\noindent\textbf{CT1 scoring.} Each session of the CT set is scored on its observable in-scope instances (Sec.~\ref{sec:supp-scoring}). APE, RPE, and tracking failures are computed for estimated trajectories; a method that uses a provided trajectory is assigned the errors of that trajectory. Instance F1 at IoU thresholds of 0.25 and 0.50 is computed from a one-to-one matching between predicted and ground-truth instances that ignores labels.

\noindent\textbf{CT2 output.} The output consists of the objects of both sessions, represented as in CT1, and correspondences between objects of sessions $i$ and $j$. Each object may appear in at most one correspondence; additional correspondences of the same object count as false positives. Each correspondence may carry the pose change of the object, either as a rigid transform or as a translation only, and the result declares which form is given. An estimated alignment between the two maps may also be provided. A method that takes the maps of another method as input, such as the session maps of \sysname (Sec.~\ref{sec:supp-reference}), declares that method and the trajectory condition of the maps.

\begin{table}[t]
    \centering
    \footnotesize
    \caption{\textbf{Interpretation of change outputs in CT2 and ST1.} Each row gives a form of output and the change label or pose change that the evaluation code derives from it.}
    \label{tab:supp-output}
    \setlength{\tabcolsep}{4pt}
    \renewcommand{\arraystretch}{1.15}
    \begin{tabularx}{\linewidth}{@{}>{\raggedright\arraybackslash}p{5.2cm} >{\raggedright\arraybackslash}X@{}}
        \toprule
        Output form & Derived change label or pose change \\
        \midrule
        Rigid pose change & Used as reported \\
        \addlinespace[3pt]
        Translation only & Rotation change taken as zero \\
        \addlinespace[3pt]
        Object shapes per session, no pose change & Translation between the centers of the two corresponded shapes; rotation change taken as zero \\
        \addlinespace[3pt]
        Changed objects only & Linked pair: moved; unlinked object: removed (first session) or added (second session); unreported object: unchanged; motion accuracy N/A \\
        \addlinespace[3pt]
        Object without correspondence & Removed (first session) or added (second session) \\
        \bottomrule
    \end{tabularx}
\end{table}

\noindent\textbf{CT2 scoring.} Change labels are assigned by the evaluation code rather than taken from the method: a corresponded object is labeled moved or unchanged from its reported pose change (Sec.~\ref{sec:supp-scoring}), and an object without a correspondence is labeled removed in session $i$ or added in session $j$. Tab.~\ref{tab:supp-output} specifies how outputs with a partial pose change or with only changed objects are interpreted; metrics that an output cannot express are reported as N/A. Each pair of the CT set is scored on its in-scope objects under the observability rules of Sec.~\ref{sec:supp-scoring}; state changes are not scored.

\subsection{Seasoned Tasks}
\label{sec:supp-st}

This section specifies the inputs and outputs of ST1, ST2, and ST3; the scoring is given in Sec.~\ref{sec:supp-scoring}.

\noindent\textbf{Input package.} Each pair $(p,c)$ of the ST set comes with an input package that holds the history $\mathcal{H}_{1:p}$, the timestamps $t_p$ and $t_c$ used for evaluation (Sec.~\ref{sec:supp-sets}), the events $\mathcal{E}_{pc}$ in ST1 and ST2, and the input of session $c$. The history consists of the semantic maps $\mathcal{S}_1,\dots,\mathcal{S}_p$, which include the receptacle of every instance, its supporting surface or container (Sec.~\ref{sec:supp-gt}), and the event sequences between consecutive sessions; gaps whose events were not recorded have none. {Under the ground-truth condition (Tab.~\ref{tab:supp-conditions}), which all reported results use (Sec.~\ref{sec:supp-impl-st}), the history and, in ST2 and ST3, the semantic map of session $c$ are ground truth.} Events are given as event types in temporal order. The vocabulary of the office consists of its event types except Before Work, which records the room before the members arrive, and thus has nine types. The vocabulary of the conference room consists of its five event types and \emph{Other use}, a label used in the ST tasks to represent intervening use and tidying by other users (Sec.~\ref{sec:supp-places}). A method may serialize the history in any form and may be trained on the history of each pair.

\noindent\textbf{Context.} The context condition (Tab.~\ref{tab:supp-conditions}) determines which parts of the package are given. Without time, the timestamps are removed; without events, the event types are removed. With events, ST1 and ST2 receive the event types of past gaps and $\mathcal{E}_{pc}$, whereas ST3 receives only those of past gaps.

\noindent\textbf{ST1.} The input is the input package and the measurements of session $c$, with its trajectory in the mapping setting. {The output is the semantic map $\mathcal{S}_c$, represented as in CT1, in the IDs and the world frame of the history: an object of the history keeps its ID, and only objects new to the history receive new IDs.} {In the SLAM setting, the output also includes the trajectory $\mathcal{T}_c$, as in CT1.} The correspondences $\mathcal{C}_{pc}$ are the pairs of equal IDs in $\mathcal{S}_p$ and $\mathcal{S}_c$, and the pose changes follow from the two poses; they are scored with the rules of CT2 (Sec.~\ref{sec:supp-ct}, Tab.~\ref{tab:supp-output}), and $\mathcal{S}_c$ with those of CT1. Objects that the method keeps from the history without observing them in $c$ belong to $\mathcal{S}_c$ and are scored. Methods may retain, update, or reconstruct object shapes using the permitted history and current measurements. The ground truth of session $c$ is not used.

\noindent\textbf{ST2.} Although ST2 is defined as completing the full map, it is scored at the receptacle level: for each unobserved object, the method predicts its receptacle (the supporting surface or container recorded in the scene graph) or its absence, which is where a robot would look for the object. The input is the input package and the partial semantic map $\bar{\mathcal{S}}_c$ (illustrated in Fig.~\ref{fig:tasks}), which lists the visible objects of session $c$ with their receptacles. The visible part is one region, fixed for each pair: in the office, one of the three areas (lounge, lab area, and office desks) other than the area of the latest event; in the conference room, one of three zones in the world frame of the room (Fig.~\ref{fig:supp-places}): front ($y > 2$\,m, toward the doors), side ($x > 2$\,m, $y \le 2$\,m), or center (the rest). Fixtures, the objects supported by the room structure other than the floor (walls, partition, ceiling, and columns) in $p$, are always visible and are not scored. The queries are all objects that appear in the history except the visible objects and fixtures, including objects absent in $p$; objects that first appear in $c$ are not queried. For each query, the output is one receptacle from the candidate set, which consists of the objects that have supported another object in the history or are listed as receptacles in the instance list (Sec.~\ref{sec:supp-gt}), the room structure, and absence. Only queries present in $p$ or $c$ are scored.

\noindent\textbf{ST3.} The input is the input package and the semantic map $\mathcal{S}_c$, without $\mathcal{E}_{pc}$. The output is a list of event types from the vocabulary of the place in temporal order. The answer is compared with the true event types as a set, so order and repetitions are not scored; the first answered type is used for top-1 accuracy.

\subsection{Scoring and Metrics}
\label{sec:supp-scoring}

Tab.~\ref{tab:supp-metrics} summarizes the metrics of all tasks; the paragraphs below define how they are computed.

\begin{table}[t]
    \centering
    \footnotesize
    \caption{\textbf{Metrics.} $K$: number of ground-truth correspondences. $P$, $G$: answered and true event types of a pair. Thresholds and the scoring ground truth are detailed in Sec.~\ref{sec:supp-scoring}.}
    \label{tab:supp-metrics}
    \setlength{\tabcolsep}{4pt}
    \renewcommand{\arraystretch}{1.15}
    \begin{tabularx}{\linewidth}{@{}>{\raggedright\arraybackslash}p{0.9cm} >{\raggedright\arraybackslash}p{3.3cm} >{\raggedright\arraybackslash}p{3.0cm} >{\raggedright\arraybackslash}X >{\raggedright\arraybackslash}p{2.3cm}@{}}
        \toprule
        Task & Metric & Measures & Computation & Threshold \\
        \midrule
        CT1 & APE (t, r) & Global trajectory accuracy & RMSE of position and rotation errors after one SE(3) fit per session & -- \\
        \addlinespace[5pt]
        & RPE (t, r) & Local drift & RMSE of relative-motion errors over 3\,m of ground-truth path & 3\,m \\
        \addlinespace[5pt]
        & Tracking failures & Tracking robustness & Sessions without a trajectory, with unmerged maps, or diverged & APE $>$ 1\,m \\
        \addlinespace[5pt]
        & Instance F1 & Object map quality & F1 of a one-to-one matching on surface IoU, labels ignored & IoU 0.25, 0.50 \\
        \midrule
        CT2 & Matching P, R, F1 & Object association & $\mathrm{TP}/(\mathrm{TP}+\mathrm{FP})$, $\mathrm{TP}/K$, and their harmonic mean & Linking IoU 0.25 \\
        \addlinespace[5pt]
        & Change classification accuracy: added, removed, moved, all changed & Recognition of object changes & Correctly labeled instances over instances with that label, for each label and for the three labels together & Move: 10\,cm or 10$^\circ$ \\
        \addlinespace[5pt]
        & Motion accuracy @10, @20 & Pose-change estimation & Fraction of instances in both sessions that are correctly matched and whose pose-change errors are within the tolerance & (10\,cm, 10$^\circ$), (20\,cm, 20$^\circ$) \\
        \midrule
        ST1 & Instance F1, matching P, R, F1, change classification accuracy & Mapping and change with a history & As in CT1 on $\mathcal{S}_c$ and as in CT2 on the equal IDs of $\mathcal{S}_p$ and $\mathcal{S}_c$ & As in CT1, CT2 \\
        \midrule
        ST2 & Receptacle accuracy: moved, removed, added, all changed & Location of unobserved objects & Queries with the correct receptacle or absence over queries with that label, for each label and for the three labels together & -- \\
        \addlinespace[5pt]
        & Change detection P, R, F1 & Detection of changed objects & Predicted change: prediction differs from $p$; true change: state in $c$ differs from $p$ & -- \\
        \midrule
        ST3 & Top-1 accuracy & Most likely event & First answered type is in $G$ & -- \\
        \addlinespace[5pt]
        & P, R, F1 & Correctness of event types & $|P\cap G|/|P|$, $|P\cap G|/|G|$, and their harmonic mean & -- \\
        \addlinespace[5pt]
        & Exact match & Complete event set & $P=G$ & -- \\
        \addlinespace[5pt]
        & Number of types & Answer size & $|P|$ & -- \\
        \bottomrule
    \end{tabularx}
\end{table}

\noindent\textbf{Trajectory.} Each output pose is compared with the ground-truth pose at its time, or with the ground truth interpolated between two poses at most 0.1\,s apart; other poses are not scored. Each estimated trajectory is fitted to the ground truth with one SE(3) transform per session (Sim(3) for methods that use RGB only), using the scored poses of its first map. APE is the error of each scored pose after this fit. RPE compares the relative motion between each scored pose and the first later one whose ground-truth path length from it reaches 3\,m, without alignment. Rotation errors are the angles of the relative rotations. A session fails if it has no trajectory, ends in two or more unmerged maps, or diverges with an APE above 1\,m. Failed sessions are reported as failures and excluded from APE and RPE, so that a failure is not counted again in the errors.

\noindent\textbf{Scoring ground truth.} Each session is scored only on the surfaces observed in all RGB-D frames of its SPARSE capture, whichever frames a method processes. {The semantic mesh is rendered at the ground-truth pose of every such frame; a pixel is valid when its measured depth agrees with the rendered depth within 4\,cm plus 3\% of the depth, up to 4\,m, and outside a 2-pixel band around instance boundaries.} The mesh voxels (2.5\,cm) hit by valid pixels form the observed surface, and an instance is observable when it has at least 200 valid pixels in at least 15 frames, which span 0.5\,s. Scored instances are the observable instances in scope; the room structure and the ceiling- and wall-mounted fixtures of the conference room are out of scope. {Before scoring, each map is moved by the SE(3) or Sim(3) fit of its own trajectory.}

\noindent\textbf{Instance F1.} A predicted object covers the observed voxels within 3.5\,cm of its points, and its IoU with an instance is computed on these voxels. Predictions and scored instances are matched one to one at an IoU of at least 0.25 or 0.50, maximizing the number of matches and then the total IoU. Unmatched instances are false negatives. An unmatched prediction is a false positive unless at least 80\% of its covered voxels lie on surfaces that are not scored and it reaches the threshold with no scored instance, in which case it is ignored; a prediction that covers no voxel is a false positive.

\noindent\textbf{Matching.} In CT2 and ST1, the objects of each map are first linked one to one to the scored instances of their session at an IoU of at least 0.25. When both objects in a correspondence are linked, the correspondence is correct if they are linked to the same instance or to two members of the same group of visually identical instances. Among the equally valid assignments within such groups, the one that agrees with the most correspondences of the method is used, and ties favor equal IDs. Each ground-truth correspondence credits at most one predicted correspondence, and further ones are false positives.

A correspondence is not scored when both objects are unlinked or when either object is ignored as in Instance F1. When only one object is linked, the unlinked object is considered a fragment of its counterpart if at least half of its covered voxels belong to the ground-truth instance linked to the counterpart, in which case the correspondence is not scored. Otherwise, the correspondence is counted as a false positive. This can occur even for visually plausible correspondences when an unlinked fragment resulting from over-segmentation is matched to a different but visually identical instance, as the fragment criterion requires the same ground-truth instance ID.

\noindent\textbf{Change labels.} Every scored instance receives one ground-truth label. An instance present in both sessions is moved when its pose changes by at least 10\,cm or 10$^\circ$, measured at the origin of its object frame, and unchanged otherwise. The method's label applies the same rule to its pose change, expressed in the world frame through the fits of the two maps, and also requires a correct correspondence. An instance present only in the first (second) session is scored as removed (added) when its place is observed in the other session, with at least 200 valid pixels in 15 frames, and is correct when the method's map of the first (second) session contains it without a correspondence. For sessions that are not consecutive, the label follows the net change. The threshold is set above map noise: at 2\,cm or 5$^\circ$, 82--100\% of the correctly matched static objects in maps built with estimated trajectories would be labeled as moved, whereas 10\,cm still covers 97\% of the objects moved to another receptacle between consecutive sessions. Unchanged instances receive no separate accuracy: they make up two thirds of the instances in the office, and an output that reports no change would be correct on all of them; the same holds for the unchanged queries of ST2.

\noindent\textbf{Motion accuracy.} For every instance present in both sessions, the predicted pose change is compared with the ground-truth pose change at the origin of the object frame. The instance passes when its correspondence is correct and both the translation and the rotation errors are within the tolerance; missing or wrong correspondences fail.

\noindent\textbf{Ambiguities.} Identity and rotation ambiguities are handled differently by design. Identical instances cannot be told apart by any observation, so a match within their group counts as correct; scoring them strictly would leave matching to chance, lowering F1 in the conference room by up to 0.14. Rotations are compared without symmetry, since they enter only the change labels and motion accuracy: scoring approximately symmetric objects, such as cups and bottles, by position only changes the change classification accuracies by at most 0.6 points and motion accuracy by at most 2.5 points, and leaves the order of methods unchanged.

\noindent\textbf{ST2 and ST3.} In ST2, each scored query is moved (its receptacle changed), removed (absent in $c$), added (absent in $p$), or unchanged. A prediction is correct when its receptacle or absence equals the state in $c$; within a group of identical instances, predicted and true states are matched so that swaps count as correct. In ST3, an empty answer scores zero on every metric.

\noindent\textbf{Aggregation.} {Within a reported group of sessions or pairs, trajectory errors are root mean squares over all scored poses of the sessions that did not fail, ST3 metrics are means over pairs, and all other metrics are computed from counts summed over the group; an empty map thus adds every scored instance of its session as a false negative.}

\clearpage

\section{\Sysname Details}
\label{sec:supp-reference}

This section details \sysname, the reference system of Sec.~\ref{sec:system}: semantic SLAM for CT1 (Sec.~\ref{subsec:supp-mapper}) and the cross-session matcher for CT2 (Sec.~\ref{subsec:supp-matcher}).

\noindent\textbf{Overview.} \Sysname solves the two conventional tasks with two parts that run one after the other. Semantic SLAM turns the RGB-D stream of a session $i$ into a camera trajectory $\mathcal{T}_i$ and a session map $\mathcal{S}_i$ of object instances (CT1). The cross-session matcher takes the maps of two sessions $i$ and $j$ and returns which of their instances are the same object, $\mathcal{C}_{ij}$, and what changed between the sessions, $\Delta\mathcal{S}_{ij}$ (CT2). The session map connects the two parts: semantic SLAM builds it frame by frame, and the cross-session matcher reads it together with the stored frames, camera poses and per-frame instance masks. Neither part uses the history or the events of the place.

The semantic SLAM part builds on two lines of work. Open-vocabulary object mapping, as in ConceptGraphs~\cite{conceptgraphs}, fuses per-frame segments into 3D instances by geometric and semantic similarity, but takes the camera poses as given. Keyframe-based SLAM, as in ORB-SLAM3~\cite{orbslam3}, estimates the poses through tracking, local mapping and loop closure, but over a map of points. \Sysname combines the two. It keeps the instance-level fusion of the former and runs it inside the architecture of the latter, with the instance as the unit of the map. Every instance owns 3D landmarks, the landmarks constrain the camera, and after each optimization an instance moves rigidly with its landmarks.

The cross-session matcher compares two such maps. The maps do not differ only where objects changed. Each carries the drift of its own trajectory, observes many objects only in part, and may split an object into fragments or miss it. The cross-session matcher therefore decides the easy cases first, in the three modules of Fig.~\ref{fig:system}. Map alignment registers the two maps as a whole. Object association matches the instances that still occupy the same position, and then the remaining instances by appearance unless the depth frames show that one of them did not move. Scene delta estimation finally estimates the motion of every matched pair, keeping a motion only if it overlaps the two instances clearly better than no motion. Identity is thus decided by appearance, and whether and how an instance moved by geometry. Since the cross-session matcher runs after both sessions are mapped, it goes back to the stored frames for more detailed descriptors and denser clouds than the map holds. The matched pairs form $\mathcal{C}_{ij}$, and the moved, removed and added instances form $\Delta\mathcal{S}_{ij}$.

\noindent\textbf{Map representation.} A session map is the output of semantic SLAM and the input of the cross-session matcher. It holds instances, background points and keyframes. An instance stores (i) a pose in $SE(3)$, initialized at the median of its landmarks; (ii) a point cloud kept as $2.5\,\mathrm{cm}$ voxels, each holding the mean of the points that fell into it and the number of frames that observed it; (iii) a \emph{shape}, the part of this cloud that is read as the object; (iv) class evidence, i.e.\ the detector confidences summed per class, whose maximum gives the label; (v) appearance, as a few cluster averages of its detections' descriptors in each of five channels (Sec.~\ref{subsubsec:supp-perception}); and (vi) landmarks, i.e.\ 3D points in the instance frame with a keypoint descriptor and the track of their observations. A single mask detection also lifts points of neighboring surfaces. To read the shape of an instance without this noise, semantic SLAM keeps only the voxels that were observed repeatedly or in its latest detection and trims outlying voxels along each axis. The points of these voxels are the \emph{shape points} of the instance. The 3D boxes of instances are computed on their shape points, and so is the \emph{pointwise overlap ratio} of a point set to an instance, i.e.\ the share of the points that lie close to its shape points.

Background points are landmarks outside all masks, such as those on walls and floors. Instance landmarks and background points together are the \emph{map points}.

Keyframes are the frames that semantic SLAM keeps for optimization. Each keyframe $\mathcal{K}_k$ stores its pose $\mathtt{T}_k$ and the map points it observes, and two keyframes that observe common points are covisible. The pose of every other frame is stored relative to a keyframe, so that a correction of the keyframe carries over to its frames.

\subsection{Semantic SLAM (CT1)}
\label{subsec:supp-mapper}

\begin{figure}[t]
    \centering
    \includegraphics[width=\linewidth]{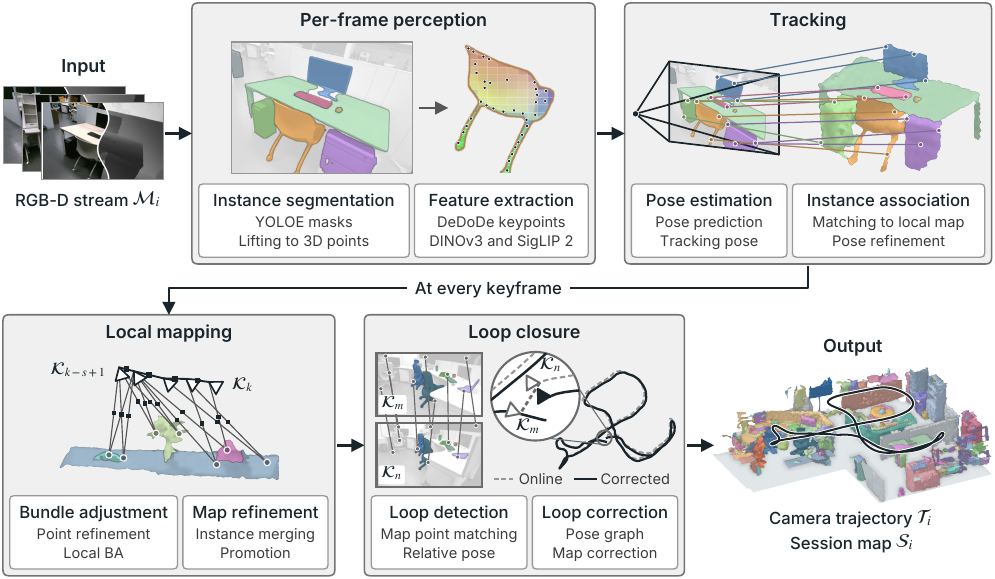}
    \caption{\textbf{Semantic SLAM in detail.} Per-frame perception and tracking run on every processed frame (top), and local mapping and loop closure on every keyframe (bottom; in a separate process in the online version), with map refinement after loop closure. $\mathcal{K}_m$ and $\mathcal{K}_n$ are the earlier and the later keyframe of a detected loop; the dashed trajectory is estimated online, and the solid one is corrected.}
    \label{fig:supp-mapper}
\end{figure}

Semantic SLAM takes the RGB-D stream of a session. Fig.~\ref{fig:supp-mapper} shows the pipeline, and Secs.~\ref{subsubsec:supp-perception}--\ref{subsubsec:supp-loopclosure} follow its modules: per-frame perception and tracking run on every processed frame, and local mapping and loop closure on every keyframe. Fig.~\ref{fig:supp-mapper-results} shows the resulting maps of two sessions. All settings are the same in both places except for the structural names that are discarded (Sec.~\ref{subsubsec:supp-perception}).

\noindent\textbf{Online and offline versions.} Semantic SLAM has two versions, which share all modules and settings and differ in which frames they process and in whether a frame waits for local mapping and loop closure. The offline version maps a recorded session. It reads the 30\,Hz reference input of the benchmark (Tab.~\ref{tab:supp-conditions}) and processes every fifth frame (6\,Hz) in order. At a keyframe, the next frame waits until both have finished.

The online version maps a stream while it arrives. A frame becomes available at its capture time, and per-frame perception and tracking do not wait for local mapping and loop closure. The latter two run in parallel on a copy of the part of the map they need, and their edits are applied to the map once they have finished. The input rate is not fixed either. Whenever this version is ready for a new frame, it takes the most recent one and skips those that arrived in between. Both versions will be released (Sec.~\ref{sec:supp-future}).

\noindent\textbf{Observation model.} All pose and map optimizations share one residual. A 3D point $\mathbf{x}$ observed at pixel $(u, v)$ with depth $z$ in a frame with pose $\mathtt{T}$ has the residual $\mathbf{r} = \pi(\mathtt{T}^{-1}\mathbf{x}) - (u, v, z)^{\top}$, where $\pi$ gives the pixel and depth of a point in the camera frame. Its standard deviations are fixed, one for $u$ and $v$ and one for $z$ that grows with the square of the depth, and a Huber loss $\rho$ acts on the whitened norm $\|\mathbf{r}\|_{\Sigma}$, with $\Sigma$ the diagonal covariance of these standard deviations. Pose-only problems are solved with GTSAM~\cite{gtsam}, and every PnP uses RANSAC~\cite{ransac}.

\subsubsection{Per-frame perception}\label{subsubsec:supp-perception}
Per-frame perception turns a frame into \emph{detections}, i.e.\ masks with their 3D points, descriptors and keypoints. Its networks run in separate processes and process the next frame while the current one passes through the modules below.

\noindent\textbf{Instance segmentation.} YOLOE~\cite{yoloe} (26x-seg) is prompted with a fixed vocabulary of 2,042 names: object categories selected on the office, generic object names from the tag list of prompt-free YOLOE, and names of structural elements such as wall, floor, ceiling, door and window. This vocabulary is released with the dataset as the default object vocabulary of the benchmark (Tab.~\ref{tab:supp-conditions}). The structural names are prompted so that they claim their own pixels, and their detections are then discarded (in the conference room, blackboard, closet, flipchart and whiteboard are kept). Small masks and masks with too little valid depth are dropped. The pixels of a kept mask are back-projected with their depth and averaged on a $2.5\,\mathrm{cm}$ grid, after removing the pixels near the mask border that lie clearly behind the mask interior, as they belong to the background.

\noindent\textbf{Feature extraction.} DeDoDe~\cite{dedode} (detector L, descriptor B) gives keypoints with descriptors, each with the depth at its pixel. Tracking matches DeDoDe keypoints between frames, and instances keep them as landmarks (Sec.~\ref{subsubsec:supp-tracking}). DINOv3~\cite{dinov3} (ViT-S+/16) gives a grid of patch features, from which each detection takes two descriptors.

Each kept mask becomes a detection with five descriptors, one per \emph{channel}. From the DINOv3 grid, D-mask is the mean of the patch features weighted by how much of each patch the mask covers, and D-bg is the same for its box without the mask. SigLIP 2~\cite{siglip2} (base, NaFlex) encodes three crops of the box: with the pixels outside the mask grayed out, unchanged, and with the mask grayed out (S-mask, S-box, S-bg). The mask channels describe the object and the bg channels its surroundings. Keypoints that lie on a mask are attached to that detection. A detection thus carries a mask, its 3D points, a class with its confidence, five descriptors and its keypoints.

\subsubsection{Tracking}\label{subsubsec:supp-tracking}
\noindent\textbf{Pose estimation.} A constant-velocity model predicts the pose of the frame from the final poses and timestamps of the previous frames, integrating the linear velocity in the world frame and the angular velocity in the camera frame separately. The keypoints of the previous frame that have a depth are projected with the predicted pose, and each is matched to a nearby keypoint with a consistent depth and a distinctive descriptor match. PnP followed by a pose-only optimization gives a first pose, and a frame with few inliers is matched again in a wider window. Matching is then repeated around the solved pose inside regions given by the projected uncertainty of each point, and the pose is solved once more. The result is the \emph{tracking pose}. A frame with too few inliers is \emph{weak}, or \emph{failed} with even fewer, and takes the recovery paths below.

Pose estimation occasionally keeps too few matches, typically in close-up views without depth. In online runs at 6\,Hz over all 180 sessions of both places, 75 of 56,825 frames were weak and 9 failed. Three fallbacks then follow in turn. (i) A failed frame is matched to the previous frame without a window, and the resulting PnP pose is accepted only if it is consistent on its own: enough inliers, depths that agree with the pose, and a well-conditioned solution. (ii) A weak or failed frame, or one whose rotation is poorly constrained (as when all matches lie on one line), is solved again together with point-to-plane residuals between its depth points and the depth surface of the previous frame. (iii) If the frame still fails, only its rotation is estimated from 2D correspondences through the essential matrix, and the predicted translation is kept.

\noindent\textbf{Instance association.} With the tracking pose, the detections of the frame are assigned to map instances, which are then used to refine the pose. The frame is compared with a part of the map only. This \emph{local map} consists of the instances of the last local mapping window (Sec.~\ref{subsubsec:supp-localmapping}), the instances opened since, and the instances whose shape points lie inside a slightly widened view frustum of the tracking pose. The window is chosen through matched points, so it cannot by itself return to a location that the camera revisits after a while. The frustum test brings back the instances of such a location.

A detection $d$ and a local-map instance $o$ are first gated by the generalized IoU~\cite{giou} of their axis-aligned 3D boxes. Their appearance score $s_{\mathrm{app}}$ is a fixed weighted sum, over the five channels, of the highest cosine between the descriptor of $d$ and the cluster averages of $o$ in that channel, with the most weight on the mask channels. The match score $s(d,o)$ adds a geometric term $\omega$ with a smaller weight. This term is a pointwise overlap measured in the image: the share of the visible shape points of $o$ (those whose depth agrees with the depth image) that project onto the mask of $d$, or, when few points are visible, the pointwise overlap ratio of the lifted points of $d$ to $o$. Pairs whose score exceeds a threshold are assigned one-to-one, greedily in descending order of $s$. The geometric term separates adjacent instances of similar appearance. A detection without an accepted candidate opens a new \emph{tentative} instance.

For object-based pose refinement, the landmarks of each associated instance are matched to the keypoints attached to its detection. A landmark is searched inside a region given by its projected covariance and matched by mutual best dual-softmax probability~\cite{loftr}. Landmarks that were not matched for a while, as on a revisit, may lie far from their predicted projection. They are searched in a wider region, and their matches are kept only if they agree on a single camera pose that stays close to the tracking pose. Landmarks not yet solved by a local bundle adjustment (local BA, Sec.~\ref{subsubsec:supp-localmapping}) are first re-estimated from their earlier observations with all poses fixed. After a PnP inlier test per instance, a second pose-only optimization over the landmark matches of all instances and the frame-to-frame matches gives the final pose of the frame; with too few landmark matches, the tracking pose is kept. Landmarks persist in the map, so this refinement ties the pose to the map rather than to the previous frame only.

Each associated detection is then folded into its instance, without any optimization. Its lifted points update the voxels, and its confidence is added to the class evidence. Each descriptor joins the most similar cluster average of its channel, or starts a new cluster if none is similar enough and the channel still has room. Matched keypoints extend the landmark tracks. Unmatched keypoints open new landmarks up to a budget that grows with the observed surface of the instance, skipping keypoints that duplicate an existing landmark. A landmark that is rarely found in the frames in which it is visible is removed.

Finally, a frame becomes a keyframe if the camera has moved enough since the last keyframe, if several frames have passed, or if the number of tracked map points (landmarks matched in the pose refinement and background points matched between frames) drops. Failed frames never become keyframes. In the online version, a new keyframe also waits while the job of the previous one is still running.

\subsubsection{Local mapping}\label{subsubsec:supp-localmapping}
Each keyframe starts a job that runs bundle adjustment, loop closure (Sec.~\ref{subsubsec:supp-loopclosure}) and map refinement in this order. In the offline version, the job edits the map directly, and the next frame starts when it has finished. In the online version, it runs in a separate process on a copy of the local map and returns its edits, which are applied to the map once it has finished.

\noindent\textbf{Bundle adjustment.} The job first matches the landmarks and background points of the local map to the keyframe once more with its final pose, and retrieves instances in view that are outside the window, so that a keyframe at a revisited location is tied to the keyframes that observed it before. A point refinement then re-solves each map point that the keyframe observes from all its keyframe observations, with the keyframe poses fixed, so that the local BA starts from positions that agree with these observations; observations that still disagree are left out of the local BA.

The local BA optimizes the poses $\mathtt{T}_k$ of the new keyframe and of a window of keyframes (the latest ones and those sharing the most points), together with the instance landmarks and background points $\mathbf{x}_j$ they observe. Further keyframes outside the window that observe these points contribute residuals with fixed poses. It minimizes
\begin{equation}
    E = \sum_{(k,j)} \rho\big(\|\mathbf{r}_{kj}\|_{\Sigma}\big) + \sum_{k} \big\|\operatorname{Log}\big(\mathtt{Z}_k^{-1}\,\mathtt{T}_{k-1}^{-1}\,\mathtt{T}_k\big)\big\|^2_{\Sigma_{\mathrm{rel}}},
\end{equation}
where $\mathbf{r}_{kj}$ is the residual of the observation of point $j$ in keyframe $k$ (see the observation model above). The second sum ties consecutive keyframes to their relative pose $\mathtt{Z}_k$ from tracking, with a covariance $\Sigma_{\mathrm{rel}}$ that grows with the number of frames between them. Inside the local BA, the depth standard deviation in $\Sigma$ is inflated, because the depth error of the sensor is a bias that grows with distance and, at full weight, turns the whole window; the relative-pose terms make up for the constraint that the depth then loses. We solve it by Levenberg--Marquardt with the Schur complement, in two rounds, discarding outlier observations in between.

Finally, each instance follows its landmarks: a rigid transform is fitted to the displacement of its solved landmarks, refitted without landmarks whose own displacement disagrees with the fit (such as a point that slid along its viewing ray), and applied to its pose and cloud unless the motion is implausibly large.

\noindent\textbf{Map refinement.} After loop closure, duplicate instances are merged. Candidate pairs are instances in the window or in view whose boxes pass the generalized IoU gate and that were never detected in the same frame. A tentative instance is first merged into a confirmed one if a weighted sum of their pointwise overlap and their DINOv3 and SigLIP 2 appearance similarities is high. A tentative instance is then promoted to a \emph{confirmed} one once it has been detected several times and was found in most of the keyframes in which it was visible. Two confirmed instances are merged only if they overlap substantially and are also similar in appearance. A merge unites the voxels, cluster averages and class evidence, and fuses landmarks that coincide in position and descriptor.

Finally, the job selects the next window, i.e.\ the keyframes that share the most points with the new keyframe. Their instances and background points form the local map of the following frames (Sec.~\ref{subsubsec:supp-tracking}).

\begin{figure}[t!]
    \centering
    \includegraphics[width=\linewidth]{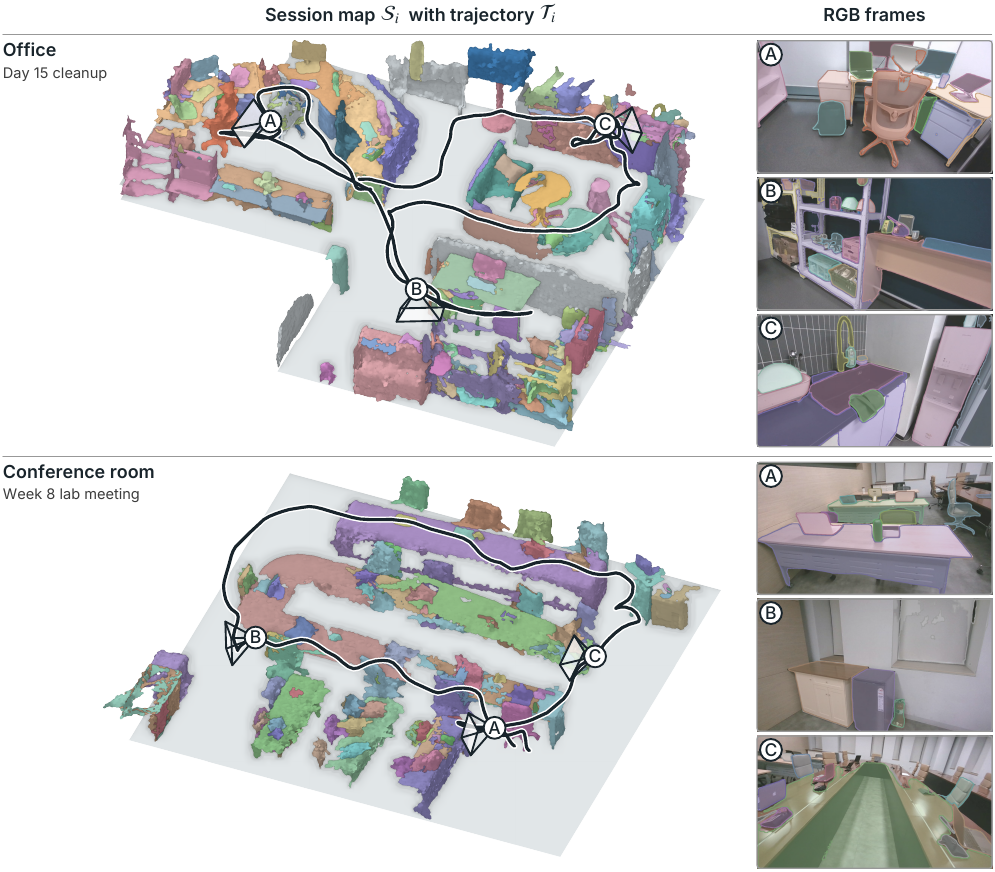}
    \caption{\textbf{Semantic SLAM results on two Seasoned Place sessions.} Each row shows the session map with one color per instance and the corrected camera trajectory, and RGB frames taken at A, B and C. Detections in the frames have the color of their instance in the map.}
    \label{fig:supp-mapper-results}
\end{figure}

\subsubsection{Loop closure}\label{subsubsec:supp-loopclosure}
\noindent\textbf{Loop detection.} Tracking chains frame-to-frame motions, so rotational drift accumulates, and the local BA only sees recent keyframes. At regular keyframes, map points that were placed well before and lie in view are matched to the keypoints of the keyframe $\mathcal{K}_n$ without a search window. PnP followed by an RGB-D pose refinement measures the pose of $\mathcal{K}_n$ relative to the earlier keyframe $\mathcal{K}_m$ that observed most of the matched points. The measurement is accepted if it has enough inliers that also agree in depth. To repair the poses after a stretch of weak or failed frames, the following keyframes are also matched directly against the keypoints of the keyframes before the stretch.

\looseness=-1
\noindent\textbf{Loop correction.} If an accepted measurement differs noticeably from the current estimate, a pose graph over the keyframes is optimized with all accepted measurements, and the keyframe corrections are propagated to the frames, instances and background points. A measurement that asks for a large correction is used only once it is confirmed, either by a tracking failure before it or by a second measurement that asks for the same correction.

\subsubsection{Output}
At the end of a session, the remaining corrections are applied. The corrected poses of all processed frames form $\mathcal{T}_i$, and the confirmed instances, each with its pose, label and point cloud, form $\mathcal{S}_i$ (Fig.~\ref{fig:supp-mapper-results}). In the mapping setting of CT1, the given trajectory replaces the estimated poses: pose estimation and loop closure are skipped, the refined pose is not used, and the local BA solves only the map points with the keyframe poses fixed, while instance association and map refinement are unchanged.

\subsection{Cross-Session Matcher (CT2)}
\label{subsec:supp-matcher}

\begin{figure}[t]
    \centering
    \includegraphics[width=\linewidth]{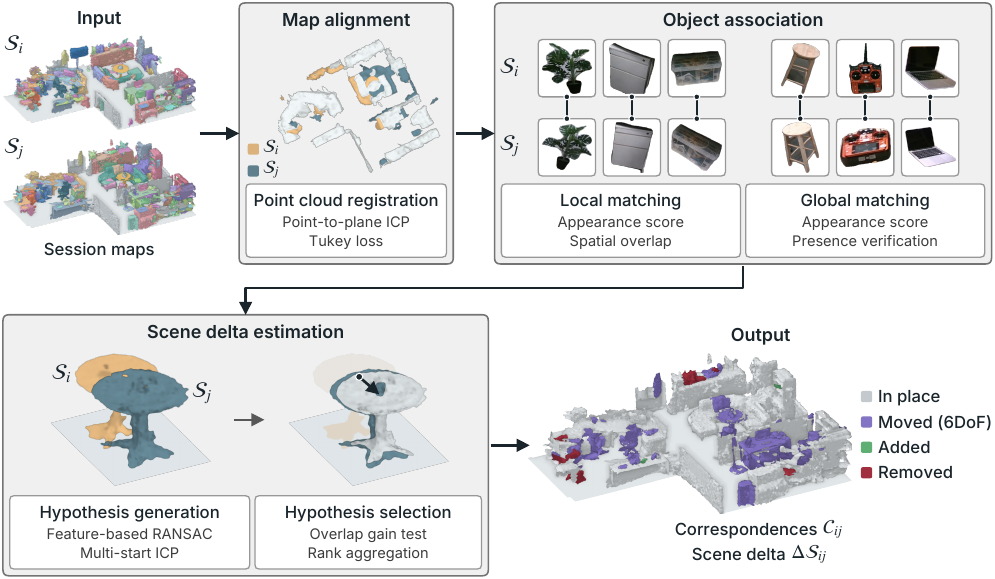}
    \caption{\textbf{Cross-session matcher in detail.} Map alignment is gray where both maps agree. Object association shows pairs from local (left) and global matching (right), and scene delta estimation the motion of a table.}
    \label{fig:supp-matcher}
\end{figure}

The cross-session matcher takes two session maps $\mathcal{S}_i$ and $\mathcal{S}_j$ built by semantic SLAM, together with the frames, camera poses and per-frame instance masks of both sessions. It outputs the alignment between the two maps, the correspondences $\mathcal{C}_{ij}$ and the scene delta $\Delta\mathcal{S}_{ij}$. Unlike semantic SLAM, which processes a session frame by frame and keeps only descriptors of small networks and $2.5\,\mathrm{cm}$ voxels, the cross-session matcher runs after both sessions are mapped. It therefore goes back to the stored frames and extracts more detailed information about every instance than the map holds. Identity is decided by appearance, while whether an instance stayed and how it moved are decided by geometry. For identity, the appearance score (Sec.~\ref{subsubsec:supp-objassoc}) combines the cluster averages that the map already holds (DINOv3 ViT-S+ and SigLIP 2, Sec.~\ref{subsubsec:supp-perception}) with new DINOv3 ViT-L descriptors of image crops. For geometry, the cross-session matcher builds a dense cloud of every instance (Secs.~\ref{subsubsec:supp-objassoc} and~\ref{subsubsec:supp-scenedelta}) and, for the motion, patch features with 3D positions (Sec.~\ref{subsubsec:supp-scenedelta}). Only confirmed instances with enough detections take part. They all start unmatched; local matching first pairs the instances at the same position, and global matching works only on the instances that are still unmatched (Sec.~\ref{subsubsec:supp-objassoc}). Fig.~\ref{fig:supp-matcher} shows the pipeline on one office session pair, and Secs.~\ref{subsubsec:supp-alignment}--\ref{subsubsec:supp-scenedelta} follow its modules. Fig.~\ref{fig:supp-matcher-results} shows the output on three further session pairs.

\noindent\textbf{Per-session preparation.} Three items are computed once for every instance of a session, from its detections in the stored frames. They describe the whole instance per view, its parts with their 3D positions, and its surface. The views of (i) and (ii) are the detections of the instance with the largest masks. Choosing views spread over the viewing directions instead gave the same matching F1 in development, since within one session an instance is seen from a narrow range of directions.

(i) \emph{Crop descriptors} describe what the instance looks like and enter the appearance score (Sec.~\ref{subsubsec:supp-objassoc}). For each of several views, we take a box crop (the enlarged box, padded to a square) and a mask crop (the same crop with the pixels outside the mask set to gray). Both are encoded by DINOv3 ViT-L~\cite{dinov3}, and the descriptor of a crop is the mean of its patch tokens weighted by the mask area.

(ii) \emph{Patch features} describe the parts of the instance and where they are, and are used to estimate its motion (Sec.~\ref{subsubsec:supp-scenedelta}). Further views are encoded by the same network at a higher resolution. A patch is kept if it lies mostly on the mask with a valid depth, and it is placed in the session frame with the depth and the stored camera pose. Features are reduced by a fixed PCA basis. Unlike a crop descriptor, which summarizes a view in one vector, the patch features of an instance form a 3D point set with a feature per point, so that two instances can be put in correspondence part by part.

(iii) The \emph{all-view cloud} describes the surface of the instance and is used for overlaps (Secs.~\ref{subsubsec:supp-objassoc} and~\ref{subsubsec:supp-scenedelta}) and for presence verification (Sec.~\ref{subsubsec:supp-objassoc}). It is a denser version of the map's instance cloud, rebuilt from the frames, since the cross-session matcher measures overlaps at a finer scale than the $2.5\,\mathrm{cm}$ voxels of the map. The mask pixels of all detections of the instance are lifted with the depth and averaged on a $5\,\mathrm{mm}$ grid; for an instance with several detections, only the cells seen in more than one detection are kept.

\subsubsection{Map alignment}\label{subsubsec:supp-alignment}
Each map carries the drift of its own trajectory. We merge the instance clouds of each map, downsample them and register the two point clouds by point-to-plane ICP~\cite{icp} from the identity, with decreasing correspondence distances. Each point of $\mathcal{S}_i$ is paired with its nearest point of $\mathcal{S}_j$, and its residual is the distance to the plane through that point, whose normal is estimated from the neighboring points of $\mathcal{S}_j$. The ICP minimizes a Tukey loss of the point-to-plane distance whose scale follows the correspondence distance, so a pair far from the other surface has zero weight. Points of a moved instance therefore get little or no weight, unless another surface now lies at their old position. We denote the estimated alignment by $\mathtt{T}_{ji}$. A residual misalignment of a few centimeters remains because the two trajectories drift independently, and it bounds the smallest motion the cross-session matcher can report.

\subsubsection{Object association}\label{subsubsec:supp-objassoc}
Instances of the two maps are matched in two stages, local and global matching, which share one \emph{appearance score}. For an instance $a$ of $\mathcal{S}_i$ and an instance $b$ of $\mathcal{S}_j$, the score $s(a,b)$ is a fixed weighted mean of two parts. The map part is built like $s_{\mathrm{app}}$ of instance association (Sec.~\ref{subsubsec:supp-tracking}) from the highest cosines between the cluster averages of the two instances in the mask channels and the SigLIP 2 box channel (Sec.~\ref{subsubsec:supp-perception}). The crop part is the highest cosine between any crop descriptor of $a$ and any crop descriptor of $b$, averaged over mask crops and box crops. The score is 1 for identical descriptors and has no position term, so that position only enters through the two matching stages below.

\noindent\textbf{Local matching.} After alignment, the candidate pairs are those whose instance clouds in the two maps occupy the same or adjacent cells of a coarse grid; we say that such instances \emph{touch}. Their overlap $\omega$ is the share of points of one all-view cloud close to the other, averaged over the two directions. A pair is eligible if its appearance score, raised by a bonus that grows with $\omega$, exceeds a threshold, so that a pair occupying the same position needs less appearance evidence. Among eligible pairs, we take the one-to-one assignment that maximizes the summed margin~\cite{hungarian}. These pairs are fixed, and their instances leave the pool of unmatched instances. They may still have moved slightly, which is estimated for every pair in Sec.~\ref{subsubsec:supp-scenedelta}.

\noindent\textbf{Global matching.} The instances left by local matching are matched over the whole map. For each remaining instance $a$ of $\mathcal{S}_i$, the candidates are its few highest-scoring remaining instances $b$ of $\mathcal{S}_j$. A candidate pair whose instances do not touch is discarded if $a$ is observed still in place in session $j$, or if $b$ is observed already in place in session $i$, since an instance that did not move cannot be the same object as an instance at another position. A one-to-one assignment then maximizes the summed score, and pairs whose score is below a threshold stay unmatched.

Whether an instance is observed in place in the other session is decided by \emph{presence verification}. A random sample of points of its all-view cloud is aligned with $\mathtt{T}_{ji}$ and projected into the depth frames processed in that session. In one frame, a point at depth $z$ sees \emph{surface} if the measured depth at its pixel, or at a nearby pixel, agrees with $z$ within a tolerance that widens with distance, as the depth error does; the neighbors absorb small misalignments at object borders. The point sees \emph{empty} if the measured depth at its pixel is clearly farther than $z$, and is otherwise unknown (occluded, outside the image or without depth). A point is \emph{present} if it sees surface repeatedly and at least as often as empty, and \emph{absent} if it sees empty repeatedly and more often than surface. The instance is judged in place if three conditions hold: enough of its points are present or absent, so that its position was observed; most of these are present; and no different-looking instance of the other map has taken its position by receiving most of the surface hits.

\subsubsection{Scene delta estimation}\label{subsubsec:supp-scenedelta}
\noindent\textbf{Hypothesis generation.} For every pair matched in object association, the cross-session matcher estimates the rigid motion $\mathtt{D}$ that takes the aligned instance $a$ onto $b$, i.e.\ $x_j=\mathtt{D}\,\mathtt{T}_{ji}\,x_i$ for its points. Hypotheses are generated in two pools: an upright pool (rotation about the vertical axis and translation) and a free pool (any rotation and translation). Each pool holds (i) no motion; (ii) hypotheses from RANSAC~\cite{ransac} on 3D correspondences between mutually nearest patch features; (iii) hypotheses from an appearance-aware ICP on the patches, started at several yaw angles with the medians of the two patch sets aligned; and (iv) hypotheses from a geometric ICP on samples of the two all-view clouds, started at the same yaw angles. With $\mathbf{p}_m$ and $\mathbf{f}_m$ the aligned positions and unit features of the patches of $a$, and $\mathbf{q}_n$ and $\mathbf{g}_n$ those of $b$, the appearance-aware ICP minimizes
\begin{equation}
    E(\mathtt{D}) = \sum_m \min_n \Big( \tfrac{1}{\sigma^2}\,\big\|\mathtt{D}\,\mathbf{p}_m-\mathbf{q}_n\big\|^2 + \big\|\mathbf{f}_m-\mathbf{g}_n\big\|^2 \Big)
\end{equation}
over the motion $\mathtt{D}$, alternating between choosing the partner $n$ of every patch $m$ and fitting $\mathtt{D}$ to these pairs, with $\sigma$ decreasing in turn; distant pairs are left out of the fit. Since $\|\mathbf{f}_m-\mathbf{g}_n\|^2=2-2\cos(\mathbf{f}_m,\mathbf{g}_n)$ for unit features, a patch prefers a partner that looks alike over one that is merely close. Every hypothesis, including no motion, is then refined by a short ICP between the all-view clouds. Refining no motion absorbs the residual misalignment of instances in place.

\begin{figure}[t!]
    \centering
    \includegraphics[width=\linewidth]{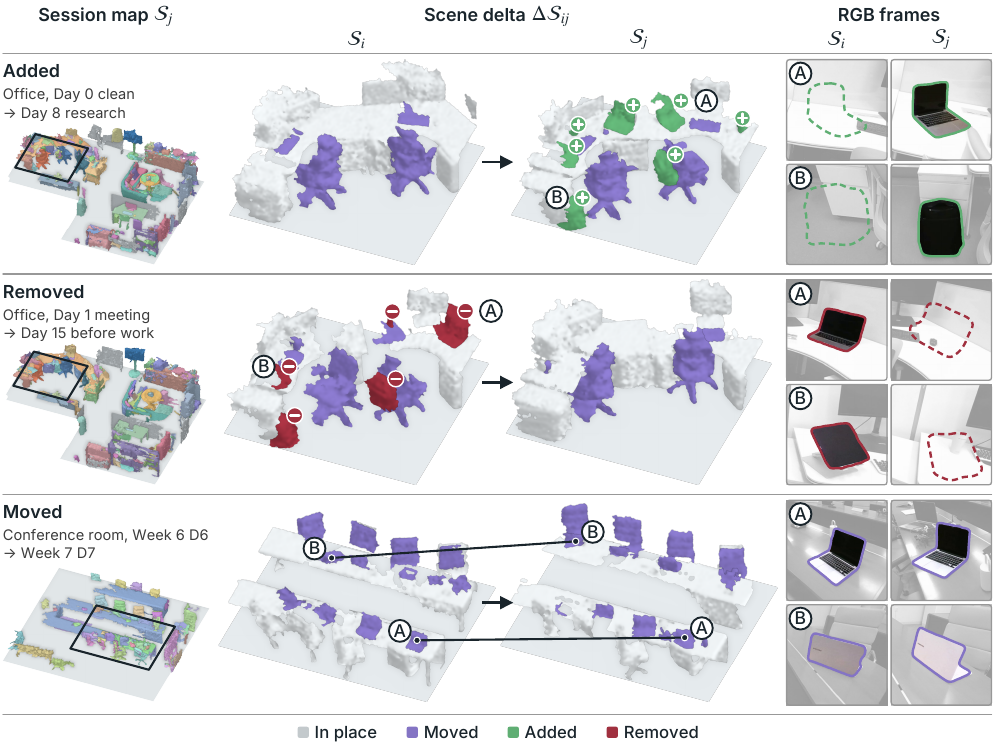}
    \caption{\textbf{Output of the cross-session matcher on three session pairs of Seasoned Place.} Each row shows the map of session $j$ with one color per instance, its framed region in the aligned maps of both sessions, and RGB frames of two objects (A, B). The signs $+$ and $-$ mark added and removed objects, lines link moved objects between the sessions, and dashed outlines mark the place of an absent object.}
    \label{fig:supp-matcher-results}
\end{figure}

\noindent\textbf{Hypothesis selection.} Each refined hypothesis is described by three cues: the \emph{overlap}, the share of points close to the other cloud; the \emph{appearance agreement}, the mean cosine between each patch and the nearest patch of the other instance (zero if there is none nearby); and the \emph{free-space violation}, the share of moved points that the depth frames of the other session observe as absent. All three are averaged over the two directions. Taking the best-overlapping hypothesis directly would report a motion for many instances in place, since sliding a partially observed piece of furniture along itself slightly increases its overlap. We therefore first test whether the pair moved at all. Let the gain $g$ be the highest overlap among the moving hypotheses minus the overlap of no motion. If $g$ does not exceed a threshold $\tau_g$, the pair did not move, and the refined no-motion hypothesis is kept. Otherwise, the moving hypotheses are ranked by each cue separately (higher overlap, higher appearance agreement and lower violation rank higher), and we select the one with the highest sum of its three ranks, which combines cues of different units without weights. The free pool is treated in the same way with its own gain threshold, after discarding hypotheses with a high violation. Its choice replaces the upright one only if its overlap is clearly higher, because a free rotation can otherwise tilt a partially observed instance to gain overlap.

The thresholds of the selection are defined as percentiles on tuning pairs rather than tuned for accuracy; for example, $\tau_g$ is the 97th percentile of the gain of correctly matched instances that are in place according to the ground truth. All thresholds of the cross-session matcher were set on 21 pairs among seven office sessions that are not part of the CT set, and are used unchanged in the conference room.

\subsubsection{Output}
The matched pairs form $\mathcal{C}_{ij}$. For each pair, the selected $\mathtt{D}$ gives the pose change, and a pair whose pose change exceeds a movement threshold is reported as moved. Unmatched instances of $\mathcal{S}_i$ are reported as removed and those of $\mathcal{S}_j$ as added. These labels describe map instances: an unmatched instance is often a fragment of an object or an object that the other map missed, so no further test is applied. The cross-session matcher does not report state changes. Fig.~\ref{fig:supp-matcher-results} shows the output on three session pairs.

\clearpage

\section{Implementation Details}
\label{sec:supp-impl}

This section describes how every method in Sec.~\ref{sec:experiments} and Sec.~\ref{sec:supp_additional} was run, for the conventional tasks in Sec.~\ref{sec:supp-impl-ct} and for the seasoned tasks in Sec.~\ref{sec:supp-impl-st}. Tab.~\ref{tab:supp-methods} lists the methods with their inputs, main components, and outputs, and Tab.~\ref{tab:supp-changes} lists every change from their public configurations. Every method receives the inputs of Sec.~\ref{sec:supp-rules} and runs from its public code and checkpoints. {Its outputs are only converted to the formats of Secs.~\ref{sec:supp-ct} and~\ref{sec:supp-st}, as given in Tab.~\ref{tab:supp-methods}; the conversion changes no decision of the method.} {Online runs use 8 CPU cores (16 threads) of an AMD Ryzen Threadripper 3960X and one NVIDIA RTX A5000 GPU, which each baseline shares with the ORB-SLAM3 run alongside it.} The learned methods of the seasoned tasks (STOT and PredictiveGraphs) are run with three seeds and their results averaged; every other result comes from a single run. All results follow the protocol of Sec.~\ref{sec:supp-benchmark} and declare their input conditions in the terms of Tab.~\ref{tab:supp-conditions}.

\begin{table}[!tp]
    \centering
    \footnotesize
    \caption{\textbf{Evaluated methods.} Methods of each task, the results that report them, their inputs, their main components, including the object vocabulary (Tab.~\ref{tab:supp-conditions}), and their outputs. For CT2, the output names the row of Tab.~\ref{tab:supp-output} that applies.}
    \label{tab:supp-methods}
    \setlength{\tabcolsep}{4pt}
    \begin{adjustbox}{max totalheight=0.9\textheight,center}
    \begin{tabularx}{\linewidth}{@{}>{\raggedright\arraybackslash}p{2.8cm} >{\raggedright\arraybackslash}p{1.45cm} >{\raggedright\arraybackslash}p{3.9cm} >{\raggedright\arraybackslash}X >{\raggedright\arraybackslash}p{2.9cm}@{}}
        \toprule
        Method & Results & Input & Components & Output \\
        \midrule
        \multicolumn{5}{@{}l}{\textit{CT1: mapping}} \\
        \addlinespace[2pt]
        ConceptGraphs~\cite{conceptgraphs} & Tab.~\ref{tab:ct1} & RGB-D, provided trajectory & RAM~\cite{ram} tags of each frame, Grounding DINO~\cite{groundingdino}, SAM~\cite{sam}, CLIP~\cite{clip}; online: YOLO-World with the 200 class names of its real-time version, SAM, CLIP & Object point clouds \\
        \addlinespace[2pt]
        Glasses~\cite{glasses} & Tabs.~\ref{tab:ct1}, \ref{tab:ct2} & RGB-D, provided trajectory & YOLO-World~\cite{yoloworld} with its 199 public object names, MobileSAM~\cite{mobilesam}, CLIP & Object point clouds; CT2: shapes per session \\
        \addlinespace[2pt]
        OVO~\cite{ovo} & Tab.~\ref{tab:ct1} & RGB-D, provided trajectory & SAM~2~\cite{sam2} automatic masks, SigLIP~\cite{siglip}; no vocabulary & Object point clouds \\
        \addlinespace[2pt]
        Khronos~\cite{khronos} & Tabs.~\ref{tab:ct1}, \ref{tab:ct2} & RGB-D, provided trajectory & FastSAM~\cite{fastsam}, CLIP; no vocabulary & {Object meshes sampled at up to 1.25\,cm spacing; CT2: shapes per session} \\
        \addlinespace[2pt]
        REACT~\cite{react} & Tabs.~\ref{tab:ct1}, \ref{tab:ct2} & RGB-D, provided trajectory & Hydra~\cite{hydra}, YOLO11 with COCO chair, couch, and dining table, appearance embedding & {Object meshes sampled at up to 1.25\,cm spacing; CT2: translation only} \\
        \addlinespace[2pt]
        EmbodiedSAM~\cite{embodiedsam} & Sec.~\ref{sec:supp_additional} & RGB-D, provided trajectory & Class-agnostic model with FastSAM; no vocabulary & Object point clouds \\
        \addlinespace[2pt]
        OVI-MAP~\cite{ovimap} & Sec.~\ref{sec:supp_additional} & RGB-D, provided trajectory & CropFormer~\cite{cropformer} entity masks, SigLIP; no vocabulary & Object point clouds \\
        \addlinespace[2pt]
        HOV-SG~\cite{hovsg} & Sec.~\ref{sec:supp_additional} & RGB-D, provided trajectory & SAM masks merged in 3D; no vocabulary & Object point clouds \\
        \addlinespace[2pt]
        Boxer~\cite{boxer} & Sec.~\ref{sec:supp_additional} & RGB-D, provided trajectory & OWLv2~\cite{owlv2} with its 1,220 public object names, BoxerNet, 3D box tracker & Object boxes filled at 4\,cm spacing \\
        \addlinespace[2pt]
        Ours & Tabs.~\ref{tab:ct1}--\ref{tab:st1} & RGB-D & {Sec.~\ref{sec:supp-reference}; default object vocabulary} & Trajectory, object point clouds \\
        \midrule
        \multicolumn{5}{@{}l}{\textit{CT1: trajectory}} \\
        \addlinespace[2pt]
        ORB-SLAM3~\cite{orbslam3} & Tab.~\ref{tab:ct1} & RGB-D (30\,Hz) & Public RGB-D configuration & Provided trajectory \\
        \addlinespace[2pt]
        ORB-SLAM3 & Sec.~\ref{sec:supp_additional} & RGB-D (30\,Hz), IMU & Public RGB-D-inertial configuration & Trajectory \\
        \addlinespace[2pt]
        DROID-SLAM~\cite{droidslam} & Sec.~\ref{sec:supp_additional} & RGB-D (30\,Hz) & Public model & Trajectory \\
        \addlinespace[2pt]
        OpenVINS~\cite{openvins}, VINS-Mono~\cite{vinsmono} & Sec.~\ref{sec:supp_additional} & Color (30\,Hz), IMU & Public D455 and EuRoC configurations & Trajectory \\
        \addlinespace[2pt]
        FAST-LIO2~\cite{fastlio2}, Voxel-SLAM~\cite{voxelslam} & Sec.~\ref{sec:supp_additional} & LiDAR (10\,Hz), its IMU & Public configurations & Trajectory \\
        \midrule
        \multicolumn{5}{@{}l}{\textit{CT2}} \\
        \addlinespace[2pt]
        SceneDiff~\cite{scenediff} & Tab.~\ref{tab:ct2} & RGB-D pair, ORB-SLAM3 trajectory & SAM, DINOv3~\cite{dinov3} & Changed objects only \\
        \addlinespace[2pt]
        Living Scenes~\cite{livingscenes} & Tab.~\ref{tab:ct2} & Maps of \sysname & Its shape prior and registration & Rigid pose change \\
        \addlinespace[2pt]
        HiPer~\cite{hiper} (association) & Sec.~\ref{sec:supp_additional} & Maps of \sysname & DINOv2~\cite{dinov2} appearance, centroid distance & Translation only \\
        \addlinespace[2pt]
        LT-Mem~\cite{ltmem} & Sec.~\ref{sec:supp_additional} & Maps of \sysname & SAM~3~\cite{sam3} features, Qwen2.5-3B~\cite{qwen25} & Translation only \\
        \addlinespace[2pt]
        Ours & Tab.~\ref{tab:ct2} & Maps of \sysname & Sec.~\ref{sec:supp-reference} & Rigid pose change \\
        \midrule
        \multicolumn{5}{@{}l}{\textit{ST1}} \\
        \addlinespace[2pt]
        Base, +time, +time+events & Tab.~\ref{tab:st1} & History, maps of \sysname & Change statistics of same-label objects & $\mathcal{S}_c$ \\
        \addlinespace[2pt]
        PredictiveGraphs~\cite{predictivegraphs} & Sec.~\ref{sec:supp_additional} & History; maps of \sysname or its own maps & Perpetua~\cite{perpetua} filters, CLIP, SAM~3 for its own maps & $\mathcal{S}_c$; ST2: receptacles \\
        \addlinespace[2pt]
        HiPer & Sec.~\ref{sec:supp_additional} & History, maps of \sysname & Persistence filter, survival prior & $\mathcal{S}_c$ \\
        \addlinespace[2pt]
        LT-Mem & Sec.~\ref{sec:supp_additional} & History; maps of \sysname or its own maps & Memory update, Qwen2.5-3B, SAM~3 for its own maps & $\mathcal{S}_c$ \\
        \midrule
        \multicolumn{5}{@{}l}{\textit{ST2 and ST3}} \\
        \addlinespace[2pt]
        STOT~\cite{proactive} & Tab.~\ref{tab:st2} & History, partial map & Graph network trained for each pair & Receptacles \\
        \addlinespace[2pt]
        LLM & Tabs.~\ref{tab:st2}, \ref{tab:st3} & History and partial or full map as text & GPT-6.1 Sol~\cite{gpt} & Receptacles; event types \\
        \addlinespace[2pt]
        Random, Majority, Time-slot Majority, Markov & Tab.~\ref{tab:st3} & Event types of the history & Counts over the gaps of the history & Event types \\
        \bottomrule
    \end{tabularx}
    \end{adjustbox}
\end{table}

\begin{table}[!tp]
    \centering
    \footnotesize
    \caption{\textbf{Changes from public configurations.} Settings that differ from the public configuration of each method, besides the camera parameters, image size, and depth units of the input. Values are for the 30\,Hz input, followed after a slash by those for ScanNet++ at 60\,fps where they differ; online runs use the same values. Rate: frame counts scaled to the input rate (Sec.~\ref{sec:supp-rules}).}
    \label{tab:supp-changes}
    \setlength{\tabcolsep}{4pt}
    \setlength{\aboverulesep}{0.25ex}\setlength{\belowrulesep}{0.35ex}
    \begin{adjustbox}{max totalheight=0.88\textheight,center}
    \begin{tabularx}{\linewidth}{@{}>{\raggedright\arraybackslash}p{2.3cm} >{\raggedright\arraybackslash}X >{\raggedright\arraybackslash}p{2.4cm} >{\raggedright\arraybackslash}p{2.7cm} >{\raggedright\arraybackslash}p{3.1cm}@{}}
        \toprule
        Method & Setting & Public & Ours & Reason \\
        \midrule
        ConceptGraphs & Frame stride & 5 (of 30\,Hz) & 5 / 10 & Rate \\
        & Frame stride of the real-time version (online) & 10 & 10 (Replica 5) / 10 & Replica, ScanNet++: offline stride \\
        & Captioning and scene-graph stages & Run & Not run & Not object-related \\
        \addlinespace[10pt]
        Glasses & Input frames & Up to 5\,Hz (ROS node) & Every 6th / 12th & Public rate \\
        & LLM stationarity prior & On & Off & Paid API \\
        & Fewer masks than boxes; degenerate 3D boxes & Error & Detections dropped; IoU 0 & Bug fixes \\
        \addlinespace[10pt]
        OVO & \texttt{map\_every}; \texttt{segment\_every} & 5; 10 (30\,Hz) & 5; 10 / 10; 20 & Rate \\
        \addlinespace[10pt]
        Khronos & Minimum observations; change-detection interval; buffer size (frames) & 15; 300; 300 (20\,Hz) & 11; 225; 225 / 15; 300; 300 & Rate \\
        & ROS~2 port: processing at shutdown, mask index & Missing, wrong & Fixed & Bug fixes \\
        \addlinespace[10pt]
        REACT & Minimum valid views & 3 & 18 / 36 & Rate \\
        & Trajectory & Its SLAM & Provided & Input condition \\
        & YOLO weights & TensorRT & PyTorch & Availability \\
        & Minimum mesh height (Replica, ScanNet++) & 0\,m & None & Floors below $z=0$ \\
        & Mask letterbox, voxel overflow, merged node ids & Faulty & Fixed & Bug fixes \\
        \addlinespace[10pt]
        OVI-MAP & Temporary geometry of a previous run & Used & Not used & Single run per session \\
        & Type of segment ids & uint8 & uint16 & Bug fix (overflow) \\
        & Entity masks (online) & Precomputed & For each processed frame & Online execution \\
        \addlinespace[10pt]
        HOV-SG & Stages; CLIP features & All; computed & Feature map; skipped & Objects only \\
        & Voxel size before clustering & Ignored & 1\,cm & Bug fix \\
        & Frames without masks; feature shapes & Faulty & Handled & Bug fixes \\
        \addlinespace[10pt]
        SceneDiff & Depth and poses & $\pi^3$~\cite{pi3} & Sensor, ORB-SLAM3 & Common input \\
        & Views per session & All, 1\,s apart & At most 8, 1\,s apart & GPU memory \\
        \addlinespace[10pt]
        Living Scenes & Objects with fewer than 1,024 points & Dropped & Resampled & Small objects \\
        & Class filter of its evaluation & 7 classes & None & Needs GT labels \\
        \addlinespace[10pt]
        HiPer & Segmentation & Oracle masks & \Sysname & No ground truth \\
        & Frame stride & 5 (3RScan) & Frames with masks & Public rate unknown \\
        & Persistence filter (CT2) & Run & Not run & Needs a history \\
        \addlinespace[10pt]
        LT-Mem & Re-identification candidates & Same label & Same class & Our labels \\
        & Trajectory of its own maps & MASt3R-SLAM & Provided & Sec.~\ref{sec:supp-st} \\
        \addlinespace[10pt]
        STOT & Node flags; 7-day time period & None & 2 flags; added & Partial map; weeks \\
        \addlinespace[10pt]
        OpenVINS & Initialization & Static & Dynamic & Start of the capture \\
        \addlinespace[10pt]
        LiDAR methods & Minimum range (FAST-LIO2, Voxel-SLAM) & Default & 0.4\,m & Sensor setup \\
        \addlinespace[10pt]
        Voxel-SLAM & Accelerometer scale & 1 & 1.027 & IMU calibration \\
        \addlinespace[10pt]
        \Sysname & Minimum object support (Replica, ScanNet++) & 5 & 20 & Held-out scenes \\
        & Feature input height (ScanNet++) & 360 & 480 & 4:3 images \\
        \bottomrule
    \end{tabularx}
    \end{adjustbox}
\end{table}

\subsection{Conventional Tasks}
\label{sec:supp-impl-ct}

\noindent\textbf{Provided trajectory.} ORB-SLAM3~\cite{orbslam3} runs in RGB-D mode with its public configuration and the camera parameters of the capture, once per capture on all frames (30\,Hz). {Its poses at all frames are released (Sec.~\ref{sec:supp-rules}) and given offline to the methods that take an estimated trajectory; frames of a second map that is never merged with the first have no pose. Online, these methods receive the first-map poses of an ORB-SLAM3 run alongside them as the poses are computed.} With ground-truth trajectories, the same methods receive the ground-truth poses of the input frames. 

\noindent\textbf{ConceptGraphs.} We run the detection variant of ConceptGraphs~\cite{conceptgraphs}. RAM~\cite{ram} tags each frame, Grounding DINO~\cite{groundingdino} detects the tagged classes with box and text thresholds of 0.2, SAM~\cite{sam} segments the boxes, and CLIP~\cite{clip} describes the crops. The tags form an open vocabulary that grows over the frames, extended by wall, floor, and ceiling as in its configuration. Its public configuration processes every fifth frame of a 30\,Hz sequence, the rate of our input, so this interval and its frame counts are kept. The captioning and scene-graph stages are not run, as they do not change the objects, and its objects are the point clouds of its final map. {Online, we run the real-time version of its code, which detects objects with YOLO-World~\cite{yoloworld} and SAM.}

\noindent\textbf{OVO.} OVO~\cite{ovo} segments keyframes with automatic SAM~2~\cite{sam2} masks and describes the segments with SigLIP~\cite{siglip} features; it uses no vocabulary. We run its mapping on the provided trajectory instead of its own tracker. Its public configuration maps every fifth and segments every tenth frame of a 30\,Hz sequence, the rate of our input, so these intervals and its keyframe queue delay are kept.

\noindent\textbf{Khronos.} Khronos~\cite{khronos} runs its public open-set configuration: FastSAM~\cite{fastsam} segments each frame, CLIP describes the segments, and segments close to the prompts ``structure'', ``wall'', and ``floor'' form the background; it uses no object vocabulary. Its configuration assumes 20\,Hz input and skips frames within 0.04\,s of the last accepted one, so it accepts our input at about 15\,Hz; its frame counts (minimum observations, change-detection interval, and buffer size) are scaled by 15/20, while thresholds on the overlap between consecutive frames are kept. Offline, each frame is sent after the previous one is integrated, so no frame is dropped. For CT2, Khronos compares its maps of the two sessions, built with the ORB-SLAM3 trajectory: an object present at the end of both is matched, and since each object keeps a single shape, a matched object has no pose change (Tab.~\ref{tab:supp-output}).

\noindent\textbf{REACT.} REACT~\cite{react} builds a 3D scene graph with Hydra~\cite{hydra} on the provided trajectory, from YOLO11 instance masks in its public label space of chairs, couches, and dining tables. Its configuration assumes about 5\,Hz and processes every frame it receives, so its minimum number of valid views is scaled by six (3 to 18); offline, each frame is sent after the previous one is processed. For CT2, it clusters the objects of the two sessions within each class by its public appearance embedding and pairs them by their horizontal distance; each pair reports the translation between the centers of its nodes.

\noindent\textbf{Glasses.} Glasses~\cite{glasses} detects objects with YOLO-World~\cite{yoloworld} and the 199 object names released with its code (196 without wall, floor, and ceiling), segments them with MobileSAM~\cite{mobilesam}, and describes them with CLIP. Its LLM prior on whether an object is stationary is disabled, as it requires a paid API. Its public ROS node accepts at most 5 frames per second, so it receives every sixth input frame and its frame counts are kept. For CT2, it maps the two sessions in sequence; an object of the first session that it associates with an observation in the second is matched, and its shapes in the two sessions give the translation (Tab.~\ref{tab:supp-output}).

\noindent\textbf{EmbodiedSAM.} EmbodiedSAM~\cite{embodiedsam} runs its public class-agnostic online model, which lifts FastSAM masks to 3D and merges them across frames, with its public streaming code. The model was trained on frames sampled at 0.75\,Hz, so it receives every 40th input frame, the interval of its public configuration. The streaming code resets the memory of the model at every call; resetting it once per session gives nearly the same results. Its thresholds and its limit of 200 instances keep their public values.

\noindent\textbf{OVI-MAP.} OVI-MAP~\cite{ovimap} builds instances from CropFormer~\cite{cropformer} entity masks with its public Replica configuration and describes them with SigLIP features. Its configuration processes every tenth frame of a 30\,Hz sequence (3\,Hz), the rate of our input, so this interval is kept. Following its evaluation, only instances with features from at least two views are kept. We store segment ids in 16 instead of 8 bits, which overflow beyond 255 segments, and run without its option that reuses the geometry of a previous run. {Online, the entity masks are computed for each processed frame within the stream.}

\noindent\textbf{HOV-SG.} HOV-SG~\cite{hovsg} is run up to its feature map: SAM masks of the selected frames are lifted to 3D and merged across frames, and the merged masks are its objects. The floor, room, and object graph stages and the CLIP features for language queries are not computed; skipping them leaves the geometry unchanged. Its configuration processes every tenth frame of a 30\,Hz sequence, the rate of our input, so this interval is kept. We apply the voxel size that its merging function receives but ignores (1\,cm), and skip frames without masks. {It is not run online, since it builds its feature map only after all selected frames are collected.}

\noindent\textbf{Boxer.} Boxer~\cite{boxer} runs its public model and 3D box tracker on OWLv2~\cite{owlv2} detections of the 1,220 object names in its public label set, with the depth and the provided trajectory. Its public configuration processes every frame, and its thresholds are kept. Each output box is converted to an object by filling it with points on a 4\,cm grid, so that the object covers the observed voxels inside the box (Sec.~\ref{sec:supp-scoring}).

\noindent\textbf{SceneDiff.} SceneDiff~\cite{scenediff} compares the two RGB-D sequences of a pair with SAM masks and DINOv3~\cite{dinov3} features. Its public pipeline predicts depth and camera poses with $\pi^3$~\cite{pi3}; we give it the sensor depth and the ORB-SLAM3 trajectory instead, the inputs of every other method. It uses views at least 1\,s apart, at most eight per session to fit the GPU memory. It reports changed objects only (Tab.~\ref{tab:supp-output}), so its motion accuracy is not applicable.

\noindent\textbf{Living Scenes.} Living Scenes~\cite{livingscenes} matches and registers the objects of two maps with its released shape model, and takes the maps of \sysname. Each object is encoded from 1,024 points; objects with fewer points, which its code drops, are resampled with replacement. Objects are matched greedily one to one by the similarity of their invariant shape codes, without a threshold, and the registration of each match gives its rigid pose change. The class filter of its public evaluation, which reads ground-truth labels, is not applied.

\noindent\textbf{HiPer (CT2).} HiPer~\cite{hiper} associates the tracks of a new session with the objects of its map; in CT2, only this association step is run, since its persistence filter needs a history of sessions. The tracks are built from the per-frame masks of \sysname, in place of the oracle segmentation of its experiments, and are described by DINOv2~\cite{dinov2} features of their 32 largest crops. A track is associated by the DINOv2 similarity plus 0.25 times a Gaussian of the centroid distance, with the threshold of 0.5 of its paper, and an associated track reports the translation between centroids. Its public evaluation samples every fifth frame of 3RScan, whose frame rate is not known, so it uses every frame with masks of \sysname, every fifth input frame.

\noindent\textbf{LT-Mem (CT2).} LT-Mem~\cite{ltmem} keeps a memory of object tracks and re-identifies each new observation against it. We run its back end on the maps of \sysname: the objects of the first map form the memory, and each object of the second map is an observation, described by SAM~3~\cite{sam3} features of its projections into the frames processed by \sysname. Re-identification compares an observation with tracks of the same class and decides with Qwen2.5-3B~\cite{qwen25} (4-bit, greedy decoding), its public default; only its MATCH decisions count as correspondences, and each reports the translation between object centroids.

\noindent\textbf{Trajectory methods.} The additional trajectory methods use the other sensor streams of the capture: DROID-SLAM with RGB-D, ORB-SLAM3 with RGB-D and the IMU, OpenVINS and VINS-Mono with the color camera and the IMU, and FAST-LIO2 and Voxel-SLAM with the LiDAR and its IMU. Each method uses its public configuration with only the sensor parameters replaced (intrinsics, extrinsics, resolution, and rate) and receives every stream at its own rate. All of them run online (Sec.~\ref{sec:supp-rules}). OpenVINS, VINS-Mono, and Voxel-SLAM, which queue their input, receive it through a relay that passes on only the most recent frame or scan whenever the method is ready; FAST-LIO2 processes each scan before the next one arrives and is run without it. DROID-SLAM ends with its global bundle adjustment over the frames it tracked. All output poses are converted to the color camera by the extrinsics; those of the LiDAR methods are interpolated at the RGB times, over gaps of at most 300\,ms. OpenVINS and VINS-Mono keep outputting poses after they diverge, so the divergence rule of Sec.~\ref{sec:supp-scoring} applies to them.

\noindent\textbf{Replica and ScanNet++.} CT1 is also evaluated on two Replica~\cite{replica} scenes (room0 and office4) and two ScanNet++~\cite{scannetpp} scenes (791a5c253d and 95d525fbfd) with the protocol of Sec.~\ref{sec:supp-benchmark}. The input is all 2,000 frames of Replica (30\,Hz) and the 60\,fps iPhone RGB-D stream of ScanNet++, and the frame counts of the baselines are scaled to these rates (Tab.~\ref{tab:supp-changes}). With ground-truth trajectories, ScanNet++ frames without a COLMAP pose are skipped rather than interpolated. The scoring ground truth is the observed surface of Sec.~\ref{sec:supp-scoring}, built from the meshes and instance annotations of each dataset; the ceiling lights of Replica are out of scope. ScanNet++ has a COLMAP pose at every tenth frame, so an observable instance needs three such frames instead of 15, which span the same 0.5\,s. ORB-SLAM3 tracks all frames of each scene once, and its poses are provided. \Sysname keeps its configuration, including its vocabulary, and changes only the minimum support of an object, selected among 5, 10, and 20 on held-out scenes (three of ScanNet++ and six of Replica). Offline, it processes every fifth Replica frame and every tenth ScanNet++ frame, both at 6\,Hz.

\subsection{Seasoned Tasks}
\label{sec:supp-impl-st}

All results of the seasoned tasks use the ground-truth history (Tab.~\ref{tab:supp-conditions}). {The tasks define the history as built by the method (Sec.~\ref{subsec:tasks}); the ground-truth history separates the use of a history from the errors of building it, which CT1 and CT2 evaluate.}

\noindent\textbf{ST1 baselines.} The rows of Tab.~\ref{tab:st1} predict where each object of $\mathcal{S}_p$ is in session $c$ and associate it with the map of $c$ built by \sysname in the mapping setting. Each object receives a distribution over places. Base keeps the object at its place in $p$. +time moves a probability $q$ to the places that the object took in earlier sessions of the same time slot as $c$ (the hour of the day in the office, and the weekday and hour in the conference room). +time+events takes these sessions from those that followed the event types of $\mathcal{E}_{pc}$, and falls back to the time slot or to all sessions when fewer than three remain. The probability $q$ is the frequency with which objects of the same label changed in the history (removed, moved to another receptacle, or shifted by more than 10\,cm), counted in the same time slot or after the same events. Map objects whose label corresponds to that of the object and whose centroid lies within 0.5\,m of a place are linked one to one in descending probability. An object of $\mathcal{S}_p$ without a link is kept at its place if its probability of staying is at least 0.5 and is removed otherwise, and map objects without a link are added as new objects. For the baselines in Tab.~\ref{tab:st1}, an unobserved object retained from the history keeps its historical shape, while an observed object uses the shape from the current session map.

\noindent\textbf{PredictiveGraphs.} PredictiveGraphs~\cite{predictivegraphs} predicts the state of each object with Perpetua~\cite{perpetua} filters of its persistence and emergence. We run its full pipeline. The filters are fitted on the training segment and updated with the history up to $p$, the observation of $c$ is associated with its map by its query engine from object names and CLIP features, and the objects predicted to be present at $t_c$ with a probability of at least 0.5 form $\mathcal{S}_c$; predictions are conditioned on each object and follow its last-seen strategy. In ST1, the observation is the map of \sysname; in the (own map) rows, it is its own map built from SAM~3 masks prompted with the labels of the history, using all input frames and the ground-truth trajectory. In ST2, the observation is the partial map, and PredictiveGraphs answers with the receptacle of each object in its prediction; it receives no events.

\noindent\textbf{HiPer (ST1).} HiPer replays the history up to $p$ with fixed identities as open-loop updates of its persistence beliefs, and uses its neighbor survival prior estimated from the same history, where an object counts as moved if its centroid shifted by at least 0.2\,m. At $c$, the tracks from the map of \sysname are associated as in CT2. An object of the history without an associated track is kept at its last place if its presence is at least 0.5 and is removed otherwise. All parameters are those of its paper.

\noindent\textbf{LT-Mem (ST1).} LT-Mem loads the history into its memory with fixed identities and estimates the volatility of each object with Qwen2.5-3B, then re-identifies the observations of $c$ as in CT2 and updates its memory with its change detection. The observations are the objects mapped by \sysname. In the (own map) rows, they come from its own perception on all input frames, SAM~3 prompted with the label of each object of the history, lifted to 3D with the sensor depth and the ground-truth trajectory; its own tracker assumes RGB input only and is not used.

\noindent\textbf{STOT.} STOT~\cite{proactive} predicts the receptacle of each object with a graph network over the scene graph. It is trained for each pair on all gaps of the history whose events were recorded, for the 50 epochs of its default configuration. Its input graph is $\mathcal{S}_p$ with the visible objects placed on their observed receptacles; we add two node flags that mark visible objects and visible objects that changed, since its original input has no partial observation. +time adds its sinusoidal encoding of the time of day, a 7-day period for the weekly schedule of the conference room, and the elapsed time; +time+events adds the event types as a multi-hot vector. The answer is the most likely candidate receptacle.

\begin{figure}[!t]
    \centering
    \newcommand{\pT}[1]{\textcolor{RoyalBlue}{#1}}
    \newcommand{\pE}[1]{\textcolor{BurntOrange}{#1}}
    \newcommand{\PL}[2]{\par\noindent\hangindent=\dimexpr#1em+2em\relax\hangafter=1\relax\hspace*{#1em}#2}
    \newcommand{\PR}{\par\vspace{3pt}{\color{lightgray}\hrule}\vspace{3pt}}
    \newcommand{\promptbox}[2]{%
        \begin{minipage}[t]{0.493\linewidth}
            \centering{\small #1}\\[2pt]
            \fbox{\begin{minipage}[t]{\dimexpr\linewidth-2\fboxsep-2\fboxrule\relax}
                \fontencoding{T1}\fontfamily{pcr}\selectfont\footnotesize\raggedright\frenchspacing
                #2
            \end{minipage}}
        \end{minipage}}
    \promptbox{(a) ST2}{%
        \PL{0}{[system]}
        \PL{0}{You keep track of where the objects of one place are. ...}
        \PL{0}{[user]}
        \PL{0}{<task>}
        \PL{1}{... For every object listed in <not\_visible>, predict the receptacle it is on now, or absent if it is not in the place now.}
        \PL{0}{</task>}
        \PL{0}{<legend> ... </legend>}
        \PL{0}{<receptacles>}
        \PL{1}{104 | Desk}
        \PL{1}{...}
        \PL{0}{</receptacles>}
        \PL{0}{<history>}
        \PL{1}{...}
        \PL{1}{<gap \pT{from="Day 8, 18:00" to="Day 9, 09:00"} \pE{events="WORK"}>}
        \PL{2}{143 | Laptop | absent | 104 Desk}
        \PL{2}{...}
        \PL{1}{</gap>}
        \PL{1}{...}
        \PL{0}{</history>}
        \PL{0}{<previous\_visit \pT{time="Day 9, 18:00"}>}
        \PL{1}{143 | Laptop | absent}
        \PL{1}{...}
        \PL{0}{</previous\_visit>}
        \PL{0}{\pE{<events\_now>WORK</events\_now>}}
        \PL{0}{<current\_visit \pT{time="Day 10, 09:00"}>}
        \PL{1}{84 | Keyboard | 81 Desk}
        \PL{1}{...}
        \PL{0}{</current\_visit>}
        \PL{0}{<not\_visible>}
        \PL{1}{143 | Laptop}
        \PL{1}{...}
        \PL{0}{</not\_visible>}
        \PL{0}{<task>}
        \PL{1}{Answer for every object in <not\_visible>, each exactly once: ...}
        \PL{0}{</task>}
        \PR
        \PL{0}{\{"placements": [\{"object\_id": "143", "receptacle": "104"\}, ...]\}}
    }\hfill
    \promptbox{(b) ST3}{%
        \PL{0}{[system]}
        \PL{0}{You infer what people did in one place from how its objects changed. ...}
        \PL{0}{[user]}
        \PL{0}{<task>}
        \PL{1}{... Between the previous visit and the current visit, one or more events (human activities) took place there. Infer which event types happened.}
        \PL{0}{</task>}
        \PL{0}{<legend> ... </legend>}
        \PL{0}{<event\_types>}
        \PL{1}{MEAL}
        \PL{1}{...}
        \PL{0}{</event\_types>}
        \PL{0}{<history>}
        \PL{1}{...}
        \PL{1}{<gap \pT{from="Day 8, 18:00" to="Day 9, 09:00"} \pE{events="WORK"}>}
        \PL{2}{143 | Laptop | absent | 104 Desk}
        \PL{2}{...}
        \PL{1}{</gap>}
        \PL{1}{...}
        \PL{0}{</history>}
        \PL{0}{<previous\_visit \pT{time="Day 9, 18:00"}>}
        \PL{1}{104 | Desk | floor Floor}
        \PL{1}{...}
        \PL{0}{</previous\_visit>}
        \PL{0}{<current\_gap \pT{from="Day 9, 18:00" to="Day 10, 09:00"}>}
        \PL{1}{143 | Laptop | absent | 104 Desk}
        \PL{1}{...}
        \PL{0}{</current\_gap>}
        \PL{0}{<unchanged\_objects>124</unchanged\_objects>}
        \PL{0}{<task>}
        \PL{1}{List every event type that happened between the previous visit and the current visit, in time order. ...}
        \PL{0}{</task>}
        \PR
        \PL{0}{\{"events": ["WORK"]\}}
    }
    \caption{\textbf{LLM prompts for ST2 and ST3.} The prompts of the +time+events rows for an ID pair of the office, shortened to one record per section (``...''). The input consists of a system message and a user message, and the line below them is the output of the model, whose format is enforced by structured outputs. \textcolor{RoyalBlue}{Blue} parts are given only with time and \textcolor{BurntOrange}{orange} parts only with events; the LLM rows of Tabs.~\ref{tab:st2} and~\ref{tab:st3} differ only in these parts and in the legend lines that explain them. ST3 never receives the events since $p$.}
    \label{fig:supp-prompts}
\end{figure}

\noindent\textbf{LLM.} The LLM rows of ST2 and ST3 use GPT-6.1 Sol~\cite{gpt} with low reasoning effort, one call per pair and row. Structured outputs restrict the answer to the queried objects and the candidate receptacles in ST2, and to the event types of the place in ST3. The prompt (Fig.~\ref{fig:supp-prompts}) states the task, explains the record format, and lists the history as one block per gap with the objects that changed in it, followed by the map at $p$ and the current observation: the visible and the queried objects in ST2, and the changes from $p$ to $c$ in ST3. +time adds the times of the visits, and +time+events adds the event types of each gap of the history and, in ST2 only, those of $\mathcal{E}_{pc}$. In ST2, objects without a valid answer keep their state in $p$.

\noindent\textbf{ST3 baselines.}\enlargethispage{\baselineskip} Majority answers every event type that occurs in more than half of the gaps of the history, or the most frequent type if none does. Time-slot Majority counts only the gaps that end in the time slot of $c$. Markov counts only the gaps that follow a gap ending with the last event type before $p$ (first order). Random is the expected score of a single type drawn uniformly.

\clearpage

\definecolor{suppnew}{RGB}{255,244,204}
\definecolor{suppref}{RGB}{236,236,236}

\section{Additional Results}
\label{sec:supp_additional}

This section extends the experiments of Sec.~\ref{sec:experiments}. All Seasoned Place results use the evaluation sets and scoring code of Sec.~\ref{sec:supp-benchmark}, with their input conditions reported. The ScanNet++ and Replica experiments follow the corresponding adaptations described in Sec.~\ref{sec:supp-impl-ct}. Rows shared with the main paper repeat the values of Tabs.~\ref{tab:ct1}--\ref{tab:st2}, and highlighted rows are new. Sec.~\ref{sec:supp_ct1} visualizes the CT1 maps of Tab.~\ref{tab:ct1} and adds four mapping baselines and six trajectory baselines that use other sensors. Sec.~\ref{sec:supp_ext} evaluates the CT1 methods on ScanNet++ and Replica. Sec.~\ref{sec:supp_ct2} visualizes the CT2 associations of Tab.~\ref{tab:ct2} and adds two matching baselines. Secs.~\ref{sec:supp_st1} and~\ref{sec:supp_st2} add existing history-based methods to ST1 and ST2. The settings of all methods are given in Sec.~\ref{sec:supp-impl}.

\subsection{Additional CT1 Results}
\label{sec:supp_ct1}

\begin{table}[!b]
\centering
\footnotesize
\setlength{\tabcolsep}{2.5pt}
\captionof{table}{\textbf{CT1 results with additional baselines} (highlighted), in the format of Tab.~\ref{tab:ct1}. Top: class-agnostic instance F1 at IoU 0.25 (@.25) and 0.50 (@.50). SLAM online and offline: ORB-SLAM3 trajectories for all methods but ours, computed alongside each method online. Mapping: ground-truth trajectories. HOV-SG is not run online (Sec.~\ref{sec:supp-impl-ct}). EmbodiedSAM runs its public streaming code, which resets the backbone memory at every frame; resetting it once per session changes F1 by at most 0.013 at IoU 0.25 and 0.043 at IoU 0.50. Bottom: APE and RPE (t: cm, r: $^\circ$) and failed sessions (Fail) of the trajectories used in the SLAM settings and of six trackers that use other sensors (in parentheses); APE and RPE exclude failed sessions. Bold: best per column and setting.}
\label{tab:supp_ct1_map}\label{tab:supp_ct1_traj}
\begin{adjustbox}{max width=\linewidth}
\begin{tabular}{l cccc cccc cccc}
\toprule
\emph{Mapping} & \multicolumn{4}{c}{SLAM online} & \multicolumn{4}{c}{SLAM offline} & \multicolumn{4}{c}{Mapping} \\
\cmidrule(lr){2-5} \cmidrule(lr){6-9} \cmidrule(lr){10-13}
& \multicolumn{2}{c}{Office} & \multicolumn{2}{c}{Conf. room} & \multicolumn{2}{c}{Office} & \multicolumn{2}{c}{Conf. room} & \multicolumn{2}{c}{Office} & \multicolumn{2}{c}{Conf. room} \\
\cmidrule(lr){2-3} \cmidrule(lr){4-5} \cmidrule(lr){6-7} \cmidrule(lr){8-9} \cmidrule(lr){10-11} \cmidrule(lr){12-13}
Method & @.25 & @.50 & @.25 & @.50 & @.25 & @.50 & @.25 & @.50 & @.25 & @.50 & @.25 & @.50 \\
\midrule
Khronos~\cite{khronos} & 0.001 & 0.001 & 0.000 & 0.000 & 0.240 & 0.066 & 0.224 & 0.037 & 0.316 & 0.122 & 0.252 & 0.054 \\
REACT~\cite{react} & 0.022 & 0.008 & 0.000 & 0.000 & 0.107 & 0.026 & 0.242 & 0.030 & 0.114 & 0.041 & 0.345 & 0.118 \\
OVO~\cite{ovo} & 0.395 & 0.209 & 0.386 & 0.174 & 0.426 & 0.254 & 0.363 & 0.213 & 0.444 & 0.290 & 0.393 & 0.285 \\
ConceptGraphs~\cite{conceptgraphs} & 0.374 & 0.173 & 0.316 & 0.101 & 0.572 & 0.344 & 0.500 & 0.234 & 0.590 & 0.389 & 0.522 & 0.299 \\
Glasses~\cite{glasses} & 0.414 & 0.221 & 0.295 & 0.105 & 0.574 & 0.329 & 0.464 & 0.210 & 0.643 & 0.474 & 0.582 & 0.454 \\
\rowcolor{suppnew} EmbodiedSAM~\cite{embodiedsam} & 0.455 & 0.205 & 0.415 & 0.173 & 0.484 & 0.232 & 0.435 & 0.187 & 0.534 & 0.320 & 0.531 & 0.330 \\
\rowcolor{suppnew} OVI-MAP~\cite{ovimap} & 0.046 & 0.010 & 0.037 & 0.001 & 0.438 & 0.176 & 0.307 & 0.111 & 0.516 & 0.265 & 0.438 & 0.255 \\
\rowcolor{suppnew} HOV-SG~\cite{hovsg} & -- & -- & -- & -- & 0.265 & 0.152 & 0.144 & 0.078 & 0.279 & 0.178 & 0.149 & 0.105 \\
\rowcolor{suppnew} Boxer~\cite{boxer} & 0.544 & 0.347 & 0.589 & \textbf{0.396} & 0.470 & 0.285 & 0.507 & 0.358 & 0.510 & 0.374 & 0.541 & 0.438 \\
\midrule
Ours & \textbf{0.630} & \textbf{0.400} & \textbf{0.594} & 0.370 & \textbf{0.638} & \textbf{0.406} & \textbf{0.613} & \textbf{0.400} & \textbf{0.695} & \textbf{0.514} & \textbf{0.660} & \textbf{0.531} \\
\bottomrule
\end{tabular}
\end{adjustbox}

\vspace{4pt}

\begin{adjustbox}{max width=\linewidth}
\begin{tabular}{l ccccc ccccc}
\toprule
\emph{Trajectory} & \multicolumn{5}{c}{Office} & \multicolumn{5}{c}{Conf. room} \\
\cmidrule(lr){2-6} \cmidrule(lr){7-11}
& \multicolumn{2}{c}{APE} & \multicolumn{2}{c}{RPE} & & \multicolumn{2}{c}{APE} & \multicolumn{2}{c}{RPE} & \\
\cmidrule(lr){2-3} \cmidrule(lr){4-5} \cmidrule(lr){7-8} \cmidrule(lr){9-10}
Tracker & t & r & t & r & Fail & t & r & t & r & Fail \\
\midrule
\multicolumn{11}{l}{\emph{Online}} \\
ORB-SLAM3~\cite{orbslam3} (RGB-D) & 3.69 & 0.57 & 3.77 & 0.56 & 1/50 & 8.58 & 0.95 & 6.48 & 0.85 & 4/25 \\
\rowcolor{suppnew} DROID-SLAM~\cite{droidslam} (RGB-D) & 2.31 & \textbf{0.43} & 2.59 & 0.43 & \textbf{0/50} & 8.93 & 0.73 & 10.41 & 0.41 & \textbf{0/25} \\
\rowcolor{suppnew} ORB-SLAM3 (RGB-D + IMU) & 3.73 & 0.55 & 3.53 & \textbf{0.41} & 1/50 & 6.00 & 0.47 & 5.25 & \textbf{0.40} & \textbf{0/25} \\
\rowcolor{suppnew} OpenVINS~\cite{openvins} (RGB + IMU) & 3.88 & 0.63 & 3.66 & 0.55 & 5/50 & 5.74 & 0.69 & 5.98 & 0.65 & \textbf{0/25} \\
\rowcolor{suppnew} VINS-Mono~\cite{vinsmono} (RGB + IMU) & 13.16 & 1.22 & 10.98 & 0.50 & \textbf{0/50} & 23.82 & 1.55 & 20.33 & 0.71 & 1/25 \\
\rowcolor{suppnew} FAST-LIO2~\cite{fastlio2} (LiDAR + IMU) & 6.27 & 0.75 & 5.14 & 1.00 & \textbf{0/50} & 1.96 & 0.58 & 3.22 & 0.69 & \textbf{0/25} \\
\rowcolor{suppnew} Voxel-SLAM~\cite{voxelslam} (LiDAR + IMU) & \textbf{1.56} & 0.51 & \textbf{2.41} & 0.63 & \textbf{0/50} & \textbf{1.00} & \textbf{0.42} & \textbf{1.86} & 0.58 & \textbf{0/25} \\
Ours & 3.77 & 1.01 & 4.19 & 0.88 & \textbf{0/50} & 5.97 & 0.97 & 5.13 & 0.75 & \textbf{0/25} \\
\midrule
\multicolumn{11}{l}{\emph{Offline}} \\
ORB-SLAM3~\cite{orbslam3} (RGB-D) & \textbf{3.63} & \textbf{0.57} & \textbf{3.71} & \textbf{0.52} & \textbf{0/50} & 9.16 & 0.87 & 6.11 & \textbf{0.61} & 2/25 \\
Ours & 3.99 & 0.89 & 4.08 & 0.81 & \textbf{0/50} & \textbf{5.00} & \textbf{0.76} & \textbf{4.07} & 0.64 & \textbf{0/25} \\
\bottomrule
\end{tabular}
\end{adjustbox}
\end{table}

\paragraph{Qualitative results.}
\cref{fig:supp_ct1_qual} shows the maps behind Tab.~\ref{tab:ct1} for one session per place, the Day 10 meeting in the office and the week 2 full lab meeting in the conference room, both in the mapping setting. For each session, we show the full instance map and the instance points seen from the camera of an RGB frame. Ours and Glasses stay closest to the layout of the ground truth, with separate chairs, desks, and tables, although ours splits the long conference table into several instances. ConceptGraphs and OVO attach streaks of points that extend far beyond object boundaries, most visibly in the conference room, where many surfaces are observed from several meters away and depth noise grows with range. Khronos breaks surfaces into many small fragments, and REACT leaves most of the office unmapped. The point-cloud views also differ in density because of the output format. {REACT and Khronos sample their object meshes at up to 1.25 cm spacing (Tab.~\ref{tab:supp-methods}), and OVO back-projects every second depth pixel and adds a point wherever no map point lies within 3 cm, without voxel downsampling.} Density therefore reflects the output format rather than geometric accuracy.

\paragraph{Additional mapping baselines.}
We add four open-vocabulary instance mapping methods that form instances differently from the baselines of Tab.~\ref{tab:ct1}. EmbodiedSAM~\cite{embodiedsam} segments 3D instances online with a model trained on ScanNet200, OVI-MAP~\cite{ovimap} fuses class-agnostic 2D entity masks in a volumetric map, HOV-SG~\cite{hovsg} merges SAM masks in 3D, and Boxer~\cite{boxer} lifts 2D detections to tracked 3D boxes. For HOV-SG, we evaluate the merged masks of its feature-map stage, which HOV-SG itself uses on Replica and ScanNet. All four use the ORB-SLAM3 trajectories in the SLAM settings and ground-truth trajectories in the mapping setting (\cref{tab:supp_ct1_map}).

Ours remains the best in 11 of the 12 columns; Boxer is higher online in the conference room at IoU 0.50 (0.396 vs.\ 0.370). At IoU 0.25, EmbodiedSAM falls between OVO and ConceptGraphs or Glasses offline and in the mapping setting, except in the conference room in the mapping setting, where it exceeds ConceptGraphs; online, it exceeds all of them. OVI-MAP falls below EmbodiedSAM in every column; online, it processes only 2.5\% of its selected frames and leaves its maps nearly empty, and ConceptGraphs and Glasses (10 and 22\%) lose 0.16--0.20 in F1@.25. Boxer, in contrast, is lower offline than online at IoU 0.25; in the office, processing every frame more than doubles its false positives. HOV-SG outputs 800--1,100 instances per session against 50--130 ground-truth objects. Its recall at IoU 0.25 is the highest of all methods (0.71--0.80), but its precision is only 0.08--0.17, which gives it the lowest F1 among the new methods offline and in the mapping setting. As for the methods of Tab.~\ref{tab:ct1}, ground-truth trajectories raise F1@.25 of all four new methods over SLAM offline in both places.

\paragraph{Trajectory baselines with other sensors.}
{Sec.~\ref{sec:supp-rules} defines all RGB-D frames at 30\,Hz as the reference input; results with other streams declare them and are compared in the same table.} The bottom of \cref{tab:supp_ct1_traj} adds six trajectory estimators that use other sensor combinations of the SPARSE capture: DROID-SLAM~\cite{droidslam} (RGB-D), ORB-SLAM3~\cite{orbslam3} with RGB-D and IMU, OpenVINS~\cite{openvins} and VINS-Mono~\cite{vinsmono} (monocular RGB and IMU), and FAST-LIO2~\cite{fastlio2} and Voxel-SLAM~\cite{voxelslam} (LiDAR and IMU). Each method runs online on the streams at their native rates with its public configuration, and its output poses are scored as in Tab.~\ref{tab:ct1}.

The ground-truth trajectories fuse LiDAR-inertial odometry, ORB-SLAM3, and RGB-D constraints (Sec.~\ref{sec:supp-gt}). LiDAR-based methods and ORB-SLAM3 therefore share sensors, and in part algorithms, with the reference, which may favor them. In addition, errors near 1 cm approach the consistency of the reference itself (held-out LiDAR points lie 11--12 mm from the map), so smaller differences are not resolved.

With this caveat, Voxel-SLAM is the most accurate (1.56 and 1.00 cm APE in the office and the conference room). FAST-LIO2 is close to it in the conference room (1.96 cm), but one office session with a fast rotation raises its office APE to 6.27 cm. DROID-SLAM is the most accurate RGB-D method in the office (2.31 cm), whereas one conference room session raises its APE there to 8.93 cm. Adding the IMU to ORB-SLAM3 removes its four failures in the conference room and lowers its APE there from 8.58 to 6.00 cm. Monocular visual-inertial methods are less reliable. OpenVINS diverges in 5 of 50 office sessions, and VINS-Mono underestimates the trajectory scale: a diagnostic Sim(3) alignment gives median scales of 0.97 and 0.95 and lowers APE to 8.27 and 13.03 cm. {As in Tab.~\ref{tab:ct1}, \sysname is less accurate in the office than ORB-SLAM3 online (3.77 vs.\ 3.69 cm) but more accurate in the conference room (5.97 vs.\ 8.58 cm), and its rotation error (about 1$^\circ$) is the largest among the RGB-D methods.} Its trajectory accuracy therefore leaves room for improvement, while its object maps lead Tab.~\ref{tab:ct1}.

\begin{figure}[p]
\centering
\includegraphics[width=\textwidth,page=1]{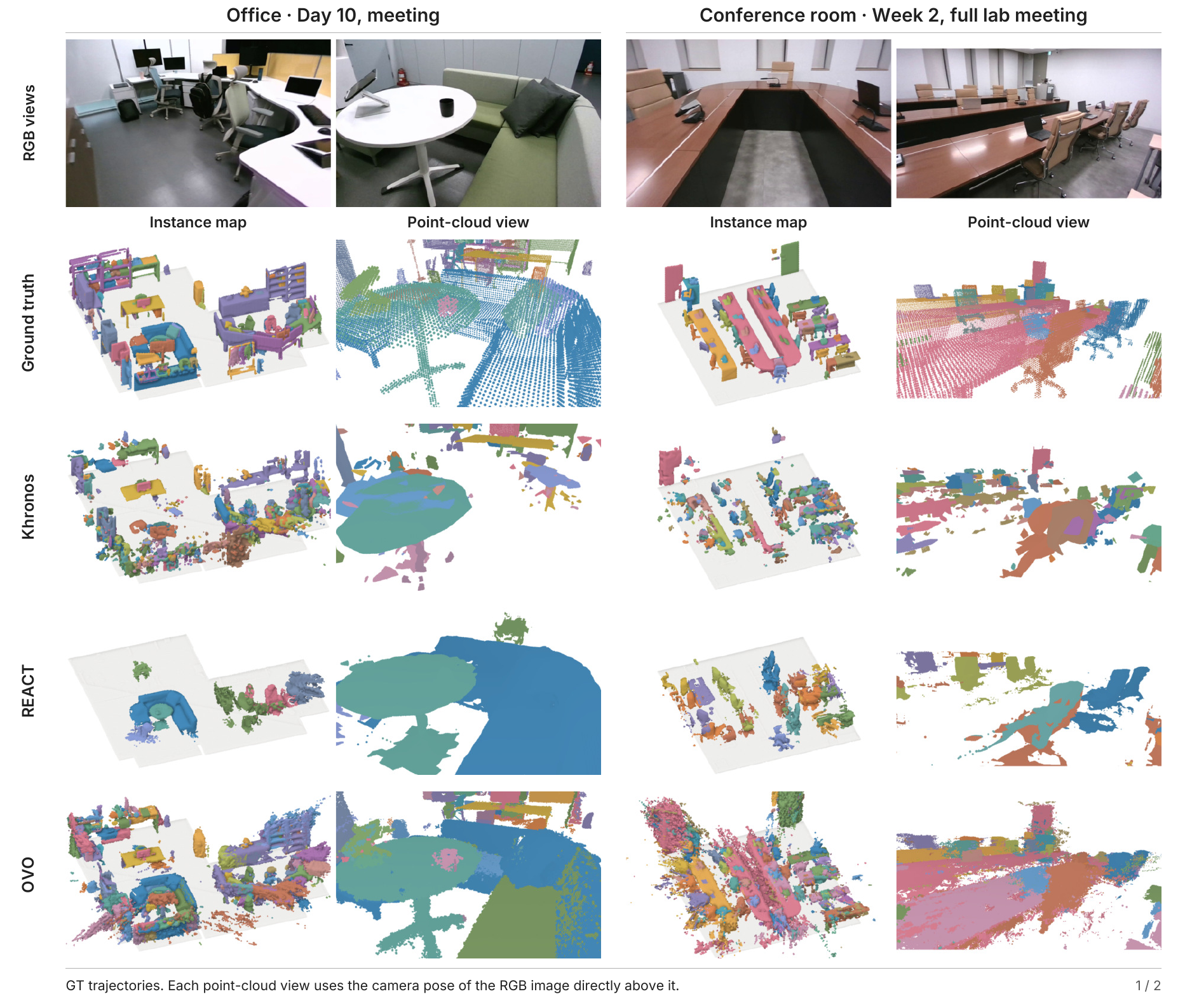}
\caption{\textbf{CT1 maps in the mapping setting} (ground-truth trajectories). Left: office, Day 10 meeting. Right: conference room, week 2 full lab meeting. Top: RGB frames of the session. For each method, the full instance map (left) and the instance points seen from the camera of the RGB frame above (right). Colors identify instances. Part 1 of 2: Ground truth, Khronos, REACT, and OVO.}
\label{fig:supp_ct1_qual}
\end{figure}

\begin{figure}[p]
\centering
\includegraphics[width=\textwidth,page=2]{figure/supp/supp_ct1_mapping.pdf}
\caption{\textbf{Continuation of \cref{fig:supp_ct1_qual}.} Part 2 of 2: Ground truth, ConceptGraphs, Glasses, and ours.}
\label{fig:supp_ct1_qual_b}
\end{figure}

\clearpage

\subsection{CT1 on ScanNet++ and Replica}
\label{sec:supp_ext}

\begin{table}[!b]
\centering
\footnotesize
\setlength{\tabcolsep}{2.5pt}
\captionof{table}{\textbf{CT1 results on ScanNet++ and Replica} (two scenes each), in the format of Tab.~\ref{tab:ct1}. Top: instance F1. SLAM online and offline: ORB-SLAM3 trajectories for all baselines, computed alongside each method online, and our own trajectory for ours. Mapping: ground-truth trajectories. On ScanNet++, Khronos and REACT process few frames online, leaving their maps nearly empty. Bottom: APE and RPE (t: cm, r: $^\circ$) and failed sequences (Fail) of the estimated trajectories. Bold: best per column and setting.}
\label{tab:supp_ext6}
\begin{adjustbox}{max width=\linewidth}
\begin{tabular}{l cccc cccc cccc}
\toprule
\emph{Mapping} & \multicolumn{4}{c}{SLAM online} & \multicolumn{4}{c}{SLAM offline} & \multicolumn{4}{c}{Mapping} \\
\cmidrule(lr){2-5} \cmidrule(lr){6-9} \cmidrule(lr){10-13}
& \multicolumn{2}{c}{ScanNet++} & \multicolumn{2}{c}{Replica} & \multicolumn{2}{c}{ScanNet++} & \multicolumn{2}{c}{Replica} & \multicolumn{2}{c}{ScanNet++} & \multicolumn{2}{c}{Replica} \\
\cmidrule(lr){2-3} \cmidrule(lr){4-5} \cmidrule(lr){6-7} \cmidrule(lr){8-9} \cmidrule(lr){10-11} \cmidrule(lr){12-13}
Method & @.25 & @.50 & @.25 & @.50 & @.25 & @.50 & @.25 & @.50 & @.25 & @.50 & @.25 & @.50 \\
\midrule
Khronos~\cite{khronos} & 0.000 & 0.000 & 0.368 & 0.316 & 0.253 & 0.121 & 0.377 & 0.304 & 0.307 & 0.155 & 0.380 & 0.292 \\
REACT~\cite{react} & 0.012 & 0.012 & 0.219 & 0.188 & 0.072 & 0.031 & 0.462 & 0.282 & 0.121 & 0.061 & 0.481 & 0.329 \\
OVO~\cite{ovo} & 0.402 & 0.199 & 0.475 & 0.364 & 0.224 & 0.104 & 0.675 & 0.583 & 0.235 & 0.100 & 0.667 & 0.573 \\
ConceptGraphs~\cite{conceptgraphs} & 0.412 & 0.233 & 0.682 & \textbf{0.530} & 0.414 & 0.193 & \textbf{0.780} & \textbf{0.661} & 0.419 & 0.191 & \textbf{0.800} & \textbf{0.626} \\
Glasses~\cite{glasses} & 0.491 & 0.276 & 0.514 & 0.381 & \textbf{0.655} & 0.389 & 0.654 & 0.462 & 0.593 & 0.410 & 0.611 & 0.407 \\
\midrule
Ours & \textbf{0.523} & \textbf{0.322} & \textbf{0.701} & \textbf{0.530} & 0.654 & \textbf{0.451} & 0.771 & 0.587 & \textbf{0.650} & \textbf{0.518} & 0.734 & 0.606 \\
\bottomrule
\end{tabular}
\end{adjustbox}

\vspace{4pt}

\begin{adjustbox}{max width=\linewidth}
\begin{tabular}{l ccccc ccccc}
\toprule
\emph{Trajectory} & \multicolumn{5}{c}{ScanNet++} & \multicolumn{5}{c}{Replica} \\
\cmidrule(lr){2-6} \cmidrule(lr){7-11}
& \multicolumn{2}{c}{APE} & \multicolumn{2}{c}{RPE} & & \multicolumn{2}{c}{APE} & \multicolumn{2}{c}{RPE} & \\
\cmidrule(lr){2-3} \cmidrule(lr){4-5} \cmidrule(lr){7-8} \cmidrule(lr){9-10}
Tracker & t & r & t & r & Fail & t & r & t & r & Fail \\
\midrule
\multicolumn{11}{l}{\emph{Online}} \\
ORB-SLAM3~\cite{orbslam3} & \textbf{2.57} & \textbf{0.68} & \textbf{2.71} & \textbf{0.70} & \textbf{0/2} & \textbf{0.97} & \textbf{0.22} & \textbf{1.62} & \textbf{0.27} & \textbf{0/2} \\
Ours & 9.67 & 2.43 & 6.74 & 1.58 & \textbf{0/2} & 2.17 & 0.48 & 2.79 & 0.47 & \textbf{0/2} \\
\midrule
\multicolumn{11}{l}{\emph{Offline}} \\
ORB-SLAM3~\cite{orbslam3} & \textbf{3.70} & \textbf{0.81} & \textbf{3.00} & \textbf{0.71} & \textbf{0/2} & \textbf{0.75} & \textbf{0.30} & \textbf{1.07} & \textbf{0.16} & \textbf{0/2} \\
Ours & 4.94 & 1.66 & 4.09 & 1.32 & \textbf{0/2} & 1.40 & 0.63 & 1.89 & 0.40 & \textbf{0/2} \\
\bottomrule
\end{tabular}
\end{adjustbox}
\end{table}

To test whether \sysname and the baseline adapters transfer beyond our two places, we run the CT1 protocol on two scenes each of ScanNet++~\cite{scannetpp} (791a5c253d and 95d525fbfd) and Replica~\cite{replica} (room0 and office4). ScanNet++ uses the iPhone stream: RGB images resized to 960$\times$720 and undistorted, with ARKit depth (256$\times$192) upsampled to the same grid, at 60 fps. Replica uses the rendered sequences of NICE-SLAM~\cite{zhu2022niceslam} (1200$\times$680, 2,000 frames at 30 Hz). All frames are given as input. Ground-truth trajectories are the provided poses for Replica and the COLMAP registration for ScanNet++. In the ground-truth trajectory condition, ScanNet++ frames without a registered pose are skipped rather than interpolated. Instance ground truth applies the observed-surface rule of Seasoned Place to each dataset's annotation and excludes room structure and, in Replica, ceiling lights. ORB-SLAM3 runs once per sequence on all frames, as in Sec.~\ref{sec:supp-rules}.

Ours uses the configuration of the main paper except for one parameter (the number of detections required to promote an instance, Sec.~\ref{subsubsec:supp-localmapping}: 5 $\rightarrow$ 20), selected on held-out scenes (three ScanNet++ and six Replica scenes not used here). Its online and offline versions are those of Sec.~\ref{subsec:supp-mapper}, as on Seasoned Place. The baselines keep the settings of Tab.~\ref{tab:ct1}, with frame counts scaled to the input rate (Tab.~\ref{tab:supp-changes}).

\cref{tab:supp_ext6} reports the results. Online, ours achieves the highest instance F1 in every column, tied with ConceptGraphs at IoU 0.50 on Replica (0.530). Offline and with ground-truth trajectories, ours is the best on ScanNet++ except at IoU 0.25 offline, where Glasses is marginally higher (0.655 vs.\ 0.654), and ConceptGraphs is the best on Replica (0.780 and 0.661 offline, 0.800 and 0.626 with ground-truth trajectories). ORB-SLAM3 is more accurate than \sysname on both datasets. The gap is larger online (ScanNet++ APE: 9.67 vs.\ 2.57 cm) than offline (4.94 vs.\ 3.70 cm); online, \sysname processes 11--27\% of the input frames.

\paragraph{Rendered versus real data.}
The ranking of methods shifts from rendered to real data. ConceptGraphs and OVO perform well on Replica but drop sharply on ScanNet++ (F1@.25 in the SLAM offline setting: 0.780 $\rightarrow$ 0.414 and 0.675 $\rightarrow$ 0.224), and they are also lower on Seasoned Place (Tab.~\ref{tab:ct1}: 0.572 and 0.426 in the office, 0.500 and 0.363 in the conference room). Ours changes less (0.771 on Replica, 0.654 on ScanNet++, and 0.638 and 0.613 on Seasoned Place), and Glasses scores nearly the same on Replica and ScanNet++ (0.654 and 0.655). Replica frames are rendered from reconstructed meshes, so depth is complete and noise-free, images have no motion blur or exposure changes, and ground-truth poses are exact. Real captures offer none of these: depth is noisy or low in resolution, especially at range and on dark or reflective surfaces, and hand-held motion blurs the images. \cref{fig:supp_ext_qual} shows the consequence. On Replica room0, the maps of ConceptGraphs and OVO are close to the ground truth, whereas on ScanNet++ adjacent chairs, the table, and the floor merge into large instances. Evaluating only on rendered sequences can therefore favor pipelines that work when the input is ideal, whereas real-world benchmarks such as ScanNet++ and Seasoned Place also measure robustness to imperfect sensor data. Because each dataset contributes only two scenes, these results indicate transfer rather than establish a ranking.

\begin{figure}[p]
\centering
\includegraphics[width=\textwidth,page=1]{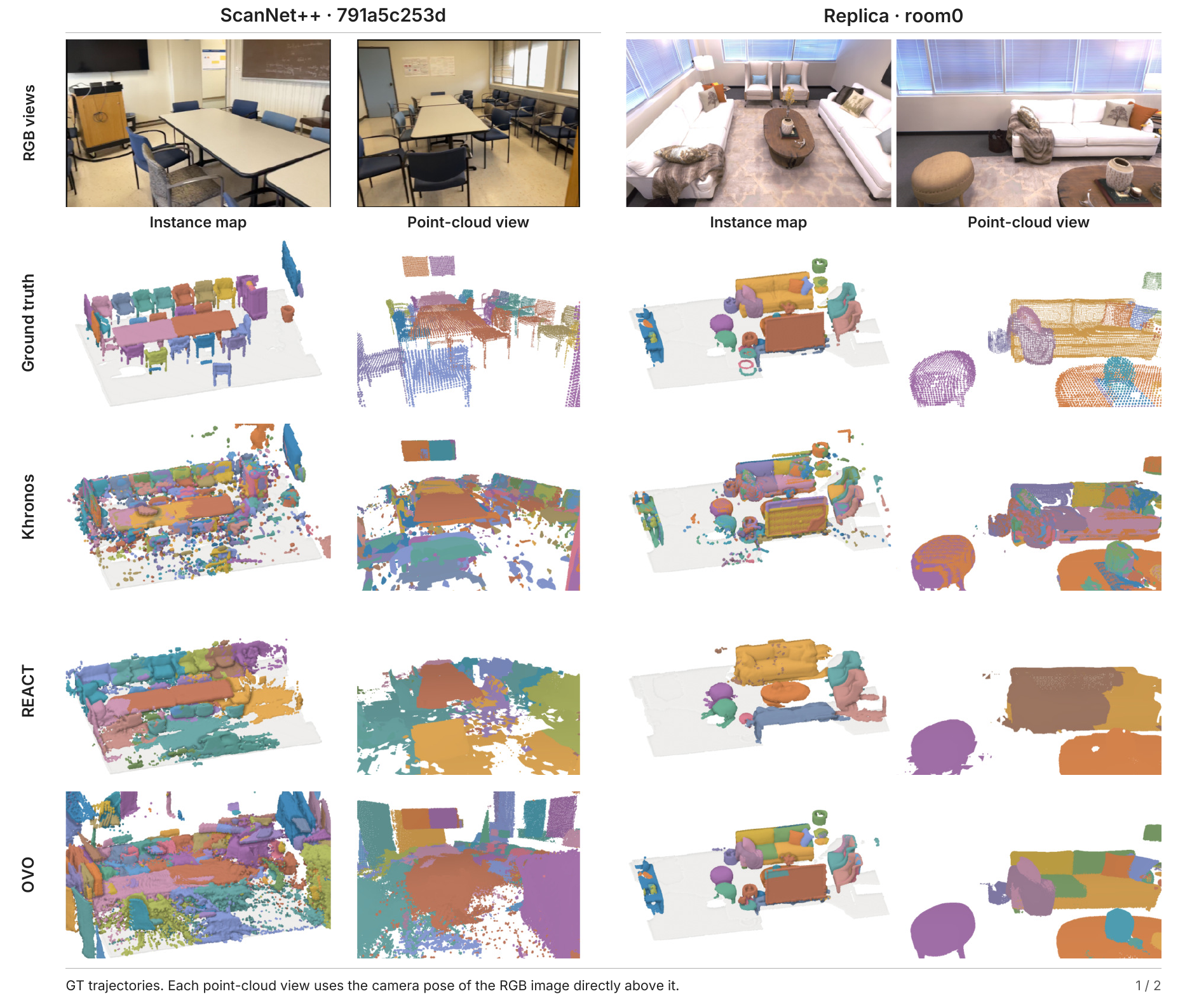}
\caption{\textbf{CT1 maps on ScanNet++ and Replica.} ScanNet++ 791a5c253d (left) and Replica room0 (right) with ground-truth trajectories, in the layout of \cref{fig:supp_ct1_qual}. Part 1 of 2: Ground truth, Khronos, REACT, and OVO.}
\label{fig:supp_ext_qual}
\end{figure}

\begin{figure}[p]
\centering
\includegraphics[width=\textwidth,page=2]{figure/supp/supp_external_mapping.pdf}
\caption{\textbf{Continuation of \cref{fig:supp_ext_qual}.} Part 2 of 2: Ground truth, ConceptGraphs, Glasses, and ours.}
\label{fig:supp_ext_qual_b}
\end{figure}

\clearpage

\subsection{Additional CT2 Results}
\label{sec:supp_ct2}

\paragraph{Qualitative results.}
\cref{fig:supp_ct2_qual} shows all associations submitted for one office pair, the Day 10 meeting (A) and the following meal (B), with estimated trajectories. Of the 752 submitted associations, 153 are true, 155 are false, and 444 are unscored. An association is unscored when neither endpoint corresponds to an evaluated ground-truth object, when an endpoint corresponds to an object outside the evaluation scope, or when an unmatched endpoint is a fragment of the object that its partner corresponds to. Living Scenes and ours take the same session maps, yet Living Scenes makes 99 false matches and ours 7. Most false matches of Living Scenes and Glasses link objects at distant positions across the room, whereas the few false matches of ours link neighboring objects at nearly the same place. Khronos submits 331 associations, mostly between background fragments, and 300 of them are unscored; its true matches are almost all objects that stayed in place.

\paragraph{Additional matching baselines.}
We add HiPer~\cite{hiper} and LT-Mem~\cite{ltmem}. Both take our session maps, as Living Scenes does, so the rows of Living Scenes, HiPer, LT-Mem, and ours differ only in the cross-session matcher. HiPer runs its association stage only; its persistence filter requires a history of sessions and belongs to the seasoned setting. Neither method outputs rotations, so motion is evaluated with translation only (Sec.~\ref{sec:supp-impl}).

HiPer is second to ours (F1 0.539 and 0.397) and well above Living Scenes (0.117 and 0.161). LT-Mem is precise but links few objects (office: P 0.728, R 0.090). Because unmatched objects count as removed or added, its Add and Remove accuracies are close to or above those of ours (conference room: 84.4 and 90.6\% vs.\ 75.9 and 83.4\%). Its Move accuracy (5.8 and 1.6\%) and motion accuracy, however, are among the lowest. LT-Mem rarely links an object across a relocation. Its re-identification turns most observations of the current map into new tracks or holds them and matches only a few, so a moved object is mostly counted as removed and added rather than as moved (Sec.~\ref{sec:supp-impl}). Add and Remove accuracies should therefore be read together with Move and motion accuracy. Ours remains the best in matching F1, Move, overall accuracy, and motion accuracy in both places (\cref{tab:supp_ct2}).

\begin{table}[!h]
\centering
\footnotesize
\setlength{\tabcolsep}{2.5pt}
\caption{\textbf{CT2 results with additional matching baselines} (highlighted), in the format of Tab.~\ref{tab:ct2}. Matching P/R/F1; accuracy (\%) on added, removed, moved and all changed objects; share (\%) of objects in both sessions whose pose change is within 10\,cm and 10$^\circ$ (@10) or 20\,cm and 20$^\circ$ (@20). Living Scenes, HiPer, LT-Mem, and ours use our session maps. HiPer runs its association stage only. HiPer and LT-Mem output no rotation, so their motion accuracy uses translation only. N/A: no pose output. All maps are built in the SLAM offline setting. Bold: best per column.}
\label{tab:supp_ct2}
\begin{adjustbox}{max width=\linewidth}
\begin{tabular}{lcccccccccccccccccc}
\toprule
& \multicolumn{9}{c}{Office} & \multicolumn{9}{c}{Conference room} \\
\cmidrule(lr){2-10}\cmidrule(lr){11-19}
 & \multicolumn{3}{c}{Matching} & \multicolumn{4}{c}{Accuracy (\%)} & \multicolumn{2}{c}{Motion (\%)} & \multicolumn{3}{c}{Matching} & \multicolumn{4}{c}{Accuracy (\%)} & \multicolumn{2}{c}{Motion (\%)} \\
\cmidrule(lr){2-4}\cmidrule(lr){5-8}\cmidrule(lr){9-10}\cmidrule(lr){11-13}\cmidrule(lr){14-17}\cmidrule(lr){18-19}
Method (map) & P & R & F1 & Add & Rem. & Move & All & @10 & @20 & P & R & F1 & Add & Rem. & Move & All & @10 & @20 \\
\midrule
SceneDiff~\cite{scenediff} (RGB-D pair) & 0.170 & 0.001 & 0.003 & 3.8 & 2.1 & 0.4 & 1.0 & N/A & N/A & 0.186 & 0.007 & 0.013 & 5.0 & 14.8 & 1.2 & 4.8 & N/A & N/A \\
Khronos (own) & 0.660 & 0.194 & 0.300 & 10.4 & 15.0 & 0.0 & 3.1 & 18.0 & 18.7 & 0.558 & 0.053 & 0.097 & 12.8 & 16.6 & 0.0 & 5.5 & 4.6 & 4.8 \\
REACT (own) & 0.744 & 0.039 & 0.074 & 0.0 & 0.0 & 7.9 & 6.0 & 1.1 & 2.1 & 0.452 & 0.063 & 0.111 & 0.0 & 1.3 & 10.7 & 7.1 & 0.3 & 1.1 \\
Glasses (own) & 0.473 & 0.300 & 0.367 & 20.8 & 12.5 & 18.9 & 18.3 & 19.9 & 24.2 & 0.215 & 0.118 & 0.152 & 31.2 & 21.1 & 15.5 & 18.9 & 3.5 & 6.2 \\
Living Scenes~\cite{livingscenes} (ours) & 0.120 & 0.114 & 0.117 & 12.5 & 6.1 & 11.6 & 11.0 & 3.2 & 5.0 & 0.175 & 0.150 & 0.161 & 27.0 & 37.2 & 22.3 & 26.1 & 2.4 & 5.1 \\
\rowcolor{suppnew} HiPer~\cite{hiper} (ours) & 0.627 & 0.473 & 0.539 & 21.7 & 17.9 & 33.8 & 30.4 & 29.1 & 38.1 & 0.473 & 0.342 & 0.397 & 39.0 & 57.0 & 31.9 & 38.4 & 13.9 & 20.7 \\
\rowcolor{suppnew} LT-Mem~\cite{ltmem} (ours) & 0.728 & 0.090 & 0.161 & 60.0 & \textbf{57.1} & 5.8 & 18.4 & 5.8 & 7.7 & 0.382 & 0.018 & 0.034 & \textbf{84.4} & \textbf{90.6} & 1.6 & 32.9 & 0.8 & 1.3 \\
Ours (ours) & \textbf{0.887} & \textbf{0.536} & \textbf{0.668} & \textbf{60.4} & \textbf{57.1} & \textbf{48.6} & \textbf{51.0} & \textbf{43.5} & \textbf{47.5} & \textbf{0.750} & \textbf{0.414} & \textbf{0.533} & 75.9 & 83.4 & \textbf{39.2} & \textbf{54.0} & \textbf{33.6} & \textbf{38.4} \\
\bottomrule
\end{tabular}
\end{adjustbox}
\end{table}

\begin{figure}[p]
\centering
\includegraphics[width=\textwidth,page=1]{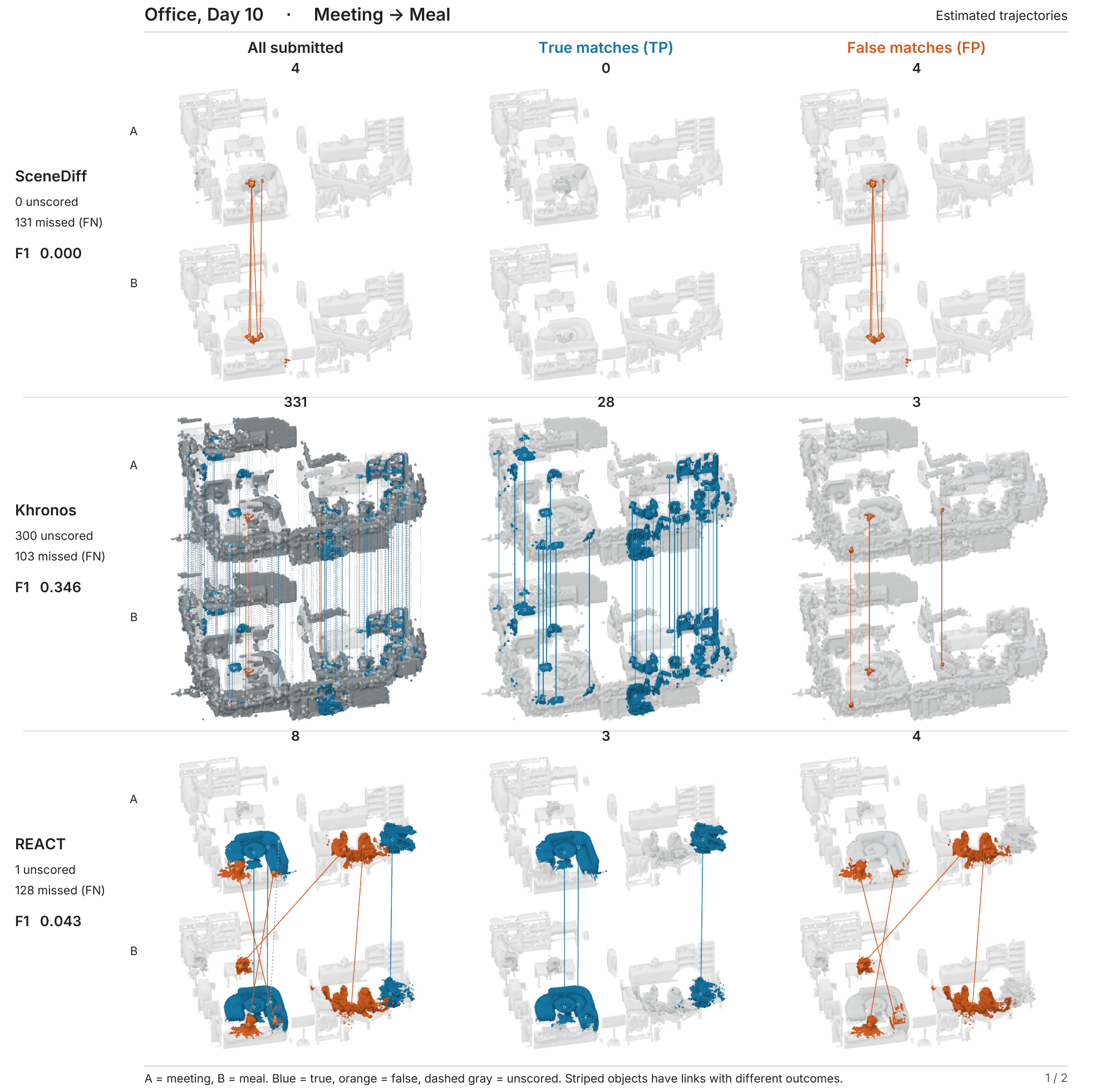}
\caption{\textbf{CT2 associations on one pair.} The office pair Day 10 meeting (A, top of each panel) $\rightarrow$ meal (B, bottom), with estimated trajectories. Left: all submitted associations. Middle: true matches. Right: false matches. Blue: true; orange: false; dashed gray: unscored. Objects linked by associations with different outcomes are striped. Part 1 of 2: SceneDiff, Khronos, and REACT.}
\label{fig:supp_ct2_qual}
\end{figure}

\begin{figure}[p]
\centering
\includegraphics[width=\textwidth,page=2]{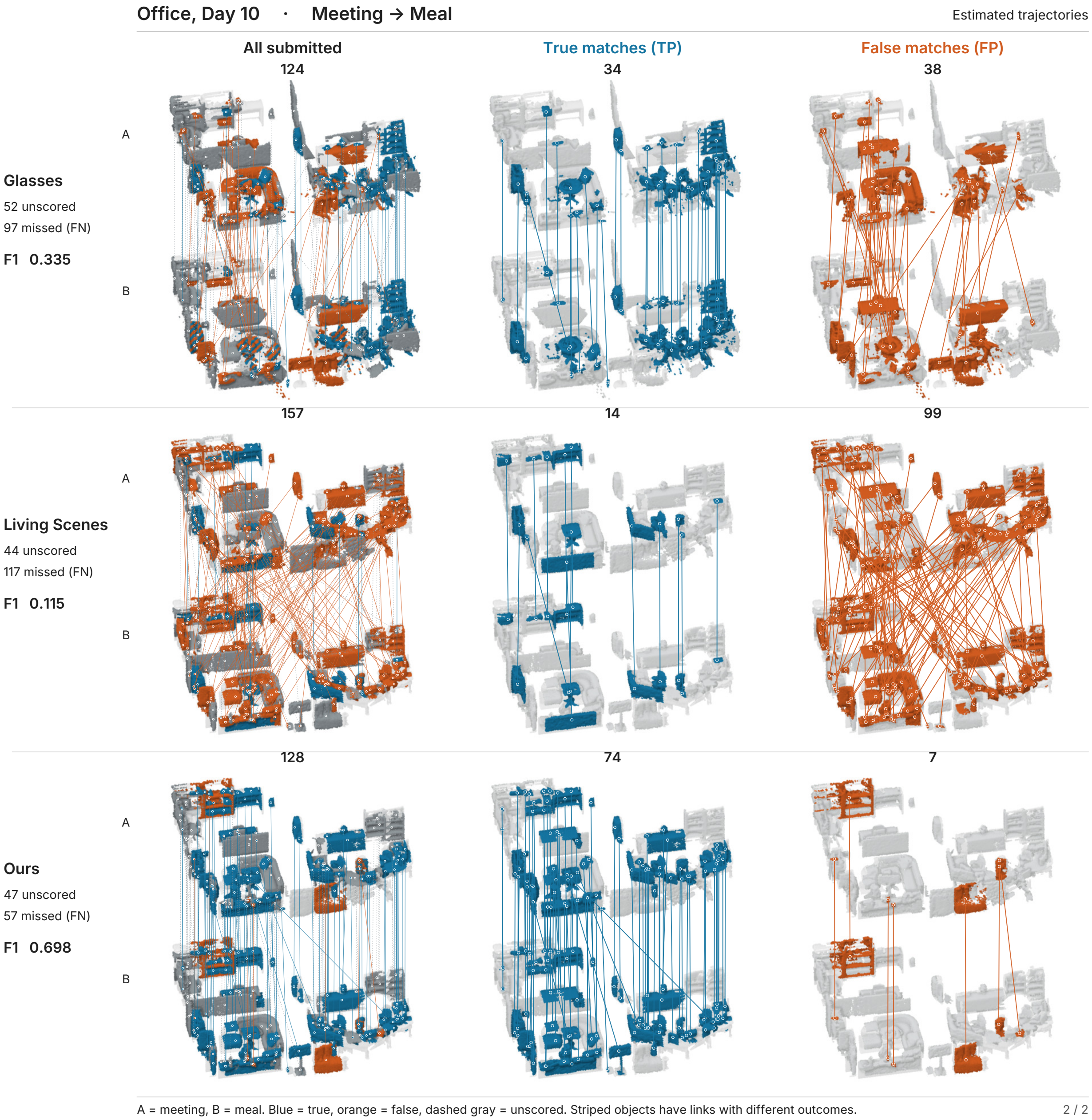}
\caption{\textbf{Continuation of \cref{fig:supp_ct2_qual}.} Part 2 of 2: Glasses, Living Scenes, and ours.}
\label{fig:supp_ct2_qual_b}
\end{figure}

\clearpage

\subsection{Additional ST1 Results}
\label{sec:supp_st1}

We add three methods that maintain object histories: PredictiveGraphs~\cite{predictivegraphs}, HiPer~\cite{hiper}, and LT-Mem~\cite{ltmem}. All methods receive the ground-truth history and $\mathcal{S}_p$, so the comparison isolates how each method uses the history. In each block of \cref{tab:supp_st1}, the added methods take the current map from \sysname, as the Base rows do, and the rows marked (own map) let PredictiveGraphs and LT-Mem build the current map with their own perception.

On the same current maps, none of the three methods approaches Base + time. On ID pairs, their overall change classification accuracy is 25.0\% (PredictiveGraphs), 35.6\% (HiPer), and 33.7\% (LT-Mem), against 33.5\% for Base and 62.3\% for Base + time. In both blocks, they stay far below Base + time and at best about 2 points above Base, which uses no time. Existing history-aware methods thus do not exploit the recurring, time-dependent patterns that Base + time captures. Their errors differ. PredictiveGraphs and LT-Mem tend to remove objects rather than relocate them, with high Remove accuracy and almost no correct movements (LT-Mem Move: 0.3--1.0\%), whereas HiPer is more balanced and more accurate overall. With their own current maps, instance F1 drops further (F1@.25, ID: PredictiveGraphs 0.659 $\rightarrow$ 0.438, LT-Mem 0.671 $\rightarrow$ 0.430), and overall accuracy decreases, so the perception of the current session also limits these pipelines.

\begin{table}[!h]
\centering
\footnotesize
\setlength{\tabcolsep}{4pt}
\caption{\textbf{ST1 results with additional history-based methods} (highlighted), both places pooled, in the format of Tab.~\ref{tab:st1}. Instance F1 at IoU 0.25 and 0.50, matching P/R/F1, and accuracy (\%) on added, removed, moved and all changed objects. All methods receive the ground-truth history and $\mathcal{S}_p$. PredictiveGraphs and HiPer use time, LT-Mem uses time only as the order of sessions, and none of them uses events. The added methods take the current map from \sysname, as the Base rows do; (own map): the method builds the current map with its own perception. Bold: best per block.}
\label{tab:supp_st1}
\begin{tabular}{l ccccccccc}
\toprule
& \multicolumn{2}{c}{Inst. F1} & \multicolumn{3}{c}{Matching} & \multicolumn{4}{c}{Accuracy (\%)} \\
\cmidrule(lr){2-3} \cmidrule(lr){4-6} \cmidrule(lr){7-10}
Method & @.25 & @.50 & P & R & F1 & Add & Rem. & Move & All \\
\midrule
\multicolumn{10}{l}{\emph{ID}} \\
Base & 0.748 & 0.617 & 0.842 & 0.840 & 0.841 & 84.3 & 3.2 & 28.1 & 33.5 \\
Base + time & \textbf{0.770} & 0.634 & 0.930 & \textbf{0.855} & \textbf{0.891} & \textbf{89.9} & 80.0 & \textbf{49.0} & \textbf{62.3} \\
Base + time + events & 0.769 & \textbf{0.637} & \textbf{0.932} & 0.847 & 0.887 & 87.6 & 84.2 & 48.6 & \textbf{62.3} \\
\rowcolor{suppnew} PredictiveGraphs~\cite{predictivegraphs} & 0.659 & 0.518 & 0.599 & 0.541 & 0.569 & 30.0 & 76.8 & 8.9 & 25.0 \\
\rowcolor{suppnew} HiPer~\cite{hiper} & 0.693 & 0.526 & 0.637 & 0.616 & 0.626 & 67.4 & 32.6 & 27.7 & 35.6 \\
\rowcolor{suppnew} LT-Mem~\cite{ltmem} & 0.671 & 0.527 & 0.865 & 0.252 & 0.390 & 83.1 & \textbf{98.9} & 0.3 & 33.7 \\
\rowcolor{suppnew} PredictiveGraphs (own map) & 0.438 & 0.265 & 0.409 & 0.343 & 0.373 & 20.2 & 76.8 & 8.3 & 23.0 \\
\rowcolor{suppnew} LT-Mem (own map) & 0.430 & 0.182 & 0.439 & 0.365 & 0.399 & 22.5 & 74.7 & 4.0 & 20.6 \\
\midrule
\multicolumn{10}{l}{\emph{OOD}} \\
Base & 0.701 & 0.574 & 0.819 & 0.799 & 0.809 & 78.0 & 7.4 & 22.7 & 29.4 \\
Base + time & 0.716 & 0.588 & 0.890 & 0.810 & 0.848 & \textbf{78.8} & 53.7 & 37.0 & 46.8 \\
Base + time + events & \textbf{0.725} & \textbf{0.595} & \textbf{0.917} & \textbf{0.812} & \textbf{0.862} & 77.3 & 73.5 & \textbf{51.4} & \textbf{59.5} \\
\rowcolor{suppnew} PredictiveGraphs~\cite{predictivegraphs} & 0.612 & 0.463 & 0.550 & 0.497 & 0.522 & 16.9 & 67.9 & 8.2 & 19.7 \\
\rowcolor{suppnew} HiPer~\cite{hiper} & 0.635 & 0.468 & 0.622 & 0.607 & 0.615 & 52.3 & 19.1 & 26.3 & 29.4 \\
\rowcolor{suppnew} LT-Mem~\cite{ltmem} & 0.634 & 0.485 & 0.832 & 0.256 & 0.392 & 72.0 & \textbf{91.9} & 1.0 & 28.4 \\
\rowcolor{suppnew} PredictiveGraphs (own map) & 0.438 & 0.251 & 0.401 & 0.332 & 0.363 & 16.7 & 64.2 & 7.4 & 18.6 \\
\rowcolor{suppnew} LT-Mem (own map) & 0.444 & 0.185 & 0.444 & 0.381 & 0.410 & 22.7 & 40.4 & 7.7 & 15.8 \\
\bottomrule
\end{tabular}
\end{table}

\clearpage

\subsection{Additional ST2 Results}
\label{sec:supp_st2}

We add PredictiveGraphs~\cite{predictivegraphs} (\cref{tab:supp_st2}). PredictiveGraphs, which uses time but not events, falls in accuracy on changed objects from 52.4\% on ID pairs to 30.5\% on OOD pairs, as do the other methods that use time without events. LLM + time + events remains the most accurate method on OOD pairs and ties LLM + time on ID pairs. STOT values are means over three seeds.

\begin{table}[h]
\centering
\footnotesize
\setlength{\tabcolsep}{4pt}
\caption{\textbf{ST2 results with an additional baseline} (highlighted), both places pooled, in the format of Tab.~\ref{tab:st2}. Receptacle accuracy (\%) on moved, removed, added, and all changed objects, and precision, recall, and F1 (\%) of change detection. PredictiveGraphs uses time but not events. STOT: means over three seeds. Bold: best within ID and within OOD.}
\label{tab:supp_st2}
\begin{tabular}{l ccccccc}
\toprule
& \multicolumn{4}{c}{Receptacle accuracy (\%)} & \multicolumn{3}{c}{Change detection (\%)} \\
\cmidrule(lr){2-5} \cmidrule(lr){6-8}
Method & Move & Rem. & Add & All & P & R & F1 \\
\midrule
\multicolumn{8}{l}{\emph{ID}} \\
STOT~\cite{proactive} & 33.9 & 78.9 & 30.6 & 53.8 & 97.1 & 61.0 & 74.9 \\
STOT + time & 55.8 & 92.7 & 50.5 & 71.4 & 95.4 & 75.8 & 84.5 \\
STOT + time + events & 53.3 & 90.8 & 62.4 & 73.2 & 96.4 & 81.0 & 88.0 \\
\midrule
LLM~\cite{gpt} & 58.2 & \textbf{96.0} & 71.0 & 79.4 & \textbf{99.5} & 83.0 & 90.5 \\
LLM + time & \textbf{76.4} & \textbf{96.0} & 88.7 & \textbf{89.0} & 93.5 & \textbf{93.1} & 93.3 \\
LLM + time + events & 74.5 & \textbf{96.0} & \textbf{90.3} & \textbf{89.0} & 98.5 & 91.7 & \textbf{95.0} \\
\midrule
\rowcolor{suppnew} PredictiveGraphs~\cite{predictivegraphs} & 32.7 & 65.0 & 49.5 & 52.4 & 89.9 & 57.5 & 70.1 \\
\midrule[\heavyrulewidth]
\multicolumn{8}{l}{\emph{OOD}} \\
STOT & 23.8 & 76.2 & 16.0 & 45.5 & 83.2 & 49.2 & 61.8 \\
STOT + time & 25.4 & 66.4 & 27.9 & 45.0 & 83.3 & 55.4 & 66.5 \\
STOT + time + events & 44.6 & 80.4 & 33.7 & 57.8 & 84.9 & 64.4 & 73.3 \\
\midrule
LLM & 32.5 & 66.9 & 30.6 & 47.7 & \textbf{95.4} & 50.8 & 66.3 \\
LLM + time & 27.5 & 51.0 & 31.6 & 39.5 & 90.4 & 42.9 & 58.1 \\
LLM + time + events & \textbf{71.2} & \textbf{88.1} & \textbf{74.5} & \textbf{79.9} & 94.5 & \textbf{83.9} & \textbf{88.9} \\
\midrule
\rowcolor{suppnew} PredictiveGraphs & 15.4 & 45.9 & 19.0 & 30.5 & 80.4 & 35.2 & 48.9 \\
\bottomrule
\end{tabular}
\end{table}

\clearpage
\section{Future Work}
\label{sec:supp-future}

The current release covers two places, five tasks, and \sysname, a reference system for the conventional tasks. We plan to extend the dataset beyond laboratory environments to other settings, such as homes. We will also release \sysname (Sec.~\ref{sec:system}), together with the configurations used in Tabs.~\ref{tab:ct1} and~\ref{tab:ct2}. \Sysname currently uses no history. We plan to extend it to use history and events for object association and scene delta estimation, and to run it online on a robot that revisits a place.

The dataset is also suited to evaluating real-to-sim reconstruction, which turns real observations into simulation-ready scenes composed of complete object assets. It provides complete instance meshes, images taken around individual objects, and a complete scene mesh for each session (Secs.~\ref{sec:supp-gt} and~\ref{sec:supp-format}). In a single-session setting, a method can reconstruct the scene from either SEMI or SPARSE. SEMI follows a route that brings every changed object into view at least once, whereas SPARSE consists of a single tour of the space. Capture trajectories vary from session to session (Sec.~\ref{sec:supp-capture}). The reconstructed instances and scene can be evaluated against the corresponding meshes and images.

Persistent instance identities and per-session poses also enable evaluation across rearrangements. A method can reconstruct a scene from one session, then rearrange its reconstructed instances using the tracked poses of their corresponding objects in another session. The rearranged scene can be evaluated against that session's complete scene mesh and captured images. Rearrangement can expose surfaces hidden in the input session, allowing completed object surfaces to be evaluated against real observations. We plan to formalize these evaluation settings as an additional benchmark task and make it publicly available.

\end{document}